\documentclass[]{fairmeta}

\usepackage{amsmath}
\usepackage{amssymb}
\usepackage{amsthm}
\newtheorem{proposition}{Proposition}
\newtheorem{corollary}{Corollary}
\usepackage{algorithm}
\usepackage[noend]{algpseudocode}
\usepackage{enumitem}
\usepackage{float}

\DeclareUnicodeCharacter{2212}{\ensuremath{-}}

\newcommand{\codetext}[1]{{\fontfamily{cmtt}\selectfont\small #1}}
\newcommand{\code}[1]{\ifmmode\text{\codetext{#1}}\else\codetext{#1}\fi}
\newcommand{\request}{\ensuremath{\mathcal{R}}}

\usepackage{xspace}
\newcommand{\fomo}{F$^2$OMO\xspace}
\newcommand{\tdmd}{\mbox{TD-MD}\xspace}
\usepackage{tikz}
\newlength{\rrw}     %
\newlength{\rrlab}   %
\newlength{\rrsep}   %
\definecolor{rrgoal}{RGB}{120,240,140}    %
\definecolor{rrstart}{RGB}{255,186,110}   %
\tikzset{rrtag/.style={fill=black, fill opacity=0.55, text opacity=1, text=white,
  rounded corners=1pt, inner xsep=1.5pt, inner ysep=1.2pt, font=\fontsize{5.5}{6.5}\selectfont}}
\newcommand{\rrframe}[4][]{%
  \begin{tikzpicture}[inner sep=0pt]
    \path[use as bounding box] (0,0) rectangle (\rrw,#3\rrw);
    \begin{scope}[x=\rrw, y=#3\rrw]
      \begin{scope}
        \clip[rounded corners=2pt] (0,0) rectangle (1,1);
        \node[anchor=south west] at (0,0) {\includegraphics[width=\rrw]{#2}};
      \end{scope}
      \node[rrtag, anchor=south east, font=\scriptsize] at (0.978,0.03) {#4};
      #1
    \end{scope}
  \end{tikzpicture}}
\newcommand{\rrchain}[3][]{\rrframe[{%
    \begin{scope}
      \clip[rounded corners=1.6pt] (0.598,0.657) rectangle (0.983,0.978);
      \node[anchor=south west] at (0.598,0.657)
        {\includegraphics[width=0.385\rrw]{assets/real_robot/chain#2_headset.jpg}};
    \end{scope}
    \draw[white, line width=0.6pt, rounded corners=1.6pt] (0.598,0.657) rectangle (0.983,0.978);
    #1}]{assets/real_robot/chain#2.jpg}{0.75}{#3}}
\newcommand{\rrgap}{\hspace{\rrsep}}   %
\newcommand{\rrrow}[2]{\makebox[\textwidth][l]{%
  \makebox[\rrlab][l]{\rotatebox{90}{\makebox[0.75\rrw][c]{\footnotesize #1}}}#2}}
\crefname{subappendix}{appendix}{appendices}\Crefname{subappendix}{Appendix}{Appendices}
\crefname{subsubappendix}{appendix}{appendices}\Crefname{subsubappendix}{Appendix}{Appendices}

\title{Kinodynamic Motion Diffusion\\via Temporal-Difference Learning}

\author[1,2,*]{Firas Al-Hafez}
\author[1]{Matteo Pirotta}
\author[2]{Jan Peters}
\author[1]{Alessandro Lazaric}

\affiliation[1]{FAIR at Meta}
\affiliation[2]{Intelligent Autonomous Systems, TU Darmstadt, Germany}
\contribution[*]{Work done at Meta}

\abstract{Autoregressive motion diffusion models act as kinematic world models, typically controlled
through \emph{in-distribution conditioning} such as a future pose of the same recorded
trajectory. Such models must generalise to compose motions that do not appear together in
one demonstration, and their plans ignore what a robot can execute. We introduce Temporal-Difference Motion
Diffusion (\mbox{TD-MD}), which treats the world model as the transition of a goal-conditioned decision
problem. Recorded motion provides reward only for goals that a clip itself reaches, and
TD learning propagates this reward to the rest of the state space. The resulting value function steers the world
model towards goals far beyond its prediction window, through its conditioning and through
Rolling Value Guidance, a value-gradient step on its noisy frames. Since the value function
carries the horizon, the world model can be small. Our kinematic world model, \fomo, has a fifth of the
parameters of the state-of-the-art planner Ardy and 20 times lower latency, at comparable
motion quality. Placing a whole-body tracker and the robot's physics inside the transition
makes planning kinodynamic, since the value function is then learned on what the robot
executes rather than on the generated plan. With start and goal drawn independently from BONES,
a simulated Unitree G1 humanoid reaches 94.6\% of the goals on flat ground within 10\,cm and
$10^\circ$ and 85.7\% within 5\,cm and $5^\circ$, against 85.0\% and 54.6\% for closed-loop
Ardy with the same tracker. The gain holds across three trackers of different quality, and the
method also learns to avoid obstacles in two furnished rooms and transfers to the real robot.
}

\date{December 7, 2026}
\correspondence{Alessandro Lazaric at \email{lazaric@meta.com}}

\begin{document}

\maketitle

\section{Introduction}
\label{section:intro}

Large generative world models have emerged as powerful learned simulators for prediction and control~\citep{dreamerv3,diamond}. Autoregressive motion diffusion models are \emph{kinematic world models}, learned models that evolve structured 3-D kinematic states of bodies, joints, and hands through time. Trained on recorded human motion, they answer the question \emph{``what does plausible movement look like?''}~\citep{mdm,motiondiffuse,mld}, and in autoregressive form they support real-time control and dynamic trajectory generation~\citep{camdm,amdm,dart,ardy}. As world models, they offer a reusable manifold of plausible motion that a planner can roll forward under live commands. In practice, those commands are conditioning signals defined in the data itself, such as a future pose taken from the same recorded trajectory. We refer to such signals as \emph{in-distribution conditioning}.

Used as-is, a kinematic world model has two limits. First, composition is left to generalisation. Because the command comes from the same demonstration as the motion, the model is never trained to chain stages that do not appear together in one continuous recording, and covering a behavior such as standing up from the floor, traversing a room while avoiding obstacles, and reaching a goal pose would require a combinatorial number of end-to-end demonstrations. Second, the recordings do not contain the robot that has to execute the motion. A generated reference can therefore reach the goal kinematically while the robot tracking it does not. With the full goal pose as a keyframe, the reference of the state-of-the-art planner Ardy~\citep{ardy} reaches 99.8\% of our evaluation goals, yet a simulated Unitree G1 executing that reference with the SONIC tracker~\citep{sonic} reaches only 10.8\% of them (\cref{sec:experiments}). Closing the loop around the planner tells it where the robot is, but not what this robot and this tracker can execute. What is missing is a way to adapt how a fixed world model is used to a goal, a tracker, and a scene that no recording contains together.

\begin{figure}[t]
\centering
{\footnotesize\graphicspath{{assets/}}\def\svgwidth{\textwidth}%
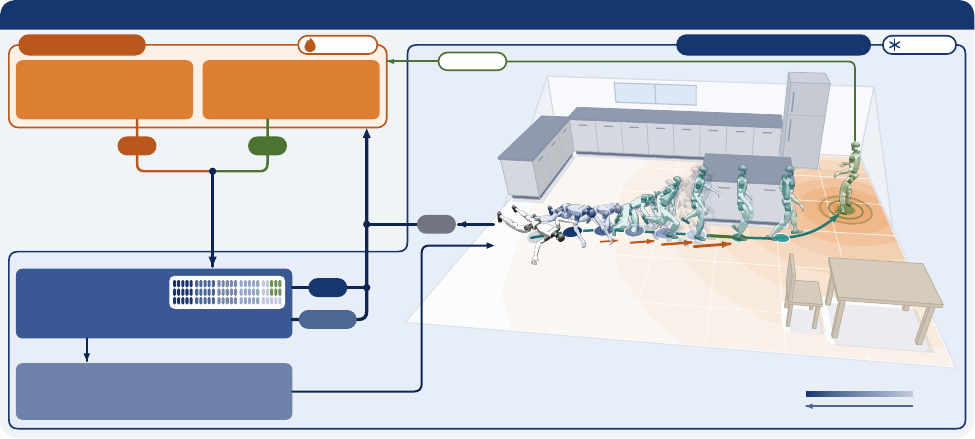}
\caption[Overview of TD Motion Diffusion.]{Overview of TD Motion Diffusion (\tdmd). The agent, a
critic and a request policy trained by TD learning, steers a frozen transition that consists
of the kinematic world model \fomo, the tracker and the robot. Its action $a_t$ joins the
request $\request_t$ of the policy with the noise edit $\Delta_t$, which follows the gradient
of the critic. The state $s_t$ consists of the rolling window $X_t$, the last emitted frame
$y_{t-1,E}$ and the measured robot $y^R_t$. In the room, the goal $g$ lies far beyond the
1\,s window, which is sketched in blue as one pose per block. The teal poses are the motion
that is finally executed, and the value drawn on the floor is schematic.}
\label{fig:method-overview}
\end{figure}

In this work, we show that Temporal Difference (TD) learning can lift the restriction imposed by \emph{in-distribution conditioning}. We formulate control as goal-conditioned reinforcement learning (GCRL) over start--goal pairs sampled independently from the data manifold, where the goal may lie well beyond the model's prediction horizon and require an unknown number of planning steps. Recorded motion provides the reward. A clip reaches the poses of its own future, so it demonstrates success for such in-distribution goals~\citep{her}. TD learning can then propagate the reward for reaching such a goal to the rest of the state space. We give the same recorded transitions random goals, for which a supervised learner has no target, whereas a TD update values a transition by its next state~\citep{offlinerltutorial,td3bc} and thus passes the reward on to states from which no recorded motion reaches the goal. The alternative is to give the generator itself the long horizon, with larger models, longer context and more end-to-end demonstrations. We instead leave the long horizon to a value function, learned by TD, that steers a short-horizon motion diffusion model step by step towards the goal. We call this approach \emph{Temporal-Difference Motion Diffusion} (\tdmd). \Cref{fig:method-overview} gives an overview of it, and \cref{sec:rl} discusses it in detail.

Concretely, we treat an autoregressive motion diffusion model as the transition function of a Markov decision process (MDP). Building on rolling diffusion and diffusion forcing~\citep{rolling,diffusionforcing}, we introduce \fomo, a new kinematic world model that denoises a rolling 1\,s window with a clean present and a noisy future, and accepts partial observation requests as input. Because the value function carries the horizon, the world model only has to model this short window, so it is much smaller than state-of-the-art motion diffusion models, with a fifth of the parameters of Ardy at comparable motion quality. Combined with rolling-window diffusion, this makes it fast to sample. Generating 10 frames costs one network evaluation, 2.1\,ms at batch size 1. The value function steers this world model in two ways. A policy chooses the request, a compact command such as a root velocity, which sets the course of the motion but leaves step length, foot placement, and arm swing open. The noise in the model's window decides everything the request leaves open. Reaching a pose precisely requires control over exactly that remainder, so we also control the noise directly with \emph{Rolling Value Guidance} (RVG), a step on the noisy frames along the gradient of the value function at every planning step.

Most prior work separates kinematic planning from dynamic execution, with a motion generator that proposes whole-body motion and a separately trained tracker that executes it~\citep{closd,beyondmimic,sonic}. This separation leaves the gap above, since the generator is trained only to produce plausible motion, with no notion of what the robot can actually execute. We argue that closing this gap, which we call \emph{kinodynamic alignment}, is essential, and that it needs no new mechanism and no retraining of either component. We place a frozen whole-body tracker and a physics simulation of the robot inside the MDP transition, so that the TD objective is computed on what the robot actually does rather than on the generated plan. The policy then learns what to request given the measured robot state, and RVG points the window toward futures the tracker can execute, while the frozen world model keeps those futures on the human-motion manifold. The scene enters in the same way, through a penalty on contact. Swapping the tracker or the room therefore means relearning only the value function and the request policy.

This work focuses on locomotion. We train on BONES~\citep{bonesrigplay} and evaluate goal reaching on a simulated Unitree G1 on flat ground, in a scanned walled room and in two furnished rooms where obstacles block the straight path. With start and goal drawn independently from BONES, the robot reaches 94.6\% of the goals on flat ground within 10\,cm and 10$^\circ$ and 85.7\% within 5\,cm and 5$^\circ$ with SONIC, against 85.0\% and 54.6\% for closed-loop Ardy with the same tracker. The margin grows where execution is hardest. At the looser threshold, it rises from 10 points with SONIC to 26 and 29 points with two weaker trackers, and from a lying start, where the robot must first get up, our method reaches 92.1\% of the goals against 36.3\%. Without RVG, the same learner reaches 2.4\% of the goals at the tighter threshold. In the walled room, our method reaches 83.1\% against 72.3\%. In the furnished rooms, the method reaches 94\% of the goals from a sparse reward. We also show that it transfers to the real robot, including obstacle avoidance among virtual furniture.

\paragraph{Contributions.}
\begin{enumerate}[leftmargin=1.6em,itemsep=2pt,topsep=2pt]
\item \textbf{TD Motion Diffusion.} We lift in-distribution conditioning to long horizons with
temporal-difference learning, which propagates the reward for reaching an in-distribution
goal to the rest of the state space. In TD Motion Diffusion, a critic learned by TD steers a frozen short-horizon autoregressive
motion diffusion model through its observation requests, chosen by an actor, and through
\emph{Rolling Value Guidance}, a critic-gradient step on its noisy frames, to goals far
beyond its prediction window.
\item \textbf{A small, fast kinematic world model.} We introduce \fomo, a rolling-window
world model controlled through partial observation requests. Since TD learning carries the long
horizon, the world model only has to model a short 1\,s window. Compared with
Ardy~\citep{ardy}, a state-of-the-art autoregressive motion diffusion planner, our world
model \fomo has a fifth of the parameters, 20 times lower latency
and 32 times the throughput, which makes it cheap to sample inside the RL training loop and
promising for deployment on limited onboard hardware.
\item \textbf{Kinodynamic alignment.} Because we formulate
TD Motion Diffusion as a sequential decision problem, the tracker and the robot's physics fit
directly inside its transition, and the critic learns what the robot actually executes.
Relearning only the critic and the actor adapts the same world model to a new tracker or
scene. We show across three trackers of different quality that our approach beats Ardy, which is controlled by
in-distribution conditioning, even when it is executed closed loop with the SONIC tracker~\citep{sonic}, and
that the margin grows as the tracker gets weaker.
\end{enumerate}

\section{A Small, Fast Kinematic World Model}
\label{sec:prior}

\begin{figure}[t]
\centering
{\footnotesize\graphicspath{{assets/}}\def\svgwidth{\textwidth}%
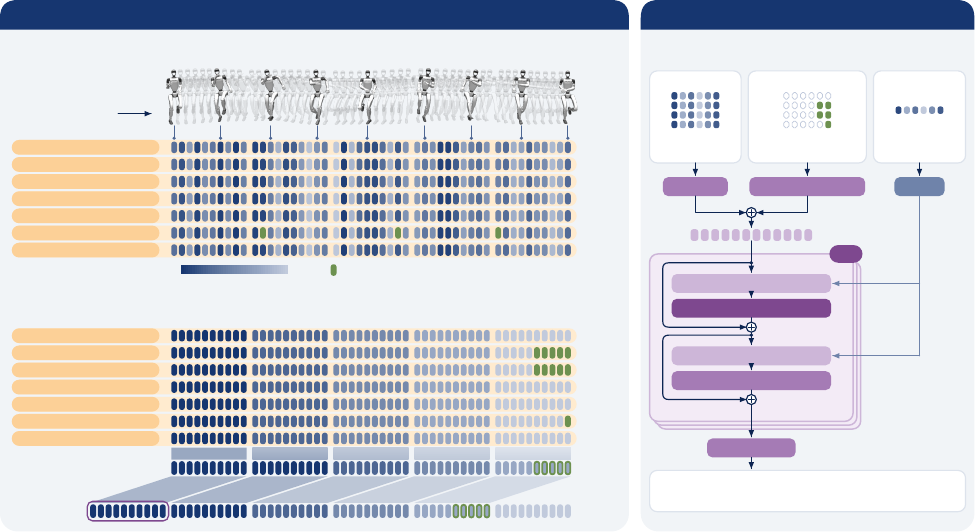}
\caption[Training and rollout of \fomo.]{Overview of \fomo. Time runs to the right. Each
column is a frame $x_n$, one whole-body pose of the robot, and each row is one component of
the frame state in \cref{eq:frame-state}. The track above (a) shows the poses of a clean
window $X$. (a) In training, every frame of a motion-capture window is noised to its own
level $\tau_n$, and a request $\request$ (green) reveals entries copied from the clean
window. (b) At inference, the same network rolls a window $X_t$ of five blocks of $E$ frames
forward on a staircase of noise levels. One network evaluation lowers every block by one
level, the clean leading block is emitted (outlined) and decoded by $\Phi$ into the
reference $y_t$, and the window shifts and is extended with fresh noise $\varepsilon$
(\cref{eq:update}). The strips show the noise levels after denoising and after the
shift. (c) The network is a Diffusion Transformer with one token per frame and
bidirectional self-attention. The request enters through a zero-initialised projection, and
the noise levels modulate every block. \Cref{app:window} gives more detail.}
\label{fig:kwm-overview}
\end{figure}

Before TD learning can start, our approach needs a kinematic world model, for which we use
an autoregressive motion diffusion model. Because the value function of TD Motion Diffusion
carries the long horizon (\cref{sec:rl}), this model can be small, since it only has to model a short window of $N=50$ frames
(1\,s at 50\,Hz). It is trained once on motion capture and then frozen. It never observes the physical robot, the tracker or the environment, and everything
that aligns its plans with the robot's dynamics acts through its conditioning interface,
\emph{observation requests}. Although it generates autoregressively, the model is never
trained autoregressively. It is a rectified flow~\citep{rectifiedflow} trained with Diffusion
Forcing~\citep{diffusionforcing} on fixed windows in which every frame carries its own noise
level, and it becomes a world model only at inference, when it is rolled forward under live
requests (\cref{fig:kwm-overview}). Since it combines rectified flow with Diffusion Forcing,
we call it a Flow Forcing Motion model, \textbf{\fomo}.

Training with Diffusion Forcing on independent per-frame noise has three advantages for TD
learning. First, although it only ever sees fixed windows in training, the model can be
rolled out autoregressively over a staircase of noise levels, with a clean present and an
increasingly noisy future, for as many steps as an episode needs. Second, the control frequency of the
planning problem does not have to be fixed when the motion diffusion model is trained. How many frames one planning step covers, and therefore how planning steps relate to the steps
of the dynamics environment, is chosen at inference. Third, each planning step needs a
single network evaluation rather than the many denoising passes of most motion diffusion
models, because the window slides forward and every frame is denoised a little further at
each step of the autoregressive rollout.
\Cref{sec:interfaces} gives the details of inference.

\subsection{Training data and observation encoding}
\label{sec:obs}
\label{sec:data}

We train on BONES~\citep{bonesrigplay}, an optical motion-capture corpus of 142k clips (about
288\,h, or 52 million frames at 50\,Hz) retargeted to the 29-actuator Unitree G1. Windows
performed on elevated props or seats (about 4\%) are removed. Transitions between standing
and the floor are rare (about 3\% of the windows) but needed to get up from a fall or a
lying start, so we oversample them to a quarter of every batch.

Each frame of the $N=50$-frame window is a $C=76$-dimensional kinematic state, whose entries
we call \emph{channels},
\begin{equation}
x_n=\bigl[\,z_n,\ v^h_n,\ \dot\psi_n,\ \zeta_n,\ q_n,\ e_n,\ c_n\,\bigr],
\label{eq:frame-state}
\end{equation}
with pelvis height $z_n$, planar root velocity $v^h_n\in\mathbb{R}^2$ and yaw rate
$\dot\psi_n$ in the pelvis heading frame, the gravity direction $\zeta_n\in S^2$ in the pelvis
frame, 29 joint angles $q_n$, the poses $e_n\in\mathbb{R}^{4\times 9}$ of both hands and
both feet, and four binary foot-contact flags $c_n$ (\cref{tab:channels}). We call these
components, each a set of channels, \emph{kinematic groups}, with a separate group for the
pose of each hand and foot. \Cref{fig:window-anatomy} shows how frames, channels and groups
make up a window.

No channel is expressed in absolute world coordinates. Planar position and heading enter
only through velocities, and torso tilt through the gravity direction, which stays
well-defined at $\pm90^\circ$ pitch, as needed for getting up from the floor. The state is
therefore invariant to planar translation and heading; world position and heading are
recovered at decoding time by integrating the rates. Hand and foot positions are expressed
relative to the pelvis in its heading frame, with height measured above the floor, and their
orientations use the continuous 6-D rotation representation~\citep{rot6d}. Contacts are
labelled with ARDY's height-and-speed heuristic, recalibrated for the G1. The end-effector
and contact channels are redundant with the joints, but generating them explicitly lets
requests address hands and feet directly. Every channel is standardised with training-set
statistics.

\paragraph{Observation requests.} The idea behind observation requests is to steer \fomo by
stating what parts of the window should look like, rather than through a separate command.
A request specifies target values for an arbitrary subset of frames and kinematic groups,
and \fomo generates a whole-body motion that agrees with them. This is a soft form of
inpainting, since the request conditions the model rather than overwriting its samples.
Each request covers one kinematic group or a union of groups, chosen from root height,
planar velocity and yaw rate, torso tilt, joint configuration, the position or orientation
of either hand or foot, and foot contacts (\cref{app:window,app:registry}). Following ARDY~\citep{ardy}, a request
$\request=(X^\star,M)$ pairs requested values $X^\star\in\mathbb{R}^{N\times C}$ with a binary
mask $M\in\{0,1\}^{N\times C}$ over the frames and channels of the window, and the network
receives
\begin{equation}
[\,M\odot X^\star,\;M\,]\in\mathbb{R}^{N\times 2C},
\label{eq:request-conditioning}
\end{equation}
the masked values concatenated with the mask along the channel dimension. Here $\odot$ is the
element-wise product, which multiplies entries at the same frame and channel, so
$M\odot X^\star$ keeps the requested values and sets all other entries to zero. The mask is needed because a requested value of zero, the mean of
a standardised channel, would otherwise be indistinguishable from no request. Requests are
the model's only conditioning, and no command or text is given.

\subsection{Architecture}
\label{sec:arch}

The model is a temporal Diffusion Transformer~\citep{dit} with one token per frame and
bidirectional self-attention over the whole window. It has eight layers, eight attention
heads, a hidden width of 512 and about 36 million parameters (\cref{app:prior}). Each block is a pre-norm
attention and SwiGLU feed-forward block. The noise level is given \emph{per frame}. Every token receives its own timestep embedding, which modulates every block through a shared
adaptive layer normalisation~\citep{pixart}. This per-token modulation is what lets one
window hold a clean present beside an uncertain future during inference. Fixed sinusoidal position encodings
over the window index let the window shift during autoregressive inference without
changing the meaning of its positions. Requests enter as an additional input lane. The request encoding of
\cref{eq:request-conditioning}, with $2C=152$ entries per frame, is linearly projected to the
512-dimensional token space and added to the frame tokens before the position encoding, so
every frame token carries its own request. The projection is zero-initialised, so the
request lane starts without effect, and requests are never imposed by overwriting
intermediate samples. An overview of the architecture is given in \cref{fig:kwm-overview}.

\subsection{Training}
\label{sec:df}
\label{sec:vpred}

Training is performed entirely on fixed windows $X=(x_1,\ldots,x_N)\in\mathbb{R}^{N\times C}$
of $N$ consecutive frames; the model is never unrolled autoregressively during optimisation.
Each frame is a row of $X$, and our figures draw windows with time running to the right, as
$X^\top$.
The model is a rectified flow~\citep{rectifiedflow} trained with Diffusion Forcing~\citep{diffusionforcing}, in which each frame is assigned an independently sampled corruption
level $\tau_n$, drawn uniformly from the grid $\{0,\tfrac{1}{T-1},\ldots,1\}$ with $T=150$,
which places frame $x_n$ of the clean window $X$ on the straight path from data ($\tau=0$)
to noise ($\tau=1$). The noisy window $X^{\boldsymbol{\tau}}$ has the frames
\begin{equation}
x_n^{\tau_n}
  = (1-\tau_n)\,x_n + \tau_n\,\varepsilon_n,
\qquad \varepsilon_n\sim\mathcal{N}(0,I),\quad n=1,\ldots,N.
\label{eq:diffusion-forcing}
\end{equation}
A single training input can therefore contain clean context beside uncertain future
frames, matching the mixed corruption levels encountered by the rolling sampler at
inference. A quarter of the windows during training are staircase noised, as at inference
(\cref{sec:interfaces}).

\paragraph{Request sampling.} During training, the requests of \cref{sec:obs} are constructed
from the training window itself. We independently sample one kinematic group or a union of
groups, whose channels form the set $G\subseteq\{1,\ldots,C\}$, and a temporal support
$S\subseteq\{1,\ldots,N\}$, which may be a single frame, the last $k$ frames,
sparse keyframes, or the full window. The request mask selects every channel in $G$ on
every frame in $S$,
\begin{equation}
M_{n,c}=
\begin{cases}
1 & \text{if } n\in S \text{ and } c\in G,\\
0 & \text{otherwise.}
\end{cases}
\label{eq:request-mask}
\end{equation}
We also drop each requested entry independently with probability 0.3, so that different
frames can request different channels (\cref{fig:window-training}). \Cref{app:registry} lists the patterns and supports
we draw from and their probabilities.
The requested values are copied from the clean training window, $X^\star=X$, and the
conditioned network is
$\hat v_\theta=f_\theta\!\left(X^{\boldsymbol{\tau}},\request,\boldsymbol{\tau}\right)$. The per-frame target is the constant velocity of the straight path,
$v_n=\varepsilon_n-x_n$, and the clean window implied by a prediction is
$\hat X_\theta=X^{\boldsymbol{\tau}}-\boldsymbol{\tau}\odot\hat v_\theta$, where the vector of
noise levels $\boldsymbol{\tau}\in[0,1]^N$ scales each frame's row. The objective is
\begin{align}
\mathcal{L}_{\mathrm{total}}
  &= \mathcal{L}_{\mathrm{vel}} + \lambda_{\mathrm{req}}\mathcal{L}_{\mathrm{req}}, \\
\mathcal{L}_{\mathrm{vel}}
  &= \mathbb{E}\!\left[\left\|(1-M)\odot
     (\hat v_\theta-v)\right\|_1\right], \\
\mathcal{L}_{\mathrm{req}}
  &= \mathbb{E}\!\left[\left\|M\odot w(\boldsymbol{\tau})\odot
     (\hat X_\theta-X^\star)\right\|_1\right],
\end{align}
where $w(\boldsymbol{\tau})$ acts as a gate on the frames, with $w_n(\boldsymbol{\tau})=1$ if
$\tau_n\leq0.25$ and $0$ otherwise, so $\mathcal{L}_{\mathrm{req}}$ only acts on low-noise
frames, and $\lambda_{\mathrm{req}}=0.3$. Masking requested entries out of $\mathcal{L}_{\mathrm{vel}}$
prevents the model from lowering the main objective by copying the provided values, which
forces the request to inform the unrequested entries. The auxiliary loss
$\mathcal{L}_{\mathrm{req}}$, taken from ARDY~\citep{ardy}, separately makes the reconstructed clean motion match the
request at the requested entries. Training runs for 3M steps, and inference uses an exponential moving average
of the weights (\cref{tab:prior-hparams}).

\subsection{Inference}
\label{sec:interfaces}
\label{sec:requests}

At inference, \fomo is sampled as in Rolling Diffusion~\citep{rolling}. A rolling window of
$N=50$ frames holds a clean present and an increasingly uncertain future. Since the planning
frequency is chosen at inference rather than in training, we fix it once
for the whole paper. Every planning step emits $E=10$ frames, so planning runs at 5\,Hz\footnote{\Cref{sec:exp-cadence} varies how often the policy decides, through chunks
of several planning steps.} for
motion at $f=50$\,Hz. The window is split into five blocks of $E$
frames at the noise levels $\tau\in\{0,\tfrac{37}{149},\tfrac{74}{149},\tfrac{112}{149},1\}$, roughly $\{0,\tfrac14,\tfrac12,\tfrac34,1\}$, and we
collect the level of every frame in the vector $\boldsymbol{\tau}\in[0,1]^N$. We write $X$ for
a clean window, $X^{\boldsymbol{\tau}}$ for a window noised to the levels $\boldsymbol{\tau}$
as in training, and $X_t$ for the rolling window at planning step $t$, which the model generates and
which always sits at the staircase levels $\boldsymbol{\tau}$. One network
evaluation and one Euler step lower every block to the level of the block before it, after
which the window emits its leading block and shifts. We write one such update of the window
as
\begin{subequations}\label{eq:update}
\begin{alignat}{2}
& & (X_{t+1},y_t) &=
P_\theta\!\left(X_t,y_{t-1},\request,\varepsilon\right),\qquad
\varepsilon\sim\mathcal{N}(0,I)\text{ in }\mathbb{R}^{E\times C},
\tag{\theparentequation}\\[8pt]
&\textit{denoise}\qquad & X_t' &= X_t-\Delta\boldsymbol{\tau}\odot
f_\theta\!\left(X_t,\request,\boldsymbol{\tau}\right),
\label{eq:euler-step}\\
&\textit{emit and integrate}\qquad & y_t &=
\Phi\big(X'_{t,1:E};\,y_{t-1}\big),
\label{eq:emit}\\
&\textit{shift}\qquad & X_{t+1} &= \big[\,X'_{t,E+1:N};\;\varepsilon\,\big],
\label{eq:transition}
\end{alignat}
\end{subequations}
where $\Delta\tau_n=\tau_n-\tau_{n-E}$ for the four noisy blocks and $\Delta\tau_n=0$ for the
clean leading block, and $\Delta\boldsymbol{\tau}$ scales each frame's row as in
\cref{sec:df}. After the denoising step, every block is one level lower and the two
leading blocks are clean. The leading block $X'_{t,1:E}$ holds the next $E$ frames of motion
in the representation of \cref{sec:obs}, and $\Phi$ decodes them into world-frame reference
frames, the block $y_t=(y_{t,1},\ldots,y_{t,E})$ that is the output of the world model. We use $y$ throughout for
configurations in the world frame and $x$ for frames in the model's representation. The
decoding $\Phi$ keeps every channel and adds a world-frame planar position
$p_{t,n}\in\mathbb{R}^2$ and heading $\psi_{t,n}$, integrated frame by frame from the planar
velocity $v^h$ and yaw rate $\dot\psi$ (\cref{eq:frame-state}),
\begin{equation}
\psi_{t,n}=\psi_{t,n-1}+\dot\psi_{t,n-1}/f,\qquad
p_{t,n}=p_{t,n-1}+R_z(\psi_{t,n-1})\,v^h_{t,n-1}/f,\qquad n=1,\ldots,E,
\label{eq:integration}
\end{equation}
where frame $0$ is the last frame $y_{t-1,E}$ of the previous block and $R_z(\psi)$ rotates the heading
frame into the world frame. This integration is exact, since $v^h$ and $\dot\psi$ are
forward differences. Since the fresh noise $\varepsilon$ is an input, $P_\theta$ itself is
deterministic. Apart from its clean leading block, $X_{t+1}$ is still noisy, so the window
carries noise from step to step. Each noisy frame splits into a clean estimate and a noise
estimate, $x_n^{\tau_n}=(1-\tau_n)\hat x_n+\tau_n\hat\varepsilon_n$, with
$\hat x_n=x_n^{\tau_n}-\tau_n\hat v_n$ and $\hat\varepsilon_n=x_n^{\tau_n}+(1-\tau_n)\hat v_n$,
and the Euler step of \cref{eq:euler-step} moves each frame along the straight line between
them. The model thus emits 0.2\,s of motion per network evaluation. Requests are attached to
frames and shift with them. The initial window $X_0$ is a real motion window re-noised to the
staircase levels, as in all our experiments, or pure noise that a short warm-up rollout
brings to these levels. One planning step costs one network evaluation, which takes 2.1\,ms at batch size 1. At large
batch, one H200 generates about 9.8k seconds of motion per second (\cref{sec:exp-prior}). This speed
is what makes it affordable to keep \fomo inside the RL loop.

\section{TD Motion Diffusion}
\label{sec:rl}
\label{sec:method}

We cast motion generation with \fomo as a sequential decision problem
(\cref{fig:method-overview}). We learn a critic that
scores the live plan, and that critic chooses the action. The action has two parts, a request,
which acts as a compact geometric command such as walking forward, and a noise edit, which
changes the noise in the world model's window. \Cref{sec:td-planning} introduces the
notation and the decision problem. It places the tracker and the robot physics
inside the transition and adds the state of the robot to the decision problem, which makes
the planning kinodynamic. \Cref{sec:practical} gives a practical algorithm that works with
any off-policy actor--critic trained on offline and online data, and explains where the
learning signal of the critic comes from. Recorded motion provides reward only for goals that a clip itself
reaches, and TD learning propagates this reward to the rest of the state space. Controlling the
noise directly is a high-dimensional control problem, so we introduce Rolling Value Guidance
(RVG, \cref{sec:gfql}), which computes the noise edit from the gradient of the critic.
With Flow Q-Learning (FQL)~\citep{fql} as
the learner, we call the result Guided FQL (GFQL).

\subsection{Kinodynamic motion diffusion as a decision problem}
\label{sec:td-planning}
\label{sec:grounding}
\label{sec:hybrid-data}

\paragraph{Notation.}
A goal-conditioned Markov decision process (MDP) is a tuple
$(\mathcal{S},\mathcal{A},\mathcal{G},P,r,\gamma,\mu_0)$ with state space $\mathcal{S}$,
action space $\mathcal{A}$, goal space $\mathcal{G}$, transition kernel $P(s'\mid s,a)$,
reward function $r(s,a,g)$, discount factor $\gamma\in[0,1)$ and a distribution $\mu_0$ over
initial states and goals. An episode draws $(s_0,g)\sim\mu_0$ and keeps its goal
$g\in\mathcal{G}$. At step $t$, the agent observes the state $s_t\in\mathcal{S}$, samples an
action $a_t\sim\pi(\cdot\mid s_t,g)$ from its policy $\pi$, receives the reward
$r(s_t,a_t,g)$ and moves to the next state $s_{t+1}\sim P(\cdot\mid s_t,a_t)$. The policy
maximises the expected discounted return
$J(\pi)=\mathbb{E}\big[\sum_{t=0}^{\infty}\gamma^t\,r(s_t,a_t,g)\big]$.
Its action-value function $Q^\pi(s,a,g)$ is the expected return after taking $a$ in $s$ and
then following $\pi$ towards $g$, and it satisfies the Bellman equation
\begin{equation}
Q^\pi(s,a,g)=r(s,a,g)+\gamma\,\mathbb{E}_{s'\sim P(\cdot\mid s,a),\;a'\sim\pi(\cdot\mid s',g)}
\big[Q^\pi(s',a',g)\big].
\label{eq:bellman}
\end{equation}
We cast motion generation with
\fomo as such an MDP, in which one step is one planning step of \fomo that a tracker executes
on the robot, and call the task \emph{robot goal reaching}. The state contains the
rolling window and the state of the robot, and the action consists of a request and a noise
edit of the window.
The update of \fomo is deterministic, so the only randomness it adds to the transition is the
fresh noise appended at the horizon.
The following paragraphs define each element.

\paragraph{State and goal.}
Let $X_t$ be the rolling window of \cref{sec:interfaces} at planning step $t$. The state is
\begin{equation}
s_t=\big[\,X_t,\;y_{t-1,E},\;y^R_t\,\big],
\label{eq:planning-state}
\end{equation}
the window together with the last emitted frame, which places it in the world frame, and
$y^R_t$, the state of the robot at planning step $t$, with its configuration and velocities.
The last emitted frame $y_{t-1,E}$ is the reference pose that the robot is currently tracking.
We write $s(X)$ for the state whose window is $X$. The goal $g$ is a whole-body pose in the
world frame. To draw it, we sample a random frame from the dataset, rotate its pelvis heading
uniformly over $360^\circ$ and place it uniformly within $\pm6$\,m of the start. The policy
and the critic read the goal relative to the measured robot, not to the plan
(\cref{app:rl}).

\paragraph{Action.}
The action $a_t=(\request_t,\Delta_t)$ consists of a request $\request_t$ and a noise
edit $\Delta_t\in\mathbb{R}^{N\times C}$, which changes the noise in the window and is zero on
its clean frames. The two parts
are of different kinds. The request is compact and geometrically interpretable, such as
walking forward at 1\,m/s. The noise in the window is high-dimensional and decides
everything the request leaves open. A forward velocity, for instance, can be achieved by many motions, with different
step lengths, foot placements and arm swings, and the noise selects one of them. Not all of
them serve the task equally well, so the noise has to be controlled, which is what the
noise edit does (\cref{sec:gfql}). The request can be any request of \cref{sec:obs}, over any
channels and frames.
\Cref{app:protocol} gives the request used in our experiments, and
\cref{sec:exp-action-space} compares several choices.

\paragraph{Transition.}
One planning step is one update of the world model, which a tracker then executes on the
robot. A policy $\pi$ picks the action
$a_t=(\request_t,\Delta_t)\sim\pi(\cdot\mid s_t,g)$. The noise edit is applied to the
window, $\tilde X_t=X_t(\hat\varepsilon_t+\Delta_t)$, where $X_t(\varepsilon)$ is the window
whose noise is $\varepsilon$ under the split of \cref{sec:interfaces} with the clean estimates
held fixed, and $\hat\varepsilon_t$ is its current noise estimate. The update $P_\theta$ of
\cref{eq:update} then turns the edited window and the request into the next window and the
emitted block of $E=10$ reference frames,
$(X_{t+1},y_t)=P_\theta(\tilde X_t,y_{t-1},\request_t,\varepsilon_t)$, with fresh noise
$\varepsilon_t\sim\mathcal{N}(0,I)$. A frozen tracker $\mu_{\mathrm{trk}}$ executes the
emitted block $y_t$ on a simulated Unitree G1 at 50\,Hz,
\begin{equation}
u_{t,j}=\mu_{\mathrm{trk}}(y^R_{t,j},y_{t,j:j+H}),\qquad
y^R_{t,j+1}\sim P_{\mathrm{phys}}(\cdot\mid y^R_{t,j},u_{t,j}),\quad j=1,\ldots,E,
\label{eq:robot-transition}
\end{equation}
starting from $y^R_{t,1}=y^R_t$ and ending in $y^R_{t+1}=y^R_{t,E+1}$. SONIC~\citep{sonic}
also reads a preview of about 1\,s of the reference (\cref{app:protocol}).
One planning step thus covers 0.2\,s, and an episode lasts at most 32\,s. The
distribution $\mu_0$ draws the initial window $X_0$ as a random BONES window,
noised to the staircase levels, and the goal as described above. It
places the robot exactly in the pose of the window's first frame, with its joint and root
velocities. We use a sparse reward, given only when the robot reaches the goal or fails
(\cref{sec:exp-setup}).

\subsection{Practical Algorithm}
\label{sec:practical}
\label{sec:action-value-learning}
\label{sec:fql}
\label{sec:td-data}

A request is a partial observation of the motion itself (\cref{sec:obs}), so every
recorded clip is a trajectory of this decision problem whose requests can be read from its
frames. An \emph{in-distribution} goal is a later pose of the same clip, and the transitions
in which the robot reaches it are the demonstrations $\mathcal{M}$, which are all that
in-distribution conditioning can use. The key step is to give the same transitions
\emph{random goals}, which carry no reward of their own. Both kinds form the offline data
$\mathcal{D}_{\mathrm{off}}$ (\cref{sec:exp-setup}).

Any off-policy actor--critic that learns from offline data and from its own online
experience can provide the critic and the request policy, and RVG changes none of its losses.
\Cref{alg:practical} gives the resulting loop. The critic $Q_\psi$ takes a TD step on the
mixed batch (line~\ref{alg:critic}), which passes the reward of the demonstrations on to
the random goals (\cref{sec:exp-recipe}). The request policy $\pi_\omega$ takes a step that
increases the critic, while a behaviour-cloning (BC) term keeps it close to the
demonstrations $\mathcal{M}$ (line~\ref{alg:actor}), as is common in offline-to-online
RL~\citep{td3bc,fql}. Without the BC term, the policy can exploit errors of the critic at
requests that the offline data does not cover. With FQL~\citep{fql} as the learner, we call
the method Guided FQL (GFQL). TD3+BC~\citep{td3bc} and FQL without guidance serve as
baselines (\cref{sec:exp-algos}), and \cref{app:rl} gives both learners in full.

\begin{algorithm}[!t]
\caption{TD Motion Diffusion with Rolling Value Guidance, for any off-policy actor--critic.}
\label{alg:practical}
\footnotesize
\begin{algorithmic}[1]
\Require frozen kinematic world model $P_\theta$ and tracker $\mu_{\mathrm{trk}}$, offline data
$\mathcal{D}_{\mathrm{off}}$ with
demonstrations $\mathcal{M}$, critic $Q_\psi$ with target $Q_{\bar\psi}$, request policy
$\pi_\omega$, guidance strength $\eta$
\State $\mathcal{D}_{\mathrm{on}}\gets\emptyset$, and draw $(s_0,g)\sim\mu_0$
\For{$t=0,1,2,\ldots$}
  \State $\request_t\sim\pi_\omega(\cdot\mid s_t,g)$ \Comment{request from the unedited state}
  \State $\tilde X_t\gets X_t+\eta\,\boldsymbol{\tau}\odot D/\operatorname{RMS}_C(D)$, with
    $D$ the gradient of $Q_\psi$ in $X_t$ \Comment{RVG, \cref{eq:value-guidance}}
  \State $(X_{t+1},y_t)\gets P_\theta(\tilde X_t,y_{t-1},\request_t,\varepsilon_t)$ with
    $\varepsilon_t\sim\mathcal{N}(0,I)$ \Comment{\cref{eq:update}}\label{alg:step}
  \State Execute $y_t$ on the robot with the tracker $\mu_{\mathrm{trk}}$
    \Comment{\cref{eq:robot-transition}}
  \State Observe $r_t$ and $s_{t+1}$, and add $(s_t,\request_t,r_t,s_{t+1},g)$ to
    $\mathcal{D}_{\mathrm{on}}$
  \For{each of $U$ updates}
    \State Sample a batch $\mathcal{B}$, half from $\mathcal{D}_{\mathrm{off}}$ with relabelled
      goals and half from $\mathcal{D}_{\mathrm{on}}$
    \State Critic: TD step towards $r+\gamma\,Q_{\bar\psi}(s',\request',g)$ with
      $\request'\sim\pi_\omega(\cdot\mid s',g)$ \Comment{\cref{eq:bellman}}\label{alg:critic}
    \State Policy: step that increases $Q_\psi$, with a BC term on $\mathcal{M}$
      \label{alg:actor}
  \EndFor
\EndFor
\end{algorithmic}
\end{algorithm}

\paragraph{State feature.}
Both networks read the window $X$ through a feature $h_\theta(X)\in\mathbb{R}^{512}$ of the
frozen world model, a pooled hidden state of its transformer (\cref{app:rl}). The feature is
differentiable, so RVG can take the gradient of the critic with respect to the window
(\cref{eq:value-guidance}).

\subsection{Controlling the noise via Rolling Value Guidance}
\label{sec:gfql}
\label{sec:value-guidance}

The noise edit acts on the four noisy blocks of the window, $40\times76=3{,}040$ dimensions.
Learning a policy over it would make the action space too large for practical RL. We instead
compute the noise edit from the gradient of the critic, as value-guided diffusion
does~\citep{diffuser,qgpo}, and make the guidance autoregressive, which we call Rolling Value
Guidance (RVG).

\paragraph{The edited window.}
By the split of \cref{sec:interfaces}, frame $n$ carries its noise with the weight $\tau_n$,
so the edited window of \cref{sec:td-planning} is
\begin{equation}
\tilde X_t=X_t(\hat\varepsilon_t+\Delta_t)=X_t+\boldsymbol{\tau}\odot\Delta_t.
\label{eq:edit-window}
\end{equation}
The kinematic world model only sees the edited window, so an edit has exactly the effect of a
change of the state. RVG chooses the edit that increases the critic
$Q_\psi(s(\tilde X_t),\request_t,g)$ at the request $\request_t$ of the policy.

\paragraph{A trust region on the noise.}
The edit has to stay small, since the frozen kinematic world model has only been trained to
denoise Gaussian noise. At every noise level, a training frame is a clean frame with the
weight $1-\tau_n$ plus a draw $\varepsilon_n$ of standard Gaussian noise with the weight
$\tau_n$ (\cref{eq:diffusion-forcing}). A lower level thus only lowers the weight of the noise
in the frame, and the noise $\varepsilon_n$ itself is standard Gaussian at every level. We
therefore take the noise in frame $n$ to be Gaussian with unit covariance in all four noisy
blocks, $p_n=\mathcal{N}(\mu_n,I)$, where the mean $\mu_n$ allows for the edits of earlier
steps (\cref{app:rvg-proof}). We
choose the edit by a KL-constrained improvement step, as in REPS and MPO~\citep{reps,mpo}.
Among all distributions $q$ of the noise of the window whose frame marginals $q_n$ stay within
a KL budget $\delta$ of $p_n$, we seek the one with the highest value,
\begin{equation}
\max_q\;\mathbb{E}_{\varepsilon\sim q,\,\pi}\Big[Q_\psi\big(s(X_t(\varepsilon)),\request_t,g\big)\Big]
\quad\text{s.t.}\quad
\mathrm{KL}\big(q_n\,\|\,p_n\big)\le\delta\quad\text{for every noisy frame } n.
\label{eq:rvg-trust-region}
\end{equation}
To first order around the current noise $\hat\varepsilon_t$, the critic is linear in the
noise,
\begin{equation}
Q_\psi\big(s(X_t(\varepsilon)),\request_t,g\big)\approx Q_\psi\big(s(X_t),\request_t,g\big)
+\sum_n b_n^\top\big(\varepsilon_n-\hat\varepsilon_{t,n}\big),
\qquad
b_n=\tau_n\,\nabla_{x_n}Q_\psi,
\label{eq:rvg-linear}
\end{equation}
where the gradient is taken at the current window and the factor $\tau_n$ follows from
\cref{eq:edit-window}. For a linear critic, the problem has a closed-form solution.

\begin{proposition}\label{prop:rvg}
Let the critic be linear in the noise of the window,
$Q_\psi\big(s(X_t(\varepsilon)),\request_t,g\big)=Q_0+\sum_n b_n^\top\varepsilon_n$ with
$b_n\neq0$ for every noisy frame $n$, and let $p_n=\mathcal{N}(\mu_n,I)$. Then
\cref{eq:rvg-trust-region} is solved by
\begin{equation}
q_n=\mathcal{N}(\mu_n+\Delta_n,\,I)
\qquad\text{with}\qquad
\Delta_n=\sqrt{2\delta}\,\frac{b_n}{\|b_n\|_2}
\label{eq:rvg-solution}
\end{equation}
for every noisy frame $n$, and every constraint is active.
\end{proposition}

The proof is in \cref{app:rvg-proof}. Since $q_n$ is $p_n$ shifted by $\Delta_n$, adding $\Delta_n$ to the noise that
is already in the window gives a sample of it, so the noise edit of frame $n$ is
$\Delta_{t,n}=\Delta_n$, and no noise is resampled. We write the budget as
$\delta=\tfrac12\eta^2C$, where the guidance strength $\eta$ is the root mean square (RMS) of
the shift over the $C$ channels of a frame. With the gradient $b_n$ of \cref{eq:rvg-linear},
\cref{eq:edit-window} then becomes a step on the window,
\begin{equation}
\tilde X_t=X_t+\eta\,\boldsymbol{\tau}\odot\frac{D}{\operatorname{RMS}_C(D)},
\qquad
D=\nabla_{X_t}\,Q_\psi\big(s(X_t),\request_t,g\big),
\label{eq:value-guidance}
\end{equation}
where $\operatorname{RMS}_C$ is the RMS of each frame's gradient over its channels. In
practice, $D$ is computed at a fresh request of the policy, and the gradient also passes
through the policy (\cref{app:rl}). Clean frames never move, and the noisiest frames move
most. RVG takes one such step per planning step, with $\eta\in\{0.04,0.075\}$, so a frame is edited four times
before it is emitted, and the total shift is bounded as well
(\cref{cor:rvg-total}).

\paragraph{Relation to value guidance.}
Classifier and value guidance~\citep{classifierguidance,diffuser} and QGPO~\citep{qgpo}
multiply the gradient by a fixed guidance scale or
temperature, so the size of the shift grows with the gradient. We instead impose a KL budget
per frame, which fixes the size of every step. Steps of fixed size along the normalised
gradient (\cref{app:related}) are also used in training-free guidance~\citep{dsg,trustsampling} and, recently, with
critics~\citep{fmq,qpilots}.

\section{Experiments}
\label{sec:experiments}

We evaluate TD Motion Diffusion on robot goal reaching and ask two questions. Does it reach
goals more reliably than a state-of-the-art motion diffusion planner that drives the same
tracker, both in open loop and when the loop is closed around the planner? Which parts of the learning signal of \cref{sec:td-data} are needed, and what does
RVG add?
\Cref{sec:exp-setup} describes the setup, \cref{sec:exp-ardy} answers the first question and
\cref{sec:exp-recipe} the second.
\Cref{sec:exp-prior} then compares the kinematic world model itself with the state of the
art.

\begin{figure}[t]
\setlength{\rrlab}{0.024\textwidth}%
\setlength{\rrsep}{0.006\textwidth}%
\setlength{\rrw}{\dimexpr(\textwidth-\rrlab-3\rrsep)/4\relax}%
\rrrow{(a) Sequence of goals}{%
  \rrchain[{\node[rrtag, text=rrstart, anchor=west] at (0.545,0.47) {start};
            \node[rrtag, text=rrgoal, anchor=east] at (0.225,0.40) {goal};
            \node[rrtag, anchor=north west] at (0.022,0.972) {room camera};
            \node[rrtag, anchor=south west] at (0.61,0.675) {headset view};}]{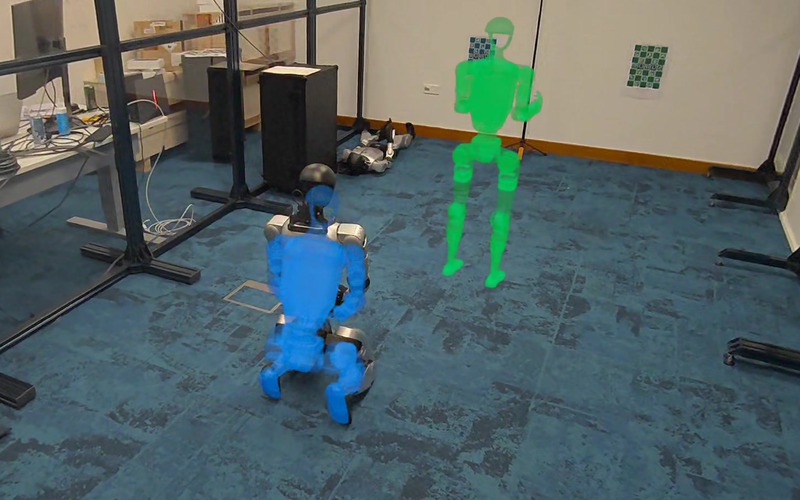}{0--5.5\,s}\rrgap
  \rrchain{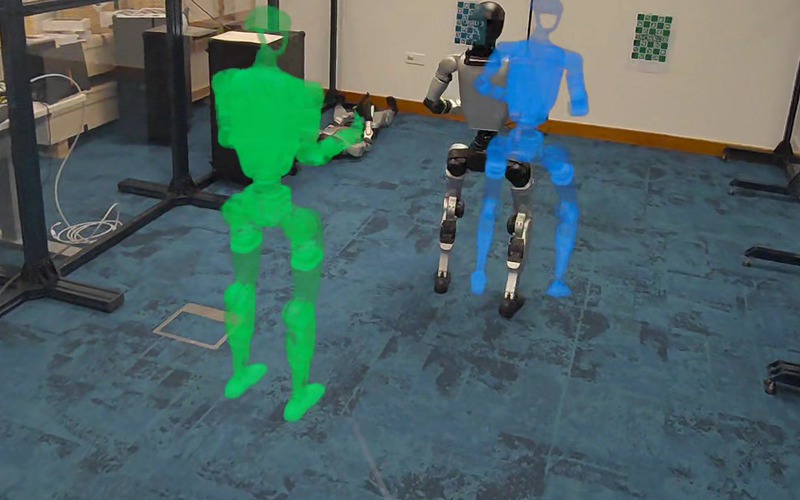}{5.5--9.8\,s}\rrgap
  \rrchain{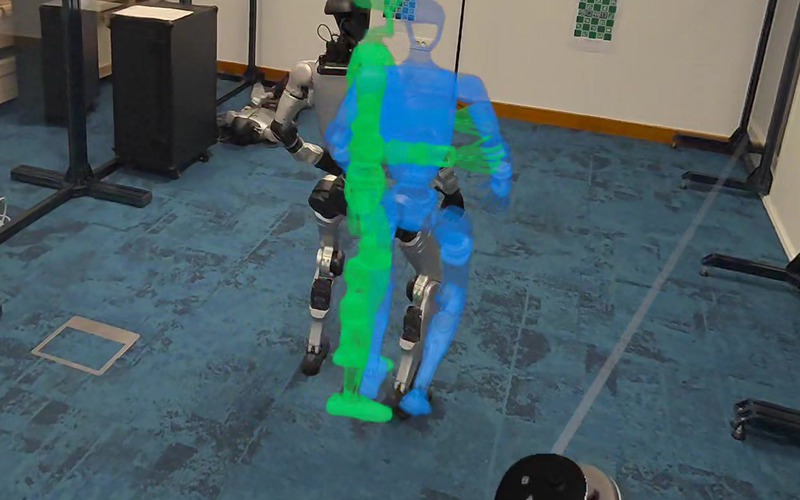}{9.8--15.3\,s}\rrgap
  \rrchain{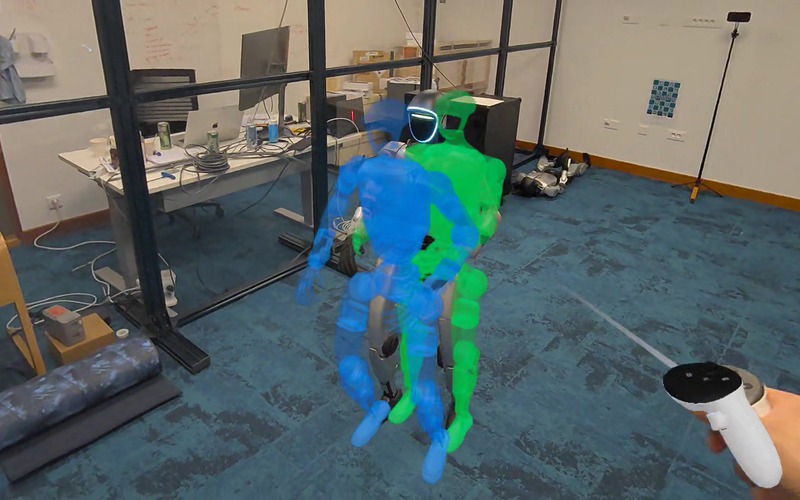}{15.3--21\,s}}\\[2\rrsep]
\rrrow{(b) Living room}{%
  \rrframe[{\node[rrtag, anchor=north west] at (0.022,0.972) {headset view};
            \node[rrtag, anchor=west] at (0.44,0.69) {robot};
            \node[rrtag, text=rrgoal, anchor=west] at (0.775,0.665) {goal};}]%
    {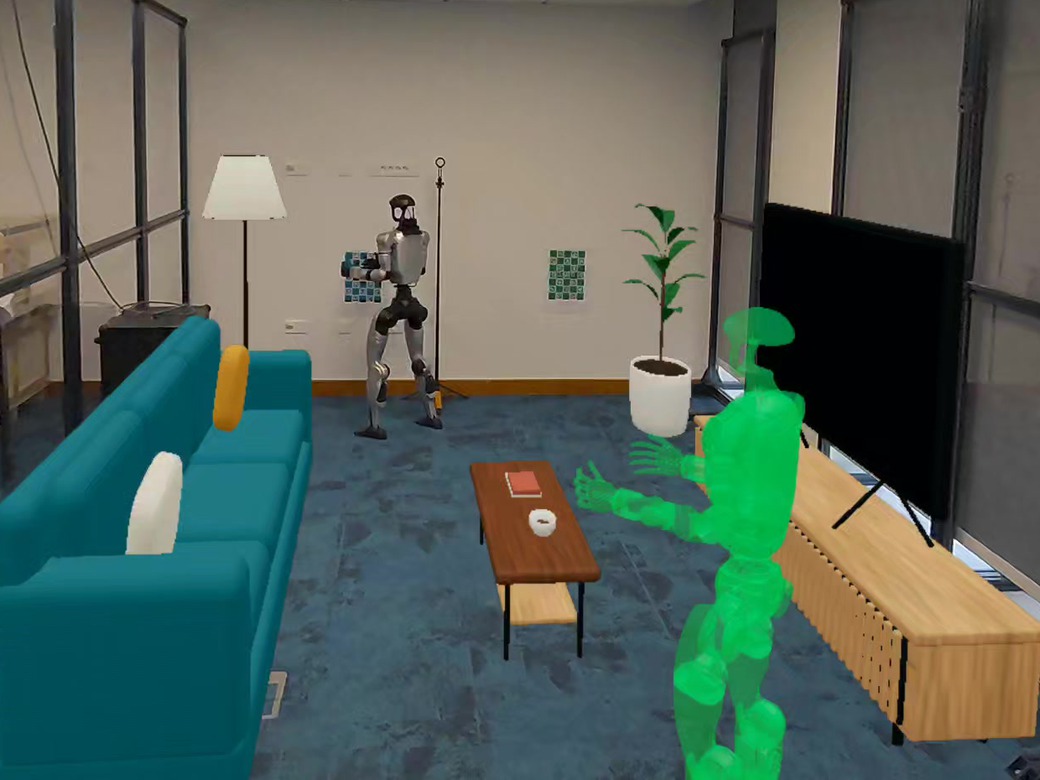}{0.75}{0\,s}\rrgap
  \rrframe{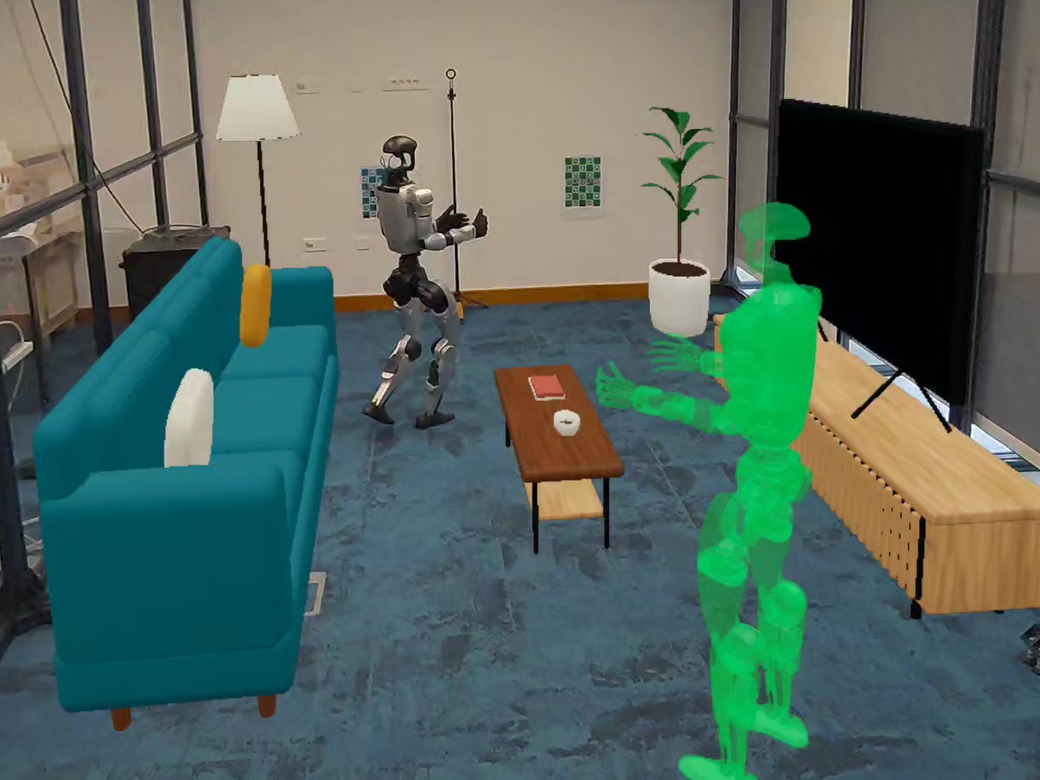}{0.75}{5\,s}\rrgap
  \rrframe{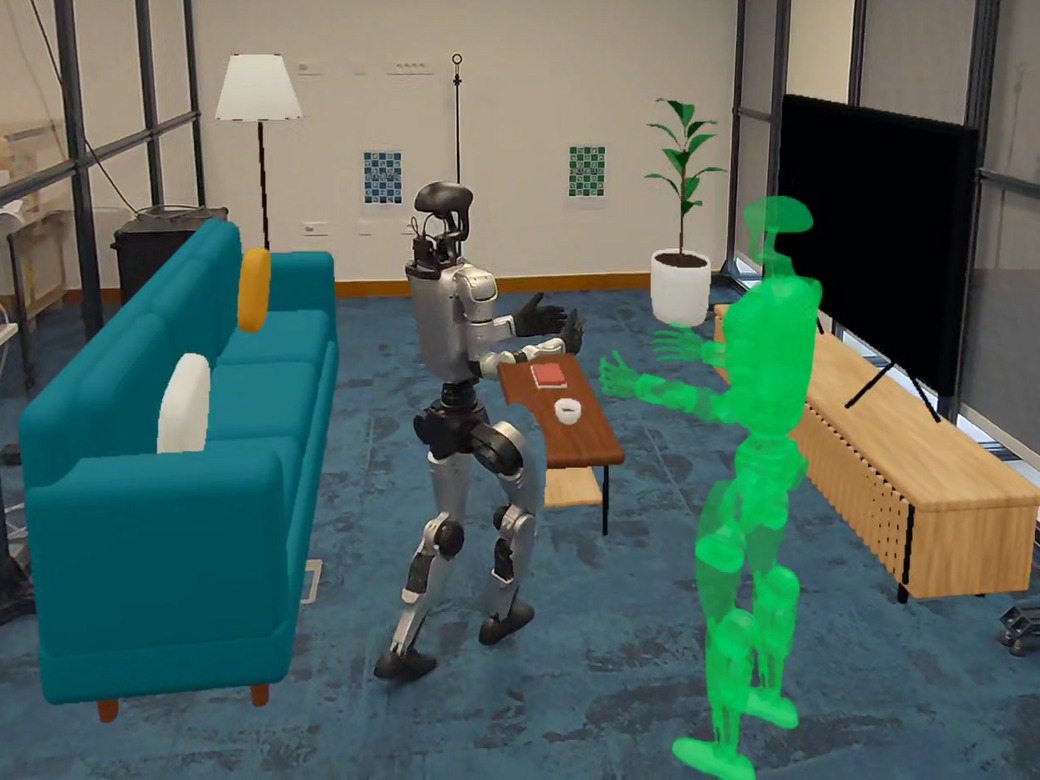}{0.75}{7\,s}\rrgap
  \rrframe{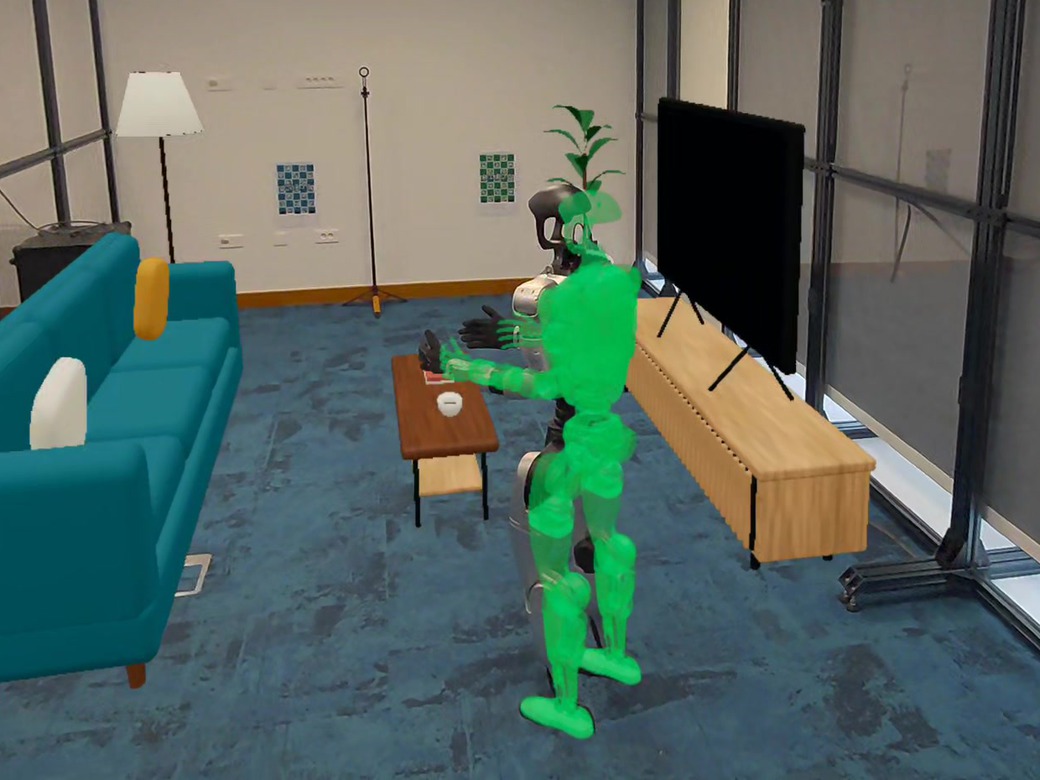}{0.75}{13\,s}}\\[2\rrsep]
\rrrow{(c) Kitchen}{%
  \rrframe[{\node[rrtag, anchor=north west] at (0.022,0.972) {headset view};
            \node[rrtag, text=rrgoal, anchor=east] at (0.355,0.80) {goal};
            \node[rrtag, anchor=west] at (0.625,0.40) {robot};}]%
    {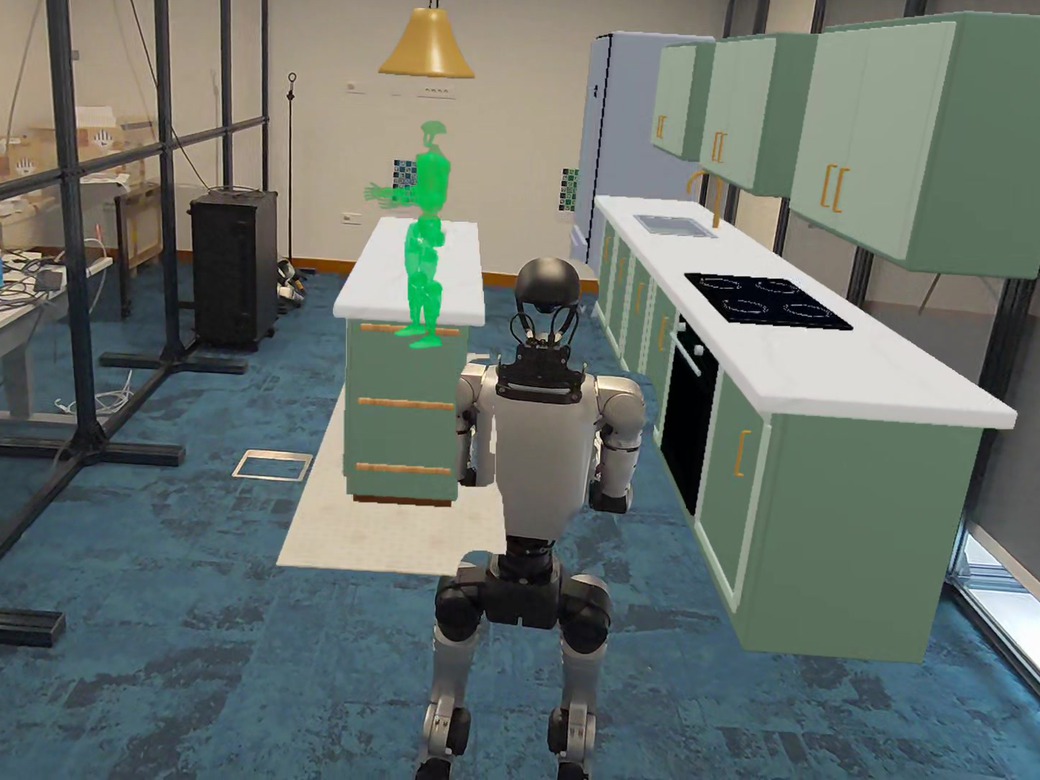}{0.75}{0\,s}\rrgap
  \rrframe{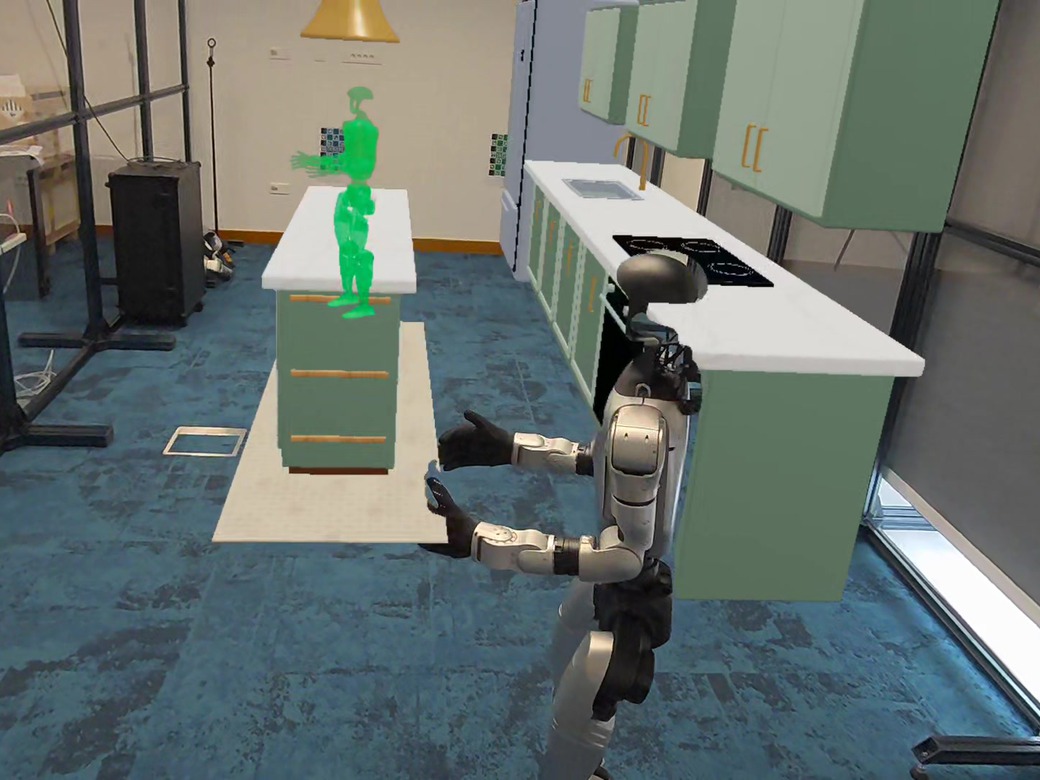}{0.75}{3\,s}\rrgap
  \rrframe{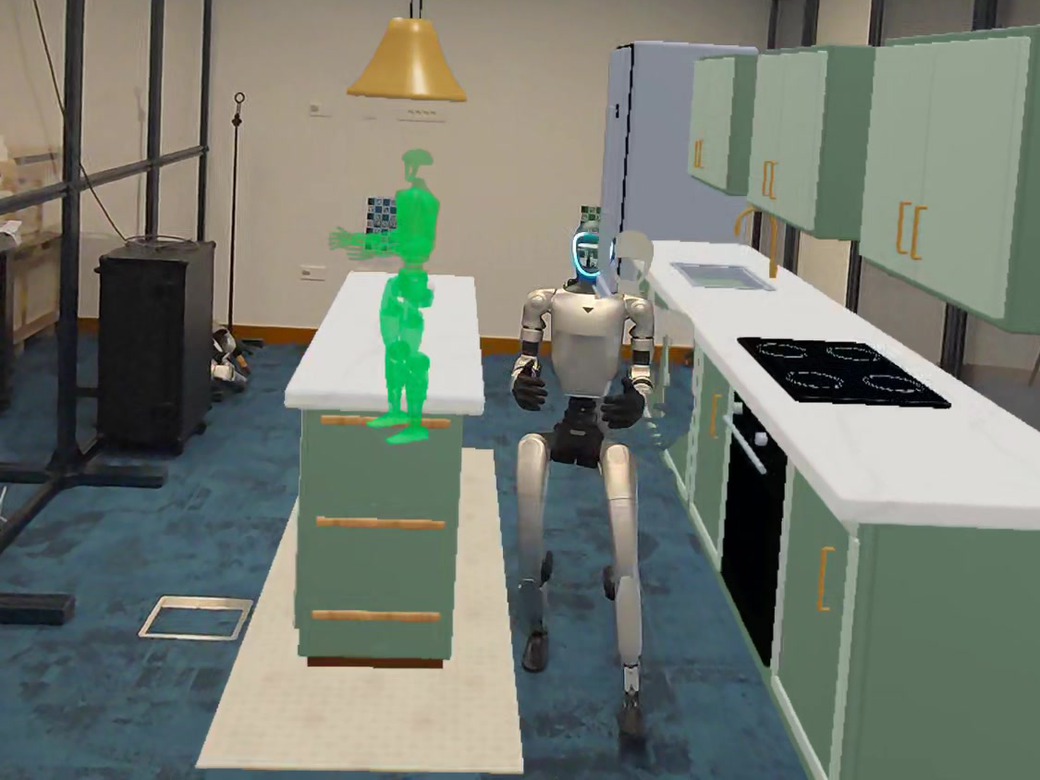}{0.75}{7\,s}\rrgap
  \rrframe{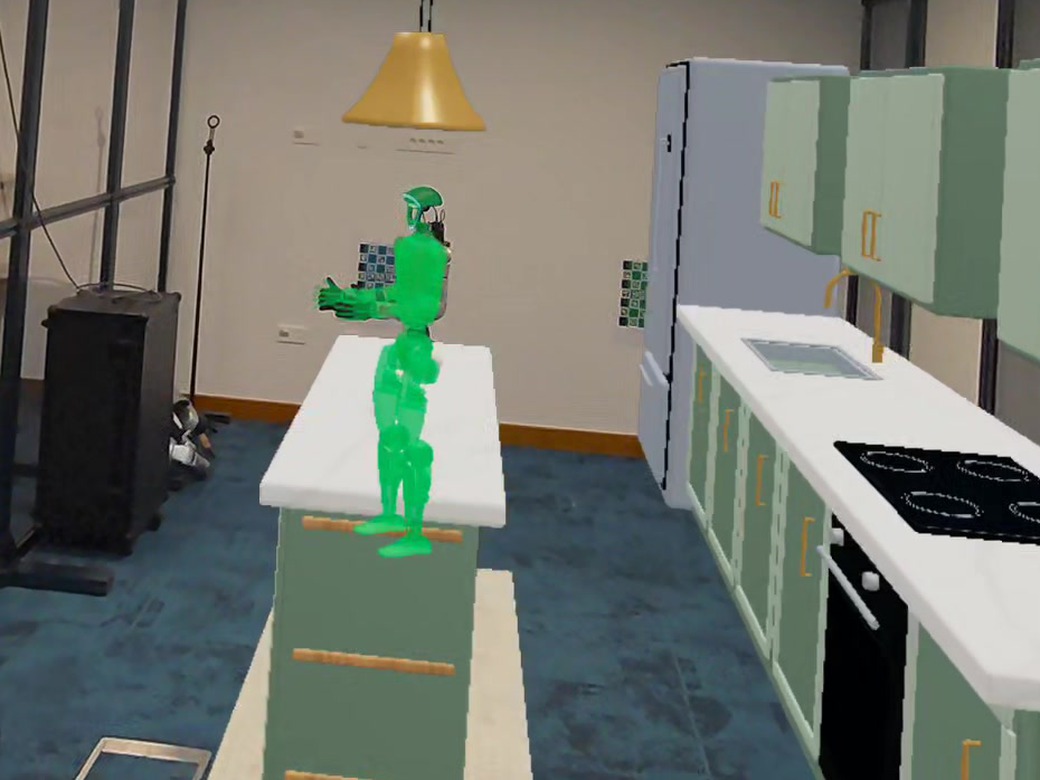}{0.75}{14\,s}}
\caption[Goal reaching on the real robot.]{Goal reaching on the real robot, with goals placed in
mixed reality. (a) An operator who wears a Meta Quest headset places one goal pose after another
with its controller. Each image overlays frames of a room camera over the stretch between two
goals, from the pose in which the robot starts (orange outline), through faint poses on the way,
to the pose in which it comes to rest (green outline). The final pose of one image is the start
pose of the next. The insets show the view through the headset after the goal is placed, with
the goal in green and the plan of the world model in blue. The robot starts on its knees, gets
up and follows six goals in 30\,s, of which the first four are shown. (b), (c) Two further
runs, seen through the headset, in which virtual furniture stands between the robot and the
goal. In the living room (b), the robot walks around the coffee table and has reached the goal
at 13\,s. In the kitchen (c), the goal is behind the island. The robot turns, walks along the
island and around its far end, and has reached the goal at 14\,s.

}
\label{fig:real-robot}
\end{figure}

\subsection{Setup}
\label{sec:exp-setup}

\paragraph{Our setup.}
All experiments are robot goal reaching (\cref{sec:grounding}) with a simulated Unitree G1,
with the start and the goal drawn independently from BONES. We evaluate on the \emph{plane}, in a
\emph{room} with walls, which is a scan of our lab, and in the same room furnished as a
\emph{kitchen} and as a \emph{living room}, where virtual furniture blocks the
straight path (\cref{fig:real-robot}). There, we only place the furniture in the simulator and give the
policy and the critic the robot's pose in the room and the position and size of each piece of furniture (\cref{app:rl}). Every method is evaluated on the same fixed pairs. The world model is \fomo trained on BONES for 3M steps, and the
request has the 20 dimensions of
\cref{app:protocol}. The tracker is SONIC~\citep{sonic} unless stated, and we also use our own
DAgger tracker trained on BONES and a weaker one trained on walking only
(\cref{app:protocol}). We compare GFQL
($\eta=0.075$ unless stated) with FQL, which is GFQL without RVG, and with TD3+BC. Each
learner is trained for 1M updates with three seeds and reported at its best checkpoint on the
evaluation set of its task.
An episode succeeds when the pelvis of the robot reaches the goal in planar position and
full 3D orientation (\cref{eq:robot-success}), within 10\,cm / $10^\circ$ or 5\,cm /
$5^\circ$ on the plane, 10\,cm / $10^\circ$ in the room and 20\,cm / $20^\circ$ in the
furnished rooms. The reward is sparse, with $+100$ on success, $-100$ on failure and zero
otherwise. In the rooms, a failure is any contact with a wall or an obstacle, while falls do
not end the episode.
The frozen tracker executes every recorded clip in the simulator once, which gives about
4.4M offline transitions. The request of a transition is read from the recorded frames, and
its noise edit is zero. We label the goal by hindsight relabelling~\citep{her}. With
probability 0.2 it is the in-distribution goal, the pose up to 160 steps later in the same
clip, and with probability 0.8 a random goal. The current policy collects the online
transitions, and following RLPD~\citep{rlpd}, every batch is an equal mixture of offline and
online transitions. In the furnished rooms, we place recorded chunks at random in the room,
and a chunk is a success if it reaches its last frame without contact and a failure if it
touches the furniture or a wall (\cref{app:rl}).

\paragraph{Ardy.}
We compare against Ardy~\citep{ardy} on the same pairs and with the same trackers.
Ardy is controlled by in-distribution conditioning. It is trained with keyframes taken
from the motion it has to generate, and it stands for the alternative of giving the
generator itself the long horizon, with a model more than five times the size of \fomo. Ardy
receives the goal as a keyframe, either its planar position and heading (\emph{xy + yaw}) or
the full goal pose (\emph{xy + yaw + pose}). In \emph{open loop}, the tracker executes
its reference. In \emph{reanchor}, the goal is shifted
before every block by the planar offset between the robot and the plan, and in
\emph{replan}, Ardy's motion history is replaced
by the robot's measured motion (\cref{app:protocol}).

\paragraph{Real robot.}
We also run GFQL ($\eta=0.075$) with SONIC on a real Unitree G1, as a qualitative
demonstration (\cref{fig:real-robot}). An operator who wears a Meta Quest headset places goal
poses with its controller. The headset and the robot each localise themselves in their own
SLAM map, and the two maps are not aligned. We place four ArUco markers~\citep{aruco} in the
room, which give an initial guess of the transformation between the maps, and refine it with
the iterative closest point (ICP) algorithm~\citep{icp} on the two point clouds. The first
marker defines the origin of the frame that the headset and the robot then share. In this
frame, the robot receives the goals of the operator and knows the walls of the room and the
virtual furniture that the headset shows, which stands at the same place as in simulation.
In simulation and on the real robot alike, the agents do not perceive the furniture. They
observe the robot's pose in the room and the furniture of the known layout, and each of them was trained for one layout.

\subsection{Main Results}
\label{sec:exp-ardy}
\label{sec:exp-trackers}
\label{sec:exp-closed-loop}

\Cref{tab:main-plane} gives the success rates of all methods.

\begin{table}[t]
\centering
\scriptsize
\setlength{\tabcolsep}{2pt}
\begin{tabular*}{\linewidth}{@{\extracolsep{\fill}}lccccccccc@{}}
\toprule
\makebox[0pt][l]{\textbf{(a) Comparison}} & \multicolumn{3}{c}{Plane, 10 cm / 10$^\circ$} & \multicolumn{3}{c}{Plane, 5 cm / 5$^\circ$} & Room & \multicolumn{2}{c}{Furniture} \\
\cmidrule(lr){2-4}\cmidrule(lr){5-7}\cmidrule(lr){8-8}\cmidrule(lr){9-10}
 & SONIC & DAgger & Walk.\ DAgger & SONIC & DAgger & Walk.\ DAgger & SONIC & Kitchen & Living room \\
\midrule
\multicolumn{10}{@{}l}{\emph{TD Motion Diffusion, closed loop}} \\
GFQL (ours) & \textbf{0.946}{\tiny$\pm$0.003} & \textbf{0.903}{\tiny$\pm$0.003} & 0.821{\tiny$\pm$0.007} & \textbf{0.857}{\tiny$\pm$0.001} & \textbf{0.801}{\tiny$\pm$0.009} & \textbf{0.671}{\tiny$\pm$0.020} & \textbf{0.831}{\tiny$\pm$0.003} & \textbf{0.942}{\tiny$\pm$0.003} & \textbf{0.943}{\tiny$\pm$0.004} \\
GFQL, $\eta{=}$0.04 & 0.926{\tiny$\pm$0.005} & 0.877{\tiny$\pm$0.002} & \textbf{0.822}{\tiny$\pm$0.005} & 0.814{\tiny$\pm$0.013} & 0.713{\tiny$\pm$0.063} & -- & 0.810{\tiny$\pm$0.001} & 0.925{\tiny$\pm$0.008} & 0.936{\tiny$\pm$0.003} \\
FQL & 0.850{\tiny$\pm$0.003} & 0.803{\tiny$\pm$0.005} & 0.759{\tiny$\pm$0.006} & 0.024{\tiny$\pm$0.011} & 0.040{\tiny$\pm$0.002} & 0.065{\tiny$\pm$0.014} & 0.767{\tiny$\pm$0.002} & 0.838{\tiny$\pm$0.030} & 0.836{\tiny$\pm$0.025} \\
TD3+BC & 0.911{\tiny$\pm$0.002} & 0.797{\tiny$\pm$0.009} & 0.743{\tiny$\pm$0.011} & 0.284{\tiny$\pm$0.065} & 0.179{\tiny$\pm$0.001} & 0.059{\tiny$\pm$0.015} & 0.779{\tiny$\pm$0.009} & 0.016{\tiny$\pm$0.006} & 0.008{\tiny$\pm$0.001} \\
\addlinespace[3pt]
\multicolumn{10}{@{}l}{\emph{Ardy, xy + yaw + pose; open loop or closed loop (reanchor, replan)}} \\
Open loop & 0.108 & 0.054 & 0.034 & 0.026 & 0.010 & 0.007 & -- & -- & -- \\
Reanchor & 0.850 & 0.643 & 0.531 & 0.546 & 0.447 & 0.376 & 0.723 & -- & -- \\
Replan & 0.726 & 0.113 & 0.071 & 0.333 & 0.059 & 0.020 & 0.579 & -- & -- \\
\addlinespace[3pt]
\multicolumn{10}{@{}l}{\emph{Ardy, xy + yaw}} \\
Open loop & 0.076 & 0.033 & 0.019 & 0.008 & 0.004 & 0.002 & -- & -- & -- \\
Reanchor & 0.549 & 0.397 & 0.342 & 0.165 & 0.107 & 0.090 & 0.560 & -- & -- \\
Replan & 0.147 & 0.018 & 0.010 & 0.025 & 0.002 & 0.001 & 0.115 & -- & -- \\
\end{tabular*}\par\nointerlineskip
\begin{tabular*}{\linewidth}{@{\extracolsep{\fill}}lcccc@{}}
\midrule
\textbf{(b) Data ablation} & \multicolumn{2}{c}{Offline data only} & \multicolumn{2}{c}{Online data only} \\
\cmidrule(lr){2-3}\cmidrule(lr){4-5}
\emph{Training on one source of data} & with RVG & without RVG & TD3 & PPO \\
\midrule
Plane, 10 cm / 10$^\circ$, SONIC & 0.165{\tiny$\pm$0.001} & 0.032{\tiny$\pm$0.043} & 0.001 & 0.000 \\
\bottomrule
\end{tabular*}
\caption{Goal reaching on the robot, success rate. (a) Plane: 10,000 start/goal pairs drawn from BONES, per tracker
and precision. Room: the scanned room, 10\,cm / $10^\circ$, 10,000 pairs, any wall contact fails the episode.
Furniture: kitchen and living room, SONIC, 1,000 fixed pairs each with the straight path blocked, 20\,cm /
$20^\circ$, any contact ends the episode, sparse reward ($+100$ success, $-100$ contact). TD Motion Diffusion:
\fomo with the learner of each row (GFQL: $\eta=0.075$ unless stated), offline-to-online, replanning every 0.2\,s; agents are trained at each
precision and reported at their best checkpoint, mean $\pm$ s.d.\ over three seeds. Ardy: one sampling seed,
on pairs drawn with the same recipe, scored at 5\,cm on its 10\,cm episodes; open loop, the tracker executes
Ardy's reference, held at the goal; reanchor and replan close the loop around Ardy (\cref{sec:exp-setup}). Ardy is
not run in the furnished rooms: it has no input for the scene, and the straight path is blocked there by construction. LAFAN1 and
the split by posture: \cref{tab:closed-loop-posture}. (b) Training on one source of data alone. Offline data only is the
learner of the first row without online rollouts, evaluated with and without RVG; at 5\,cm it reaches no goal. Online data only
are TD3 and PPO without the recorded transitions.}
\label{tab:main-plane}
\label{tab:main-algos}
\end{table}

\paragraph{Open loop.}
A plan that reaches the goal is not enough when it is made without the robot. With the full
goal pose as a keyframe, Ardy's reference reaches the goal for 99.8\% of the pairs
(\cref{tab:main-ardy}). On the plane, the horizon itself is thus within reach of a
large generator with in-distribution conditioning. When SONIC executes this reference, the robot reaches 10.8\% of the
goals, and 5.4\% and 3.4\% with the two DAgger trackers. This is not specific to Ardy. GFQL
trained without the tracker, with success judged on its reference, generates references that
reach 94.7\% of the goals, and the robot reaches 16.3\% of them with SONIC
(\cref{tab:app-kin}). The tracker
follows a reference only approximately, and a reference that cannot react to the robot ends
where the robot is not.

\paragraph{Closing the loop around the planner.}
Feeding the robot state back to Ardy recovers much of this gap. With reanchor, Ardy reaches
85.0\% of the goals with SONIC at 10\,cm. This result depends strongly on the tracker and on
the precision, however. It drops to 64.3\% and 53.1\% with the two DAgger trackers, and to
54.6\% with SONIC at 5\,cm. Replan, which gives Ardy the measured motion of the robot as its
history, is worse than reanchor in every setting of \cref{tab:main-plane}. With the DAgger
trackers it reaches at most 11.3\% of the goals. Closing the loop tells the planner where the robot is, but not what
the robot and its tracker can execute.

\paragraph{TD Motion Diffusion.}
The critic of GFQL is trained on what the tracker achieves on the robot. GFQL reaches 94.6\%,
90.3\% and 82.1\% of the goals with the three trackers at 10\,cm. Its margin over Ardy with
reanchor grows as the tracker gets weaker, from 10 points with SONIC to 26 and 29 points with
the DAgger trackers. The margin is largest at high precision. At 5\,cm, GFQL reaches 85.7\%
with SONIC and Ardy 54.6\%, and the margin is at least 29 points for every tracker. In the
room, GFQL reaches 83.1\% and Ardy 72.3\%, and the same ordering holds for start and goal
poses drawn from LAFAN1, unseen by both models (90.0\% against 79.2\% with
SONIC). \Cref{tab:closed-loop-posture} splits these results by the posture of start and goal. The gain is largest when the robot starts on the floor. From a lying start on the
plane, GFQL reaches 92.1\%, and Ardy 36.3\% with reanchor and 49.1\% with
replan. Low or lying goals remain hard for both. On the plane, GFQL
reaches 62.2\% of the low and 36.2\% of the lying goals, and Ardy with reanchor 35.2\% and
27.1\%.
The furnished rooms show that awareness of the scene can be added without labelled data.
No clip was recorded in these rooms, and the frozen world model never sees the scene.
The straight path is blocked by construction, and the only reward about
the furniture is the sparse contact penalty. GFQL reaches 94\% of the goals in both layouts
and FQL 84\%. TD3+BC fails with the sparse reward and needs a dense one to reach 88\% and
90\% (\cref{tab:app-furniture}). A student distilled from the furniture agent, which sees
the room only through a depth camera on the head, keeps the success rate (96\% in both rooms),
degrades less than its teacher when the furniture is moved (87\% and 88\% against 77\% and 80\%
at the largest displacement), and still relies on RVG with its own distilled critic
(\cref{app:depth}).

\begin{table}[t]
\centering
\scriptsize
\setlength{\tabcolsep}{2pt}
\begin{tabular*}{\linewidth}{@{\extracolsep{\fill}}lccccccccc@{}}
\toprule
 & \multicolumn{3}{c}{Plane, BONES} & \multicolumn{3}{c}{Plane, LAFAN1} & \multicolumn{3}{c}{Room} \\
\cmidrule(lr){2-4}\cmidrule(lr){5-7}\cmidrule(lr){8-10}
 & GFQL (ours) & Reanchor & Replan & GFQL (ours) & Reanchor & Replan & GFQL (ours) & Reanchor & Replan \\
\midrule
Goal upright & \textbf{0.989}{\tiny$\pm$0.002} & 0.902 & 0.778 & \textbf{0.974}{\tiny$\pm$0.005} & 0.859 & 0.715 & \textbf{0.894}{\tiny$\pm$0.003} & 0.771 & 0.623 \\
Goal low & \textbf{0.622}{\tiny$\pm$0.070} & 0.352 & 0.270 & \textbf{0.452}{\tiny$\pm$0.071} & 0.285 & 0.188 & 0.177{\tiny$\pm$0.011} & \textbf{0.199} & 0.066 \\
Goal lying & \textbf{0.362}{\tiny$\pm$0.009} & 0.271 & 0.096 & \textbf{0.076}{\tiny$\pm$0.009} & 0.073 & 0.044 & 0.134{\tiny$\pm$0.016} & \textbf{0.228} & 0.154 \\
\addlinespace[3pt]
Start upright & \textbf{0.950}{\tiny$\pm$0.004} & 0.884 & 0.743 & \textbf{0.904}{\tiny$\pm$0.003} & 0.846 & 0.686 & \textbf{0.835}{\tiny$\pm$0.003} & 0.751 & 0.591 \\
Start low & \textbf{0.899}{\tiny$\pm$0.007} & 0.610 & 0.610 & \textbf{0.874}{\tiny$\pm$0.012} & 0.404 & 0.449 & \textbf{0.787}{\tiny$\pm$0.007} & 0.530 & 0.490 \\
Start lying & \textbf{0.921}{\tiny$\pm$0.009} & 0.363 & 0.491 & \textbf{0.860}{\tiny$\pm$0.013} & 0.230 & 0.349 & \textbf{0.786}{\tiny$\pm$0.016} & 0.317 & 0.409 \\
\bottomrule
\end{tabular*}
\caption{Success at 10\,cm / $10^\circ$ with SONIC, by the posture of the goal or of the start pelvis.
Reanchor and replan: Ardy with xy + yaw + pose. \emph{Lying}: tilted more than $45^\circ$; \emph{low}:
below 0.5\,m (sitting, kneeling, crouching). Upright, low and lying make up 91\%, 5\% and 4\% of the
10,000 pairs drawn from BONES, on the plane and in the room, and 91\%, 2\% and 7\% of those drawn from
LAFAN1 with the same recipe. Over all LAFAN1 pairs, GFQL reaches 0.900{\scriptsize$\pm$0.004}, Ardy 0.792 with reanchor and 0.657 with
replan. GFQL: mean $\pm$ s.d.\ over three seeds; Ardy: one sampling seed. The best method of each row
and block is in bold.}
\label{tab:closed-loop-posture}
\end{table}

\subsection{Ablations}
\label{sec:exp-recipe}
\label{sec:exp-algos}

We ablate the training data, RVG and the action of the policy. \Cref{tab:main-plane} holds
the numbers of the first two, and \cref{app:goal} those of the third.

\paragraph{Offline and online data.}
Recorded motion provides reward only for the goals that a clip itself reaches. A supervised
learner has no use for a random-goal transition, since it records no motion that reaches the
goal. The Bellman equation (\cref{eq:bellman}), in contrast, values such a transition by its
next state, so repeated backups pass the reward on to states from which no recorded motion
reaches the goal, across clips and over horizons that are bounded neither by the length of a
clip nor by the window of the world model.
Every source of \cref{sec:td-data} is needed. Without the recorded
transitions, the sparse reward is not found. TD3 and PPO, which train online only, reach at
most 0.1\% of the goals on the plane (\cref{tab:main-plane}b). Recorded transitions, in turn,
follow recorded motion, which the world model only approximates, and assume that every
request is obeyed exactly. They do not show
how the world model and the tracker respond to the policy's own requests, and with them alone, the agent reaches 16.5\% of the goals at
10\,cm with RVG and 3.2\% without it, and no goal at 5\,cm. With both, GFQL reaches 94.6\%
and 85.7\%. Steered by a
critic learned by TD, the references of \fomo, whose window is 1\,s, reach 94.7\% of the
goals when the learner is trained without the tracker (\cref{tab:app-kin}). Here the value
function, not the
generator, carries the horizon.

\paragraph{Rolling Value Guidance.}
At 10\,cm on the plane, every learner that uses the offline data reaches most goals, with
TD3+BC at 91.1\% and FQL at 85.0\% with SONIC (\cref{tab:main-plane}). At 5\,cm, TD3+BC and FQL fall to 28.4\% and
2.4\%, while GFQL holds 85.7\%. FQL is GFQL without RVG, so this difference is due to the
noise edit alone. A request leaves most of the motion open (\cref{sec:td-planning}), and
reaching a pose within 5\,cm and $5^\circ$ requires control over what it leaves open.

\paragraph{Action of the policy.}
If the noise edit controls what the request leaves open, the method should depend less on the
request itself. We test this in the room, for GFQL and for FQL, by weakening the request in
two ways (\cref{app:action-ablation}). In the first, the policy decides less often. By default
it chooses a new request at every planning step of 0.2\,s. We let it commit to a chunk of
requests for 1\,s or 2\,s instead, that is, for 5 or 10 planning steps, during which it cannot
react to the robot. With chunks of 2\,s, FQL falls from 76.7\% to 54.4\% of the goals and
GFQL only from 83.1\% to 79.3\%, since RVG keeps editing the noise at every planning step.
In the second, we place the request where it has almost no effect. By default the request is
on the newest five frames of the window. On the oldest five, which are already clean and
which the world model can no longer change, FQL reaches 0.1\% of the goals. GFQL still
reaches 78.4\%, and here most of the control comes from RVG.

\paragraph{Further ablations.}
The remaining ablations are in \cref{app:goal}. They cover the content of the request
(\cref{app:action-ablation}), a dense reward in the furnished rooms
(\cref{tab:app-furniture}) and learners trained without the tracker (\cref{tab:app-kin}).

\subsection{Motion Quality of the Kinematic World Model}
\label{sec:exp-prior}
\label{sec:prior-results}

Finally, we show that
the kinematic world model can be scaled down until it is small and fast enough to run inside
the RL loop and on hardware, without losing the quality of its motion. Since we leave
long-horizon planning to TD learning, we evaluate \fomo only on the quality of the motion it
generates autoregressively. As a reference for that quality, we use Ardy, which reports
the best foot skating and constraint errors on HumanML3D~\citep{humanml3d}, in its released
model for the G1 (\cref{app:ardy-protocol}). Both models
generate the body for 537 segments of LAFAN1~\citep{lafan1}, which neither saw in training,
from the ground-truth root trajectory (\cref{tab:ardy}).

Scaling down does not cost motion quality, and \fomo is on par with Ardy. It is closer to
the ground truth than Ardy in foot skating, in mean and peak jerk and in high-frequency
power. Its mean jerk is about 15\% below the ground truth's, while Ardy's is 53\%
higher. Ardy has fewer floating-foot frames and a peak acceleration closer to the ground
truth's, and the two tie on ground-penetration frames. At this
quality, \fomo is much smaller and faster. It has 5.4 times fewer parameters, 20 times lower
latency at batch size 1 and up to 32 times the throughput, although it generates motion
at twice the temporal resolution of Ardy's G1 model (\cref{app:ardy-quality}).
\Cref{app:ardy-requests} also evaluates how closely both models follow requests. \fomo
follows a requested velocity 4.5 times more closely, while Ardy is better on position and
height.

\begin{table}[t]
\centering
\scriptsize
\begin{minipage}[c]{0.6\linewidth}
\begin{tabular*}{\linewidth}{@{\extracolsep{\fill}}lccc@{}}
\toprule
 & Ground truth & Ardy & \fomo \\
\midrule
Parameters, millions $\downarrow$ & -- & 193.7 & \textbf{35.9} \\
\addlinespace[3pt]
Foot skate, m/s & 0.079 & 0.104 & \textbf{0.077}{\scriptsize$\pm$0.001} \\
Skating contact frames, \% & 58.2 & 74.4 & \textbf{60.7}{\scriptsize$\pm$0.9} \\
Floating-foot frames & 0.109 & \textbf{0.099} & 0.173{\scriptsize$\pm$0.025} \\
Ground-penetration frames $\downarrow$ & 0.000 & \textbf{0.005} & \textbf{0.005}{\scriptsize$\pm$0.002} \\
\addlinespace[3pt]
Jerk, m/s$^3$ & 107.9 & 165.6 & \textbf{91.3}{\scriptsize$\pm$2.1} \\
Jerk, 99th percentile, m/s$^3$ & 638 & 935 & \textbf{502}{\scriptsize$\pm$15} \\
Acceleration, 99th percentile, m/s$^2$ & 23.4 & \textbf{25.8} & 18.7{\scriptsize$\pm$0.3} \\
High-frequency power, \% & 0.452 & 0.476 & \textbf{0.466}{\scriptsize$\pm$0.001} \\
\addlinespace[3pt]
Joint-limit frames $\downarrow$ & 0.000 & 0.197 & \textbf{0.141}{\scriptsize$\pm$0.006} \\
Joint-limit excess, $^\circ$ $\downarrow$ & 0.00 & 1.91 & \textbf{0.14}{\scriptsize$\pm$0.01} \\
\bottomrule
\end{tabular*}
\end{minipage}\hfill
\begin{minipage}[c]{0.37\linewidth}
\centering
\includegraphics{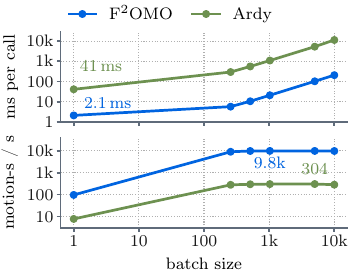}
\end{minipage}
\caption{Motion quality of root-conditioned generation on LAFAN1 (537 clips) and generation
speed on one H200. The table (left) gives the model size and the motion quality, for \fomo
trained on BONES only for 3M steps, as mean $\pm$ s.d.\ over three seeds. Rows without
$\downarrow$ have the ground truth as reference rather than as a floor, and bold marks the value
closer to it, or the lower value for rows with $\downarrow$. Ardy's parameter count excludes
its text encoder, which is not used. The plot (right) gives the latency per call and the
throughput, in seconds of motion generated per second, against the batch size.}
\label{tab:ardy}
\end{table}

\section{Related work}
\label{sec:related}

\paragraph{Kinematic motion generation.}
Diffusion models are the standard generators of human motion~\citep{mdm,motiondiffuse,mld},
and autoregressive models generate in real
time~\citep{camdm,amdm,dart,closd}. \fomo is a rectified flow~\citep{rectifiedflow} that is
sampled as a rolling window, as in
TEDi~\citep{tedi} and Rolling Diffusion~\citep{rolling}, and trained with the per-frame noise
levels of Diffusion Forcing~\citep{diffusionforcing}. The closest relative of
\fomo is Ardy~\citep{ardy}, a streaming model conditioned on text and on kinematic constraints
sampled from the ground-truth motion. Like CondMDI and Kimodo~\citep{condmdi,kimodo}, it
receives spatial constraints as a masked partial observation of the motion. Our observation
requests are directly indebted to it. The difference is one of purpose. Ardy exposes these
constraints as an authoring interface for a human with requests and text, whereas we treat them as the action space
of a learned policy, issued anew at every planning step in closed loop against a task reward.
Ardy accordingly carries the horizon in the generator, with a history of up to 8\,s and goals
beyond its window as additional tokens, whereas \fomo sees 1\,s. In all of these models, the
condition is derived from the motion that is to be generated, which is what we call
in-distribution conditioning.

\paragraph{RL and TD learning over motion models.}
Motion VAEs~\citep{mvae} introduced the form that we build on, in which an
autoregressive generative model trained on motion capture is the environment and a policy
acts through its latent variable. With
diffusion models, A-MDM~\citep{amdm} trains PPO controllers that perturb every denoising step
of a next-frame model, and DART~\citep{dart} trains a PPO policy over the latent noise of its
motion primitives to reach goals. These works are the closest antecedents in treating a
kinematic model as a controllable transition. Their controllers are trained on-policy, from
dense, shaped rewards, and the recorded motion serves only to train the generator. We keep the
policy and change how it is learned. The training data of the kinematic world model becomes
offline data for TD learning (\cref{sec:td-data}), with which a sparse reward suffices.
Hindsight relabelling turns every trajectory into a demonstration for the states that it
reaches~\citep{her}. Imitating relabelled trajectories is goal-conditioned
supervised learning~\citep{gcsl,rvs}, and in-distribution conditioning of a motion model is
its generative form. Such a learner is trained only on pairs of start and goal that occur
together in one trajectory. It has no mechanism for combining trajectories, known as
stitching, whereas dynamic programming propagates reward across
them~\citep{ghugare2024,brandfonbrener2022}. Offline goal-conditioned TD methods exploit this
by relabelling transitions with goals from other trajectories and bootstrapping their
value~\citep{actionablemodels,ogbench}, which is the mechanism behind our random goals.
Our training recipe follows RL from demonstrations with sparse
rewards. Demonstrations are kept in the replay data~\citep{ddpgfd} and imitated by a BC
loss~\citep{nair2018}, offline and online data are mixed in every batch~\citep{rlpd},
and the learners are behaviour-regularised actor--critics~\citep{td3bc,fql}, since TD learning
overestimates the value of actions that the data does not
cover~\citep{offlinerltutorial}. LS-IQ~\citep{lsiq} likewise learns a
Q-function from mixed expert and policy data.
Finally, it is well established that a learned value function lets a planner or a model with a
short horizon act over a long one~\citep{polo,tdmpc}. We apply this to a generative motion
model, which can therefore be short and, as we find, small. \Cref{app:related} relates RVG
to other ways of steering diffusion models with rewards and values.

\paragraph{From kinematic plans to physical execution.}
Whole-body trackers learned by RL imitate reference motion on real
humanoids~\citep{locomujoco,beyondmimic,sonic}. A kinematic generator in
front of such a tracker supplies the reference from text, commands or
keyframes~\citep{closd}. The two are trained separately, so a plan
need not be executable, and prior work removes this mismatch in four ways
(\cref{app:related}), by fine-tuning
the tracker on the plans of the frozen generator~\citep{closd}, by adapting the generator to
the tracker~\citep{physdiff,rlpf}, by training the generator to tolerate the measured states
that are fed back to it~\citep{reactivebfm}, or by selecting among candidate plans at test
time~\citep{s3}. Learned values have been used for this twice. RobotMDM~\citep{robotmdm} fits a critic of the frozen tracker on physics rollouts and
fine-tunes the generator against it, and Trace and Pace~\citep{traceandpace} guides a
trajectory diffusion model with the value function that the physics-based controller learned
during its own training. Both values measure how well a motion can be tracked. Our critic
measures whether the robot will reach the goal. It is goal-conditioned, it is learned by TD
with the generator, the tracker and the physics inside the transition, and it steers a
generator that stays frozen, as does the tracker. A new tracker or scene then requires only a
new critic and request policy.

\paragraph{Concurrent work.}
Several concurrent works place RL above a pretrained generative model of humanoid motion.
Three of them regard a frozen tracker and the simulator as the environment of the generator,
as we do, and fine-tune the weights of the generator. Generate, Track, Improve~\citep{gti}
does so off-policy, with advantage-weighted regression, and DiPLO~\citep{diplo} and
PASSAGE~\citep{passage} use PPO, for loco-manipulation and for
cluttered rooms, the latter with 100\,h of motion captured in such scenes. All three optimise
shaped rewards and use their critic only during training. ADAPT~\citep{adapt} keeps its
diffusion model frozen and, following DSRL~\citep{dsrl}, trains a PPO policy over its initial noise to
reach goals, as the earlier NaP-Control~\citep{napcontrol} does for simulated characters.
SWAP~\citep{swap} also keeps a diffusion planner frozen and ranks its
samples with a Q-function fitted to rollouts of the low-level controller, for collision
avoidance. HIPC~\citep{hipc} addresses our task, reaching goal poses and recovering from
falls with SONIC on a G1. Its planner is trained by supervised learning on goals from its own
prediction window. BeJEPA~\citep{bejepa}
reaches goal poses in the world frame with a behaviour model learned by unsupervised RL,
without a generator and a tracker. HALO~\citep{halo} obtains scene-aware skills by scaling
data instead, with vision-language-motion data synthesised across a thousand procedurally
generated homes. In contrast to all of them, we keep both the generator and
the tracker frozen and learn a goal-conditioned critic by TD from a sparse reward, which
steers the generator through its requests and its noise.

\section{Conclusion}
\label{sec:conclusion}

We presented TD Motion Diffusion, which lifts the in-distribution conditioning of motion
diffusion models with TD learning. Recorded motion provides reward only for the goals that a
clip itself reaches, and TD learning propagates it to the rest of the state space. The long
horizon is thus left to a value function rather than to the generator. A critic steers a short-horizon
kinematic world model through its observation requests, chosen by a policy, and through
Rolling Value Guidance, which edits the noise of the rolling window along the gradient of the
critic. Because the value function carries the horizon, the world model can be small. \fomo
models a 1\,s window with a fifth of the parameters of Ardy, at comparable motion quality and
20 times lower latency, which makes it cheap enough to stay inside the RL loop. Because
planning is a sequential decision problem, the tracker and the physics of the robot fit
inside its transition, and the critic learns what the robot executes rather than what the
plan shows. On a simulated Unitree G1, this kinodynamic alignment reaches 94.6\% of randomly
drawn goals within 10\,cm and $10^\circ$ and 85.7\% within 5\,cm and $5^\circ$. Closing the
loop around a state-of-the-art motion diffusion planner does not match it with any of the
three trackers, and the margin is largest at high precision. At 10\,cm, the margin grows from
10 points with the strongest tracker to 26 and 29 points with the weaker ones. How much of the
recorded human motion a robot can execute depends on its body and its actuation. We therefore
expect a planner that adapts to the tracker and the robot to matter most where tracking is
hardest. From the same sparse
reward, the robot also learns to walk around the furniture of two rooms, where it reaches
94\% of the goals. This high success rate and precision pave the way to
complex loco-manipulation scenarios.

Our experiments are limited to goal reaching, and every agent is trained for one scene, one
tracker and one precision. In the rooms, the agents do not perceive the scene. They are given the robot's pose
and the furniture of the one layout they were trained in. While low starting states are mastered very well, goals in a
low or lying posture are still reached far less often than upright ones. The world model and the tracker stay frozen, so the critic can only select
among the motions that the world model generates and the tracker can follow. Fine-tuning the
tracker online on the plans that the planner generates, and learning more diverse tasks from
perception, beyond the first result with a depth camera in \cref{app:depth}, are natural next steps.

\FloatBarrier
\clearpage
\bibliographystyle{assets/plainnat}
\bibliography{paper}

\clearpage
\newpage
\beginappendix
\crefalias{section}{appendix}%
\crefalias{subsection}{subappendix}%
\crefalias{subsubsection}{subsubappendix}%

\section{Glossary}
\label{app:glossary}

\begin{description}[leftmargin=4.5em,style=multiline,itemsep=2pt,topsep=2pt]
\item[BC] Behavioral cloning, i.e. supervised imitation of actions or motion conditioned on examples from demonstrations.
\item[BONES] A large optical motion-capture corpus used here primarily for full-body locomotion and transition motions~\citep{bonesrigplay}.
\item[F$^2$OMO] Flow Forcing Motion model, our kinematic world model (\cref{sec:prior}).
\item[FQL] Flow Q-Learning, which distils a one-step Q-optimised actor from a conditional action-space flow~\citep{fql}.
\item[GCRL] Goal-conditioned reinforcement learning, where the policy is conditioned on a desired goal state.
\item[GFQL] Guided FQL, which is FQL with Rolling Value Guidance (\cref{sec:practical}).
\item[HER] Hindsight Experience Replay, which relabels collected transitions using states reached later in a trajectory as goals~\citep{her}.
\item[MC] Monte Carlo return estimation from sampled trajectories.
\item[MDP] Markov decision process.
\item[OOD] Out of distribution relative to the motion prior's training manifold.
\item[PPO] Proximal Policy Optimization, an on-policy policy-gradient algorithm~\citep{ppo}.
\item[RL] Reinforcement learning.
\item[RVG] Rolling Value Guidance, a step on the noisy frames of the rolling window along the gradient of the critic (\cref{sec:gfql}).
\item[TD] Temporal-difference learning, which bootstraps value targets across state transitions.
\item[TD-MD] Temporal-Difference Motion Diffusion, our method, which steers a kinematic world model with a value function learned by TD (\cref{sec:method}).
\item[TD3] Twin Delayed Deep Deterministic Policy Gradient, used with behavior cloning as the principal actor baseline~\citep{td3,td3bc}.
\end{description}

\clearpage
\section{Frames, channels and kinematic groups}
\label{app:window}

\begin{figure}[H]
\centering
{\footnotesize\graphicspath{{assets/}}\def\svgwidth{\textwidth}%
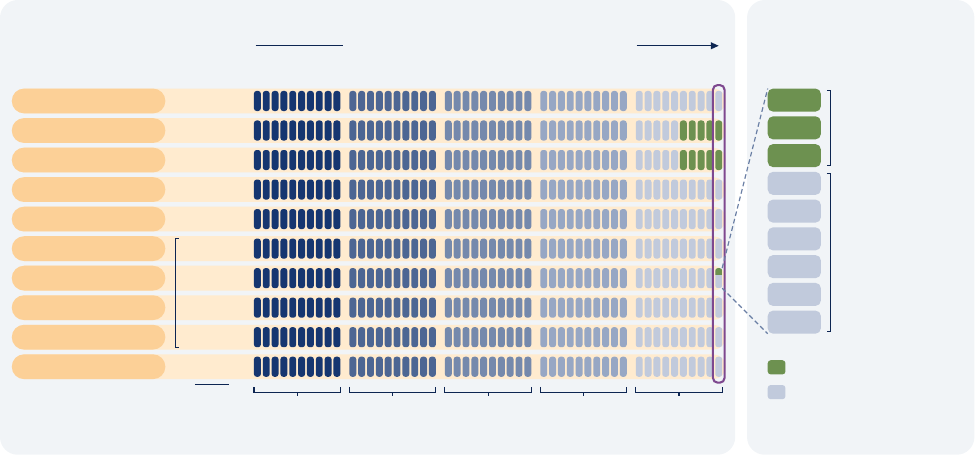}
\caption[Frames, channels and kinematic groups of a window.]{Frames, channels and kinematic
groups of a window during autoregressive inference, with time running to the right, so
the matrix $X\in\mathbb{R}^{N\times C}$ appears transposed. (a) Each column is a frame $x_n$,
the state of one 20\,ms time slot, and each row is a kinematic group. Each pill is one group
at one frame, and a frame holds all $C=76$ channels (outlined for $x_N$). The shading gives the
noise level of each frame during inference, where the window holds five blocks of $E=10$
frames on the staircase of \cref{sec:interfaces}, from the clean present on the left to pure
noise at the horizon. \Cref{fig:window-training} shows the same window during training. (b) One pill opened up. The right hand pose consists of 9 channels, and each is a
single scalar entry $X_{n,c}$ of the window. Green marks an example request $\request=(X^\star,M)$,
planar velocity and yaw rate on the last five frames and the right hand position at the last
frame. A request can thus also cover part of a group, here the hand position without its
orientation.}
\label{fig:window-anatomy}
\end{figure}

\begin{figure}[H]
\centering
{\footnotesize\graphicspath{{assets/}}\def\svgwidth{\textwidth}%
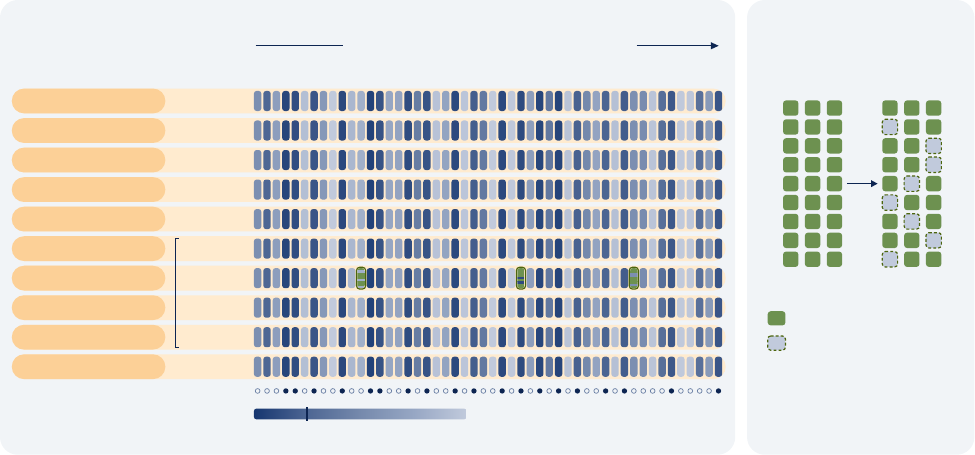}
\caption[A window during training.]{The window of \cref{fig:window-anatomy} during training
(\cref{sec:df}). (a) Every frame receives its own noise level $\tau_n$, drawn uniformly from
the $T=150$ levels, so clean and noisy frames are mixed at random. For a quarter of the
windows, the levels instead follow a per-frame ramp that approximates the staircase of
\cref{fig:window-anatomy}. The example
request covers the right hand pose, whose channels form $G$, on the three keyframes
$S=\{12,29,41\}$, and its values are copied from the clean window, $X^\star=X$. Filled dots
mark the frames with $\tau_n\le0.25$, the only frames on which $\mathcal{L}_{\mathrm{req}}$
acts, so here it acts on the requested entries of $x_{29}$ only. (b) The mask of this
request. \Cref{eq:request-mask} selects every channel of $G$ on every frame of $S$, and
dropout then removes each of these entries with probability 0.3, so that different frames
request different channels. The stripes of the outlined cells in (a) show the entries that
remain.}
\label{fig:window-training}
\end{figure}

This appendix defines the terms we use for the window of \cref{fig:kwm-overview} and gives the
state of a frame in full. \Cref{fig:window-anatomy} shows the window during autoregressive
inference, \cref{tab:channels} lists the kinematic groups of a frame, and
\cref{fig:window-training} shows the window during training.

\paragraph{Window, frames and channels.}
A window $X\in\mathbb{R}^{N\times C}$ holds $N=50$ consecutive frames, that is, 1\,s of motion
at 50\,Hz. A \emph{frame} $x_n$ is the kinematic state of one time slot of 20\,ms, and a
\emph{channel} is one scalar entry of a frame, so a window has $50\times76=3{,}800$ entries. A
\emph{kinematic group} is a set of channels that describes one part of the state, such as the
pose of the right hand. Requests address the window in these terms. A request selects
channels, by group or by part of a group, and frames, and it gives target values for the
entries it selects (\cref{sec:obs}). \Cref{fig:window-anatomy} shows a window with its frames
and groups, and one group opened up into its channels.

\paragraph{The state of a frame.}
\Cref{tab:channels} lists the kinematic groups of \cref{eq:frame-state}. The root is
described by the height of the pelvis, by its planar velocity and yaw rate, and by its tilt.
The velocity and the yaw rate are forward differences between consecutive frames, expressed
in the heading frame of the pelvis at the earlier frame, so that integrating them recovers
the planar position and the heading exactly (\cref{sec:interfaces}). The tilt is the direction
of gravity in the pelvis frame. It needs three channels, but unlike pitch and roll angles it
stays well defined when the robot lies on the floor. The 29 joint angles follow. Each hand
and each foot then has a pose of nine channels, its position relative to the pelvis in the
heading frame, with the height measured above the floor, and its orientation as a 6-D
rotation~\citep{rot6d}. The last four channels are binary contact flags for the heel and the
toe of each foot. A contact is labelled when the point moves slower than 0.25\,m/s and is less
than 5\,cm above the floor. The poses of the hands and the feet and the contacts follow from
the root and the joints, so they are redundant. We generate them as channels of their own so
that a request can address a hand or a foot directly. Every channel is standardised with the
statistics of the training set.

\begin{table}[H]
\centering
\small
\begin{tabular}{@{}lrll@{}}
\toprule
State component & Dim. & Representation & Reference frame \\
\midrule
Pelvis height          & 1  & scalar height & gravity-aligned \\
Planar root velocity   & 2  & linear velocity & pelvis heading \\
Yaw rate               & 1  & angular velocity & pelvis heading \\
Torso tilt             & 3  & gravity direction & pelvis frame \\
Joint configuration    & 29 & joint angles & robot kinematic tree \\
Left / right hand pose & 18 & position + 6-D rotation & pelvis heading, height above floor \\
Left / right foot pose & 18 & position + 6-D rotation & pelvis heading, height above floor \\
Foot contacts          & 4  & binary flags & -- \\
\bottomrule
\end{tabular}
\caption{Kinematic groups of the per-frame state, $C=76$. The left and right hand and foot
poses are separate groups of 9 channels each.}
\label{tab:channels}
\end{table}

\paragraph{The window in training.}
At inference, the frames of the window sit on a staircase of noise levels, from the clean
present to pure noise at the horizon (\cref{fig:window-anatomy}). In training, every frame
receives a noise level of its own, and the requests are drawn from the window itself.
\Cref{fig:window-training} shows one training window with an example request and the mask
that results from it, and \cref{app:registry} lists the requests we draw from.

\clearpage
\section{Prior training configuration}
\label{app:prior}

\begin{table}[H]
\centering
\small
\begin{tabular}{@{}ll@{}}
\toprule
Hyperparameter & Value \\
\midrule
Window size $N$ & 50 frames (1.0\,s @ 50\,fps) \\
Channels $C$ & 76 (kinematic state in \cref{tab:channels}) \\
Noise levels $T$ & 150, $\tau\in\{0,\tfrac{1}{T-1},\ldots,1\}$ \\
Parameterisation / loss & rectified flow, velocity target, $L_1$ \\
Diffusion forcing & on (per-frame $\tau$); 25\% of windows on a per-frame ramp \\
Architecture & 8 layers, 8 heads, head dim 64, $D = 512$, 35.9\,M params \\
Batch size & 512 \\
Optimizer & AdamW, lr $2\times10^{-4}$, weight decay $10^{-2}$ \\
Gradient clipping & global norm 1.0 \\
EMA & decay 0.995, every 10 steps, after 5\,k iterations \\
Iterations & 3{,}000{,}000 \\
Training data & BONES \\
Window sampling & standing--floor transitions at 25\% of each batch; prop/seat clips removed \\
Obs normalisation & z-score, \code{normalizer\_std\_clip} $= 0.2$ \\
Conditioning & requests only (command always dropped, no text) \\
Precision & fp32 weights with tf32 matmuls (bf16 off) \\
\midrule
\code{use\_obs\_flags} & true \\
\code{obs\_goal\_weight} / \code{obs\_goal\_snr\_gate} & 0.3 / 0.25 \\
\code{obs\_loss\_mask\_revealed} & true \\
\code{obs\_entry\_dropout} & 0.3 \\
\bottomrule
\end{tabular}
\caption{Training configuration of the base models (\code{configs/ablation/abl\_data\_bones.yaml}
and \code{abl\_base.yaml}; they differ only in the training data). Three seeds each.}
\label{tab:prior-hparams}
\end{table}

\section{Goal reaching: additional results}
\label{app:goal}

This appendix gives the protocol of the goal-reaching experiments (\cref{app:protocol}),
results that complement \cref{sec:exp-ardy} (\cref{app:further-results}) and the ablation of
the action of the policy (\cref{app:action-ablation}).

\subsection{Evaluation protocol}
\label{app:protocol}

\paragraph{Request.}
The request part of the action acts on the newest frames of the window,
\begin{equation}
\request_t=\left[
 (v^x_\ell,v^y_\ell,\dot\psi_\ell)_{\ell=1}^{5},\;
 z^\star,\theta^\star,\varphi^\star,\;
 o,\;\sigma
 \right].
\label{eq:request-action}
\end{equation}
The first 15 entries request planar velocity and yaw rate on the last five frames of the
window, and the next three request pelvis height, pitch and roll on its last frame. The final
two form a goal-posture gate. If $o>0$, the goal's own 29 joint angles are requested at the
window frame selected by $\sigma$, so the policy decides whether and when to ask for the goal
posture, but not the joint values. Apart from this gate, the mask $M$ of
\cref{eq:request-conditioning} is fixed, and the policy chooses only values.

\paragraph{Trackers.}
SONIC~\citep{sonic} is a pretrained whole-body tracker that sees a preview of the reference.
We obtain this preview of about 1\,s by rolling a copy of the window 50 frames
further under the same request and discarding the copy.
Our own trackers are students distilled with DAgger~\citep{dagger}. The tracker corpus
is a subset of 65.7k BONES clips, smaller than the corpus of \fomo, together with
their left--right mirrors, 131.4k motions in total. We split it into groups of three clips
and their mirrors, six motions per group. For every group, we train one expert tracker with
PPO~\citep{ppo} in the configuration of BeyondMimic~\citep{beyondmimic}, in
mjlab~\citep{mjlab}: 4096 parallel environments, control at 50\,Hz, episodes of 10\,s with
adaptive start sampling, exponential rewards for tracking the poses and velocities of the
torso and the bodies, termination when tracking fails, and randomised pushes, torso centre of
mass, foot friction, encoder bias and initial state. Training stops early once the expert
tracks its motions, typically after 20k to 30k PPO iterations. This gives 21,910 experts, of
which 99.5\% track every motion of their group. DAgger distils them, together with 588
experts for get-up motions of BFM-Zero~\citep{bfmzero} and their time reversals, into a
single MLP student with six hidden layers of 4096 to 512 units. Every expert labels the
environments that replay its own motions. Expert and student alternate control in segments
of 1 to 10 steps, with the share of the expert annealed from 0.5 to 0, and the loss is the
squared error to the expert's action. The student is trained in 2.1M parallel environments
for 11.5k rounds, about $1.9\times10^{11}$ labelled transitions, under the randomisation of
the experts.

Experts and student observe the same proprioception, namely base linear and angular velocity,
joint positions and velocities, and the previous action, and the current reference frame,
namely its joint positions and velocities and the orientation of the reference torso relative
to the robot's torso. The base linear velocity is read from the simulator during training,
and a deployment on the real robot would need an estimate of it. The experts also observe the position of the reference torso relative
to the robot's, and their critic the poses of 14 tracked bodies. The student sees neither, so
it needs no estimate of where the robot is, and it never sees future frames of the
reference. Both output joint position targets for PD control. The walking-only tracker is
distilled in the same way, but only on the walking clips of BONES, 22.5k motions including
mirrors, from the 3.8k experts that cover them, and without the get-up experts.

\paragraph{Open-loop references.}
In open loop (\cref{tab:app-kin}), a generator produces a reference from the start state and
the goal, and the tracker executes it. With \emph{xy + yaw}, Ardy receives the goal position and heading
as a keyframe 4\,s ahead. With \emph{xy + yaw + pose}, it receives the full goal pose as a
keyframe at a deadline that depends on the distance. For this comparison, our learners are
trained without the tracker and the robot, with success judged on the generated reference
(\cref{app:ood}). \emph{Held} means that once the reference reaches
the goal, it is frozen at its best pose until the robot reaches the goal or the time runs out.
With \emph{no hold}, the reference keeps running.

\paragraph{Closed-loop Ardy.}
In both closed-loop modes, the robot is fed back at every block of 0.32\,s, the same block
length as in open loop, and Ardy generates four blocks ahead, so that SONIC receives its
preview. In \emph{reanchor}, the goal is moved before every block by the planar offset
between the robot and the plan, so that Ardy plans towards the goal as seen from the
robot. In \emph{replan}, Ardy's 1.6\,s history is the robot's
measured motion.

\subsection{Further results}
\label{app:further-results}

\paragraph{Open loop.}
\Cref{tab:app-kin} gives the open-loop results in full. A reference that reaches the goal is
common, and a robot that reaches it is rare. Ardy's reference reaches the goal for 99.8\% of the
pairs with the full goal pose and for 62.2\% with position and heading alone. The references of
\fomo reach it for 88.5\% to 94.8\% of the pairs, depending on the learner. When a tracker
executes these references, the robot reaches at most 16.7\% of the goals if the reference is
held at the goal, and at most 29.0\% if it keeps running. The open-loop numbers of
\cref{sec:exp-ardy} are those with the reference held. Without holding, every generator reaches
more goals, and GFQL stays ahead of Ardy with every tracker. For every generator, success falls
from SONIC to the DAgger tracker and again to the walking-only one. The references of TD3+BC
reach the goal almost as often as those of GFQL, but the robot reaches far fewer goals with them
(2.5\% against 16.3\% with SONIC). Whether a reference reaches the goal thus says little about
whether a tracker can follow it.

\begin{table}[H]
\centering
\scriptsize
\setlength{\tabcolsep}{2pt}
\begin{tabular*}{\linewidth}{@{\extracolsep{\fill}}lccccccc@{}}
\toprule
 &  & \multicolumn{3}{c}{Held} & \multicolumn{3}{c}{No hold} \\
\cmidrule(lr){3-5}\cmidrule(lr){6-8}
 & Reference reaches & SONIC & DAgger & Walking DAgger & SONIC & DAgger & Walking DAgger \\
\midrule
\multicolumn{8}{@{}l}{\emph{Ardy}} \\
xy + yaw + pose & 0.998 & 0.108 & 0.054 & 0.034 & 0.121 & 0.058 & 0.040 \\
xy + yaw & 0.622 & 0.076 & 0.033 & 0.019 & 0.090 & 0.039 & 0.025 \\
\addlinespace[3pt]
\multicolumn{8}{@{}l}{\emph{\fomo with a learner trained without the tracker}} \\
GFQL & 0.947{\tiny$\pm$0.006} & 0.163{\tiny$\pm$0.008} & 0.080{\tiny$\pm$0.010} & 0.042{\tiny$\pm$0.007} & 0.279{\tiny$\pm$0.014} & 0.101{\tiny$\pm$0.019} & 0.056{\tiny$\pm$0.013} \\
GFQL, $\eta{=}$0.04 & 0.948{\tiny$\pm$0.002} & 0.167 & 0.082{\tiny$\pm$0.004} & 0.045{\tiny$\pm$0.001} & 0.290{\tiny$\pm$0.012} & 0.111{\tiny$\pm$0.004} & 0.068{\tiny$\pm$0.004} \\
FQL & 0.885{\tiny$\pm$0.003} & 0.128{\tiny$\pm$0.006} & 0.072{\tiny$\pm$0.001} & 0.051{\tiny$\pm$0.003} & 0.217{\tiny$\pm$0.009} & 0.099{\tiny$\pm$0.009} & 0.068{\tiny$\pm$0.004} \\
TD3+BC & 0.939{\tiny$\pm$0.004} & 0.025{\tiny$\pm$0.005} & 0.024{\tiny$\pm$0.005} & 0.012{\tiny$\pm$0.002} & 0.065{\tiny$\pm$0.014} & 0.031{\tiny$\pm$0.005} & 0.017{\tiny$\pm$0.003} \\
\bottomrule
\end{tabular*}
\caption{Open-loop references on the plane, success at 10\,cm / $10^\circ$ on 10,000 pairs. A generator
produces a reference from the start state and the goal, and a tracker executes it. Reference reaches: the
reference alone reaches the goal. Held: the reference is frozen at the goal once it reaches it. No hold: the
reference keeps running. Ardy: one sampling seed. Learners: mean $\pm$ s.d.\ over three seeds. On 100,000
pairs, the success rates of Ardy and of GFQL change by at most 0.6 points.}
\label{tab:app-kin}
\label{tab:main-ardy}
\label{tab:app-ardy-hold}
\end{table}

\paragraph{Reward in the furnished rooms.}
\Cref{tab:app-furniture} compares the sparse reward of the main experiments with a dense one,
which adds a reward of 10 per metre of progress towards the goal and lowers the penalty on
contact to 25. With the sparse reward, only GFQL and FQL reach the goals. GFQL reaches 94.2\%
and 94.3\% of them and FQL 83.8\% and 83.6\%, while TD3+BC and TD3, which is trained online
only, stay below 9\%. With the dense reward, TD3+BC and TD3 reach 87\% to 90\% of the goals.
GFQL does not gain from the dense reward. It reaches 90.8\% and 92.0\%, two to three points
less than with the sparse one.

\begin{table}[H]
\centering
\small
\begin{tabular*}{\linewidth}{@{\extracolsep{\fill}}lcc@{}}
\toprule
 & Sparse & Dense, contact −25 \\
\midrule
\multicolumn{3}{@{}l}{\emph{Kitchen}} \\
GFQL, $\eta{=}$0.075 (ours) & \textbf{0.942}{\scriptsize$\pm$0.003} & 0.908{\scriptsize$\pm$0.008} \\
GFQL, $\eta{=}$0.04 & 0.925{\scriptsize$\pm$0.008} & \textbf{0.909}{\scriptsize$\pm$0.002} \\
FQL & 0.838{\scriptsize$\pm$0.030} & 0.820{\scriptsize$\pm$0.011} \\
TD3+BC & 0.016{\scriptsize$\pm$0.006} & 0.879{\scriptsize$\pm$0.012} \\
TD3 & 0.019{\scriptsize$\pm$0.005} & 0.866{\scriptsize$\pm$0.011} \\
\addlinespace[3pt]
\multicolumn{3}{@{}l}{\emph{Living room}} \\
GFQL, $\eta{=}$0.075 (ours) & \textbf{0.943}{\scriptsize$\pm$0.004} & \textbf{0.920}{\scriptsize$\pm$0.008} \\
GFQL, $\eta{=}$0.04 & 0.936{\scriptsize$\pm$0.003} & 0.910{\scriptsize$\pm$0.007} \\
FQL & 0.836{\scriptsize$\pm$0.025} & 0.862{\scriptsize$\pm$0.010} \\
TD3+BC & 0.008{\scriptsize$\pm$0.001} & 0.897{\scriptsize$\pm$0.006} \\
TD3 & 0.087{\scriptsize$\pm$0.095} & 0.871{\scriptsize$\pm$0.013} \\
\bottomrule
\end{tabular*}

\caption{Kitchen and living room, 20 cm / 20$^\circ$, any furniture or wall contact ends the episode, SONIC, \fomo. Sparse: +100 on success, −100 on contact; dense: +10 per metre of progress, +100 on success, −25 on contact. TD3 is online only. 1,000 fixed start/goal pairs per layout, best checkpoint, mean $\pm$ s.d. over three seeds.}
\label{tab:app-furniture}
\end{table}

\paragraph{Learners without offline data.}
TD3 and PPO are trained online only, without offline data, with SONIC and the sparse reward
(\cref{tab:main-plane}b). TD3 is off-policy and PPO on-policy. On the plane,
TD3 reaches 0.1\% of the goals and PPO none, so exploration alone does not find the sparse
reward. In the furnished rooms, at a tolerance of 20\,cm, TD3 reaches 1.9\% and 8.7\% of the
goals with the sparse reward (s.d.\ 0.5 and 9.5 points), and most of them only with the dense one
(\cref{tab:app-furniture}). PPO was not trained in the furnished rooms, and neither was trained at
5\,cm or in the room.

\subsection{Ablation of the action}
\label{app:action-ablation}
\label{sec:exp-ablations}
\label{sec:exp-cadence}
\label{sec:exp-action-space}

\Cref{tab:ablations} ablates the action of the policy in the room, for GFQL and for FQL. The main
experiments use the default of each block.

\begin{table}[H]
\centering
\scriptsize
\setlength{\tabcolsep}{2pt}
\begin{tabular*}{\linewidth}{@{\extracolsep{\fill}}lcccccc@{}}
\toprule
 & \multicolumn{6}{c}{(a) Request content (width of the request)} \\
\cmidrule(lr){2-7}
 & Root velocity (15) & + pelvis (18) & + goal gate (20)$^\star$ & + hands (26) & + feet (26) & + hands, feet (32) \\
\midrule
GFQL (ours) & \textbf{0.856}{\tiny$\pm$0.002} & 0.853{\tiny$\pm$0.002} & 0.831{\tiny$\pm$0.003} & 0.819 & 0.839{\tiny$\pm$0.003} & 0.805{\tiny$\pm$0.006} \\
FQL & 0.738{\tiny$\pm$0.006} & 0.756{\tiny$\pm$0.005} & \textbf{0.767}{\tiny$\pm$0.002} & 0.755{\tiny$\pm$0.005} & 0.750{\tiny$\pm$0.002} & 0.665{\tiny$\pm$0.016} \\
\bottomrule
\end{tabular*}

\vspace{6pt}
\begin{tabular*}{\linewidth}{@{\extracolsep{\fill}}lcccccc@{}}
\toprule
 & \multicolumn{3}{c}{(b) Action cadence} & \multicolumn{3}{c}{(c) Request placement in the window} \\
\cmidrule(lr){2-4}\cmidrule(lr){5-7}
 & Every step, 0.2\,s$^\star$ & Chunks, 1\,s & Chunks, 2\,s & Oldest 5 frames & Middle 5 frames & Newest 5 frames$^\star$ \\
\midrule
GFQL (ours) & \textbf{0.831}{\tiny$\pm$0.003} & 0.828{\tiny$\pm$0.001} & 0.793{\tiny$\pm$0.003} & 0.784{\tiny$\pm$0.004} & \textbf{0.847}{\tiny$\pm$0.005} & 0.831{\tiny$\pm$0.003} \\
FQL & \textbf{0.767}{\tiny$\pm$0.002} & 0.696{\tiny$\pm$0.007} & 0.544{\tiny$\pm$0.010} & 0.001 & \textbf{0.801}{\tiny$\pm$0.001} & 0.767{\tiny$\pm$0.002} \\
\bottomrule
\end{tabular*}
\caption{Ablations in the room, closed-loop success at 10\,cm / $10^\circ$ on its 10,000 pairs, with SONIC
and \fomo, GFQL with $\eta=0.075$, best checkpoint, mean $\pm$ s.d.\ over three seeds; $^\star$ marks the
default and bold the best setting of each block. (a) What the policy requests from the world model at each
step, starting from the root velocity and adding the pelvis keyframe, the goal-joint gate, and the hands, the
feet or both. (b) The policy decides every 0.2\,s step, or commits to a chunk of requests for 1\,s or 2\,s
(Q-chunking~\citep{qchunking}). (c) Which five frames of the 50-frame window are requested.}
\label{tab:ablations}
\label{tab:main-cadence}
\label{tab:main-action-space}
\label{tab:main-placement}
\end{table}

\paragraph{(a) Request content.}
The smallest request, the root velocity on five frames, is the best for GFQL (85.6\%). The
pelvis keyframe and the goal-joint gate of the default lower success slightly (83.1\%), and
adding the hands and the feet lowers it to 80.5\%. FQL depends more on the request. It gains
from the pelvis keyframe and the gate (73.8\% to 76.7\%) and loses most with the largest
request (66.5\%). With RVG, the request only has to set the course of the root, and the noise
edit controls the rest of the body.

\paragraph{(b) Action cadence.}
Deciding at every planning step is the best for both learners. When the policy commits to a
chunk of requests for 1\,s, GFQL is nearly unchanged (82.8\% against 83.1\%) and FQL loses 7
points. At 2\,s, GFQL loses 4 points and FQL 22.

\paragraph{(c) Request placement.}
Requests on the middle of the window are the best for both learners (84.7\% and 80.1\%),
slightly ahead of the default on the newest frames. Requests on the oldest frames are the
worst. These frames are already clean (\cref{sec:interfaces}), so a request can no longer
change them, and FQL fails (0.1\%). GFQL still reaches 78.4\% in this setting, where most of
the control comes from RVG.

In all three blocks, GFQL is less sensitive to the action than FQL. The default is not the
best setting in the room, since requesting only the root velocity or the middle frames is
about two points better, and the main experiments use the default throughout.

\section{Request following against Ardy}
\label{app:ardy-requests}
\label{app:ardy-ee}

This appendix describes how \fomo is compared with Ardy~\citep{ardy} in \cref{sec:exp-prior},
adds details to its results (\cref{app:ardy-quality})
and evaluates how closely both models follow requests, first of the root trajectory and then
of the hands and feet.

\subsection{Protocol}
\label{app:ardy-protocol}

\paragraph{Reference model.}
Most motion generators are evaluated on text-to-motion benchmarks. For this, they are
typically equipped with a long context, so that they know where they are within the motion
that a command describes. Since we leave long-horizon planning to TD learning, we evaluate
\fomo only on the quality of the motion it generates autoregressively, and not on
long-horizon tasks such as text-to-motion generation or goal reaching. As a reference for that quality, we use Ardy~\citep{ardy}, a streaming latent
diffusion model for interactive motion generation. Like \fomo, Ardy is steered by spatial
constraints that can change online, such as root motion, full-body and end-effector
keyframes and foot contacts. Unlike \fomo, it also generates motion from text, encoded by a
language model with 8 billion parameters. On HumanML3D~\citep{humanml3d}, Ardy reports the
best foot skating and constraint errors, below those of both the autoregressive planner DiP of
CLoSD~\citep{closd} and the offline model MaskControl~\citep{maskcontrol}. We therefore use Ardy as the reference for
state-of-the-art motion quality, in its released model for the G1, which was trained on
motion capture from the same BONES family. This model generates at 25\,Hz and the models of the Ardy paper at
20\,Hz, while \fomo generates at 50\,Hz. So although \fomo is faster (\cref{tab:ardy}), it
also generates motion at twice the temporal resolution of Ardy's G1 model.

\paragraph{Data.} We use the 40 LAFAN1 sequences~\citep{lafan1} retargeted to the G1 at 50\,Hz and cut them
into all 537 non-overlapping 16\,s segments, of which 175 are walking, 92 running, 56 getting
up, and 214 dancing, fighting, jumping or sports. Neither model was trained on LAFAN1. Ardy
runs at 25\,Hz, so its input is decimated from the same 50\,Hz source and its output is
upsampled to 50\,Hz before scoring.

\paragraph{Root requests.} Both models receive the ground-truth root trajectory on every
frame. Ardy receives the planar position, heading and pelvis height as constraint keyframes
over a lookahead of 16 frames (0.64\,s), with constraint guidance 2.0, 10 denoising steps and
no text, and it starts from 1.6\,s of ground-truth history. It receives no pelvis tilt, since
constraining its pelvis rotation makes its output worse. \fomo receives the pelvis height,
planar velocity, yaw rate and gravity direction, the first seven channels of
\cref{tab:channels}, on every frame of its 1\,s window. The window is initialised from the
first 50 ground-truth frames, re-noised to the staircase levels, and its world position and
heading are obtained by integrating the generated rates from the ground-truth initial
heading. Ardy is thus told where to be, and \fomo how fast to go. Both are scored on the same
time-aligned 8.4\,s window, which starts after Ardy's history.

\paragraph{End-effector requests.} On four LAFAN1 fight clips, five settings request the
root, the hands and feet, or both, with hand and foot positions alone or together with their
rotations. Ardy receives the hand and foot joint positions, with rotations also those of the
wrists and ankles, and the pelvis when the root is requested. Its settings are tuned for
these requests, with guidance 1 and keyframes on every fourth frame with the root and on
every frame without it. \fomo receives the hand and foot poses of its own state and is not
tuned.

\paragraph{Motion quality.} All metrics are computed on the forward kinematics of the
generated joint configurations at 50\,Hz. Foot contact is inferred in the same way for every
motion, as a foot lower than 8\,cm and slower than 0.25\,m/s. Foot skate is the mean
horizontal speed of feet in contact, and skating contact frames are the share of contact
frames in which that speed exceeds 5\,cm/s. Jerk is the mean norm of the third time
derivative of all body positions, after a fourth-order Butterworth low-pass filter at
12.5\,Hz, the Nyquist frequency of Ardy's 25\,Hz output, applied forwards and backwards. The
99th percentiles of jerk and acceleration are taken over the same filtered signals.
High-frequency power is the share of the power of the joint trajectories between 5 and
12.5\,Hz. Floating-foot frames are the fraction of frames in which both feet are higher than
8\,cm, joint-limit frames those in which any of the 29 joints leaves its range, and
ground-penetration frames those in which a foot is below the floor. The joint-limit excess is
the mean amount by which a violating joint leaves its range. Skate, jerk, acceleration,
high-frequency power and floating are not zero for real motion, so ground truth is the
reference for them rather than a floor.

\paragraph{Request errors.} Root errors are computed on the scored window, with the planar
position re-zeroed at its start. The velocity error is the mean absolute difference in
planar speed, the pelvis rotation error the mean geodesic angle between the generated and the
ground-truth pelvis orientation, the heading error the mean absolute yaw difference, the
height error the mean absolute difference in pelvis height, and the position error the mean
planar distance of the pelvis. For end-effector requests, hand and foot positions are
expressed relative to the pelvis in its heading frame, and we report their mean distance to
the ground truth. Joint jerk is the mean absolute third derivative of the 29 joint angles, on
signals low-passed at 12.5\,Hz.

\paragraph{Speed.} Speed is measured on one H200. Latency is the wall-clock time of one call
at batch size 1, in which \fomo emits 10 frames (0.20\,s) and Ardy one block of 8 frames at
25\,Hz (0.32\,s). Throughput is the number of seconds of motion generated per wall-clock
second, at batch sizes from 1 to 10{,}000. \fomo is compiled with \code{torch.compile} and
uses TF32. Ardy as released reaches 43 seconds of motion per second. We speed it up seven-fold
with TF32 and CUDA graphs and by removing the unused text branch of its classifier-free
guidance, which leaves its output unchanged to within 2.1\,mm, and report this faster version.
Its TensorRT path is not measured, so its speed is a lower bound. Speed depends only on the
architecture, and we measure it on a single \fomo checkpoint.

\subsection{Motion quality and speed}
\label{app:ardy-quality}

This section adds details to \cref{tab:ardy}. \fomo runs at the deployed setting of one
network evaluation per 10 emitted frames. It leaves the joint limits in fewer frames than Ardy, and by a
fraction of Ardy's margin when it does (0.14$^\circ$ against 1.91$^\circ$). Throughput saturates
from a batch size of about 512 for both models, at about 9.8k seconds of motion per second for
\fomo and 300 for Ardy, and at batch size 1, \fomo still generates 97 seconds of motion per
second against 7.8 for Ardy. Since \fomo has twice as many frames per second of motion, its
throughput in frames is 64 times Ardy's.

\subsection{Root requests}
\label{app:ardy-root}

\Cref{tab:ardy-root} gives the errors with respect to the requested root trajectory, on the
rollouts of \cref{tab:ardy}. \fomo follows the requested velocity 4.5 times more closely and
the pelvis rotation almost four times more closely. Ardy is better on position, which it receives
in absolute form while \fomo integrates the requested rates. Ardy is also better on height,
which points to a limitation of \fomo. The trained models largely ignore root-height
requests, and the pelvis height follows the rest of the body instead.

\begin{table}[H]
\centering
\small
\begin{tabular}{@{}lcc@{}}
\toprule
 & Ardy & \fomo \\
\midrule
Velocity error, m/s $\downarrow$ & 0.086 & \textbf{0.019}$\pm$0.001 \\
Pelvis rotation error, $^\circ$ $\downarrow$ & 12.7 & \textbf{3.4}$\pm$0.1 \\
Heading error, $^\circ$ $\downarrow$ & 5.0 & \textbf{3.9}$\pm$0.0 \\
Height error, m $\downarrow$ & \textbf{0.008} & 0.064$\pm$0.002 \\
Position error, m $\downarrow$ & \textbf{0.020} & 0.073$\pm$0.002 \\
\bottomrule
\end{tabular}
\caption{Root request following on LAFAN1 (537 clips), on the rollouts of \cref{tab:ardy}.
\fomo: BONES only, 3M steps, mean $\pm$ s.d.\ over three seeds. Ardy's lead on position
follows from receiving it in absolute form, while \fomo integrates the requested rates.}
\label{tab:ardy-root}
\end{table}

\subsection{End-effector requests}
\label{app:ardy-ee-results}

\Cref{tab:ardy-ee} gives the errors for end-effector requests. Without the root, \fomo is about three times closer on hands and feet with far
smoother joints, but its heading drifts, since no request constrains it. With the root and
full hand and foot poses requested, the two tie on the hands and \fomo is slightly closer on
the feet; with positions only, \fomo is closer on both. Whenever the root is requested, \fomo
also holds the heading more closely.

\begin{table}[H]
\centering
\small
\begin{tabular}{@{}lcccc@{}}
\toprule
 & Hands, cm $\downarrow$ & Feet, cm $\downarrow$ & Heading, $^\circ$ $\downarrow$ & Joint jerk $\downarrow$ \\
\midrule
\multicolumn{5}{@{}l}{\emph{Root requested}} \\
Ardy & 32.5 & \textbf{19.2} & 3.9 & 585 \\
\fomo & \textbf{27.1}{\scriptsize$\pm$1.3} & 20.4{\scriptsize$\pm$0.7} & \textbf{1.0}{\scriptsize$\pm$0.3} & \textbf{383}{\scriptsize$\pm$11} \\
\addlinespace[2pt]
\multicolumn{5}{@{}l}{\emph{Root, hands and feet requested (position and rotation)}} \\
Ardy & \textbf{2.9} & 3.8 & 2.5 & 551 \\
\fomo & \textbf{2.9}{\scriptsize$\pm$0.4} & \textbf{3.3}{\scriptsize$\pm$0.3} & \textbf{1.4}{\scriptsize$\pm$0.6} & \textbf{515}{\scriptsize$\pm$5} \\
\addlinespace[2pt]
\multicolumn{5}{@{}l}{\emph{Hands and feet requested, no root (position and rotation)}} \\
Ardy & 8.2 & 11.3 & \textbf{10.6} & 699 \\
\fomo & \textbf{2.6}{\scriptsize$\pm$0.3} & \textbf{3.0}{\scriptsize$\pm$0.2} & 29.4{\scriptsize$\pm$1.4} & \textbf{532}{\scriptsize$\pm$5} \\
\addlinespace[2pt]
\multicolumn{5}{@{}l}{\emph{Root, hands and feet requested (position only)}} \\
Ardy & 7.6 & 8.2 & 3.5 & 919 \\
\fomo & \textbf{4.6}{\scriptsize$\pm$0.2} & \textbf{4.8}{\scriptsize$\pm$0.2} & \textbf{1.8}{\scriptsize$\pm$0.4} & \textbf{461}{\scriptsize$\pm$7} \\
\addlinespace[2pt]
\multicolumn{5}{@{}l}{\emph{Hands and feet requested, no root (position only)}} \\
Ardy & 13.1 & 14.2 & \textbf{19.5} & 1{,}648 \\
\fomo & \textbf{4.5}{\scriptsize$\pm$0.2} & \textbf{4.9}{\scriptsize$\pm$0.1} & 53.7{\scriptsize$\pm$3.1} & \textbf{483}{\scriptsize$\pm$7} \\
\bottomrule
\end{tabular}
\caption{End-effector requests on four LAFAN1 fight clips (\fomo: BONES only, 3M steps, mean $\pm$ s.d.\ over
three seeds). Hand and foot errors are measured relative to the pelvis in its heading frame for
both models; joint jerk is computed on signals low-passed at 12.5\,Hz (ground truth 506).
Ardy settings: guidance 1, keyframes every 4th frame with the root and every frame without.}
\label{tab:ardy-ee}
\end{table}

\section{The observation-request registry}
\label{app:registry}

A request selects channels and frames of the window (\cref{sec:obs}). In training, both are
drawn at random from a fixed list, which we call the registry. This appendix gives the list and
its probabilities. They determine which requests the kinematic world model has seen in
training, and thus which requests a policy can rely on.

\paragraph{Channel patterns.}
A channel pattern is a set of the kinematic groups of \cref{tab:channels}, or of parts of a
group. Parts are needed for the hands and the feet, whose groups hold a position and an
orientation. A request often fixes where a hand is and leaves its orientation free, which a
pattern over whole groups could not express. \Cref{tab:registry} lists the patterns. For every
training window, one pattern is drawn with probability $p_G$, and its channels form the set
$G$ of \cref{eq:request-mask}. The pattern \code{none} requests nothing, so the model also
learns to generate without a request.

\begin{table}[H]
\centering
\small
\begin{tabular}{@{}p{0.34\linewidth}p{0.40\linewidth}rr@{}}
\toprule
Pattern & Channels & Number & $p_G$ \\
\midrule
\code{none} & --- & 0 & 0.143 \\
\code{root\_z} & pelvis height & 1 & 0.029 \\
\code{yaw\_rate} & yaw rate & 1 & 0.029 \\
\code{vel\_xy} & planar root velocity & 2 & 0.036 \\
\code{vel} & planar root velocity and yaw rate & 3 & 0.036 \\
\code{tilt} & torso tilt & 3 & 0.029 \\
\code{root} & pelvis height, planar root velocity, yaw rate and torso tilt & 7 & 0.057 \\
\code{lh\_pos}, \code{rh\_pos}, \code{lf\_pos}, \code{rf\_pos} & position of one hand or foot & 3 & 0.050 each \\
\code{lh\_rot}, \code{rh\_rot}, \code{lf\_rot}, \code{rf\_rot} & orientation of one hand or foot & 6 & 0.029 each \\
\code{lh}, \code{rh}, \code{lf}, \code{rf} & full pose of one hand or foot & 9 & 0.029 each \\
\code{both\_hand\_pos}, \code{both\_foot\_pos} & positions of both hands or of both feet & 6 & 0.021 each \\
\code{hands}, \code{feet} & full poses of both hands or of both feet & 18 & 0.021 each \\
\code{contacts} & foot contacts & 4 & 0.029 \\
\code{joints} & joint configuration & 29 & 0.043 \\
\code{pose} & joint configuration and the poses of hands and feet & 65 & 0.029 \\
\code{all} & every channel & 76 & 0.029 \\
\bottomrule
\end{tabular}
\caption{Channel patterns of the training requests and their probabilities, rounded to three digits.
\code{lh}, \code{rh}, \code{lf} and \code{rf} stand for the left and the right hand and foot. The
numbers of channels follow \cref{tab:channels}.}
\label{tab:registry}
\end{table}

\paragraph{Temporal supports.}
The frames of a request are drawn independently of its channels, from the supports of
\cref{tab:request-temporal}. They form the set $S$ of \cref{eq:request-mask}, so a combination
of channels and frames has the probability
\begin{equation}
p(G,S)=p_G(G)\,p_S(S).
\label{eq:request-sampling}
\end{equation}
The kind of support is drawn once per batch, and its frames are drawn anew for every window.

\begin{table}[H]
\centering
\small
\begin{tabular}{@{}lp{0.62\linewidth}r@{}}
\toprule
Temporal support & Frames requested & $p_S$ \\
\midrule
\code{all\_frames} & all $N=50$ frames & 0.20 \\
\code{last\_n} & the last $n$ frames of the window, $n\sim U\{1,\ldots,N\}$ & 0.30 \\
\code{single\_frame} & one frame, drawn uniformly from the window & 0.20 \\
\code{k\_sparse} & $k$ distinct keyframes, $k\sim U\{1,\ldots,6\}$ & 0.30 \\
\bottomrule
\end{tabular}
\caption{Temporal supports of the training requests and their probabilities.}
\label{tab:request-temporal}
\end{table}

\paragraph{Entry dropout.}
The mask of \cref{eq:request-mask} is a rectangle, with the same channels on every requested
frame. After it is formed, each of its entries is removed with probability 0.3. Different
frames then request different channels, and the model also learns requests that are not
rectangular (\cref{fig:window-training}).

\paragraph{Requests in goal reaching.}
The policy of \cref{sec:td-planning} does not draw from the registry. It uses one fixed layout,
built from groups that the registry covers (\cref{eq:request-action}). It requests the planar
velocity and the yaw rate on the newest five frames of the window, the pelvis height, pitch
and roll on its last frame, and, through a gate, the joint configuration of the goal on one
frame. \Cref{app:action-ablation} compares this layout with others.

\FloatBarrier
\section{Proof and details of Rolling Value Guidance}
\label{app:rvg-proof}

This appendix proves \cref{prop:rvg} and gives the details that \cref{sec:gfql} leaves out.

\begin{proof}[Proof of Proposition~\ref{prop:rvg}]
With a linear critic, the objective of \cref{eq:rvg-trust-region} is
$Q_0+\sum_n\mathbb{E}_{q_n}[b_n^\top\varepsilon_n]$. It depends on $q$ only through the frame
marginals $q_n$, as do the constraints, so the problem separates over the noisy frames. We
consider one of them and drop the index $n$. Let $q$ be feasible, that is,
$\mathrm{KL}(q\,\|\,p)\le\delta$ with $p=\mathcal{N}(\mu,I)$. By the Gibbs variational
principle, $\mathbb{E}_q[f]\le\mathrm{KL}(q\,\|\,p)+\log\mathbb{E}_p[e^{f}]$ for every function
$f$ with $\mathbb{E}_p[e^{f}]<\infty$. We apply it to $f=b^\top\varepsilon/\lambda$ with a
multiplier $\lambda>0$ and use the moment-generating function of the Gaussian $p$,
\begin{equation*}
\mathbb{E}_q[b^\top\varepsilon]
\;\le\;\lambda\,\mathrm{KL}(q\,\|\,p)
+\lambda\log\mathbb{E}_p\big[e^{b^\top\varepsilon/\lambda}\big]
\;\le\;\lambda\delta+b^\top\mu+\frac{\|b\|_2^2}{2\lambda}.
\end{equation*}
The second step uses $\mathrm{KL}(q\,\|\,p)\le\delta$ and that $b^\top\varepsilon/\lambda$ is
Gaussian under $p$ with mean $b^\top\mu/\lambda$ and variance $\|b\|_2^2/\lambda^2$, so that
$\log\mathbb{E}_p\big[e^{b^\top\varepsilon/\lambda}\big]=b^\top\mu/\lambda+\|b\|_2^2/(2\lambda^2)$.
The right-hand side is smallest at $\lambda=\|b\|_2/\sqrt{2\delta}$, where it equals
$b^\top\mu+\sqrt{2\delta}\,\|b\|_2$, so no feasible $q$ exceeds this value. The distribution
$q^\star=\mathcal{N}(\mu+\Delta,I)$ with $\Delta=b/\lambda=\sqrt{2\delta}\,b/\|b\|_2$ attains
it, since
$\mathbb{E}_{q^\star}[b^\top\varepsilon]=b^\top\mu+b^\top\Delta=b^\top\mu+\sqrt{2\delta}\,\|b\|_2$.
It is feasible and its constraint is active, since
$\mathrm{KL}(q^\star\,\|\,p)=\tfrac12\|\Delta\|_2^2=\delta$. Hence $q^\star$ solves the problem.
It is the exponential tilt of $p$,
$q^\star(\varepsilon)\propto p(\varepsilon)\exp\!\big(b^\top\varepsilon/\lambda\big)$.
\end{proof}

\paragraph{The step on the window.}
\Cref{eq:value-guidance} follows from the proposition by the chain rule. By
\cref{eq:edit-window}, the noise of frame $n$ enters the window with the weight $\tau_n$, so
$b_n=\tau_n\nabla_{x_n}Q_\psi$ and the frame moves by $\tau_n\Delta_n$. With
$\delta=\tfrac12\eta^2C$ and
$\|\nabla_{x_n}Q_\psi\|_2=\sqrt{C}\,\operatorname{RMS}_C(\nabla_{x_n}Q_\psi)$,
\begin{equation*}
\tau_n\Delta_n
=\tau_n\sqrt{2\delta}\,\frac{\tau_n\nabla_{x_n}Q_\psi}{\tau_n\|\nabla_{x_n}Q_\psi\|_2}
=\eta\,\tau_n\,\frac{\nabla_{x_n}Q_\psi}{\operatorname{RMS}_C(\nabla_{x_n}Q_\psi)},
\end{equation*}
which is \cref{eq:value-guidance} with $D=\nabla_{X_t}Q_\psi$. Every noisy frame thus moves by
$\eta\,\tau_n$ per channel in RMS, and clean frames have $\tau_n=0$ and do not move. The shift
of the noise has the same length $\sqrt{2\delta}=\eta\sqrt{C}$ in every frame. It depends
neither on the mean $\mu_n$ nor on the scale of the gradient, only on its direction, and
$\eta$ is its RMS over the channels in standard deviations of the noise.

\paragraph{The budget over frames and steps.}
The budget of \cref{eq:rvg-trust-region} holds for every frame separately, since the kinematic
world model noises every frame independently and a single budget for the window could be spent
on one frame. It also holds per planning step, and at $\eta=0.075$ it is
$\delta\approx0.2$. RVG takes one step at every planning step, at
the cost of one gradient of the critic with respect to the window, and a frame that enters the
window as pure noise is edited at each of the four noisy levels before it is emitted, each
time with the gradient at the current state. At $\eta=0.075$, the four edits that are applied
to a frame add up to at most $2.5\,\eta\approx0.19$ per channel in RMS, about a fifth of the
standard deviation of a channel, since the channels are standardised (\cref{sec:obs}). This is
the sum of the applied edits and not a bound on the emitted frame, since the kinematic world
model acts between the edits. The
edit acts directly on every noisy frame, down to the block that is emitted at the next
planning step, whereas a request specifies values only on the frames it addresses, in our
experiments the newest ones (\cref{app:protocol}).

\paragraph{The total budget of a frame.}
The budget $\delta$ is measured from the noise as it is before an edit, which earlier edits
have already shifted. The total distance to the training noise is bounded nevertheless, since
a frame receives a fixed number of edits of a fixed length.

\begin{corollary}\label{cor:rvg-total}
Let the noise of a frame be $\mathcal{N}(0,I)$ when it enters the window, and let its $j$-th
edit shift it by the $\Delta_j$ of \cref{prop:rvg}. After $k$ edits, its noise is
$\mathcal{N}(S_k,I)$ with $S_k=\sum_{j\le k}\Delta_j$, and
\begin{equation*}
\mathrm{KL}\big(\mathcal{N}(S_k,I)\,\|\,\mathcal{N}(0,I)\big)=\tfrac12\|S_k\|_2^2\;\le\;k^2\delta,
\end{equation*}
with equality if and only if the $k$ shifts point in the same direction. The $k$-th step of
\cref{prop:rvg} therefore also solves \cref{eq:rvg-trust-region} with the additional
constraint $\mathrm{KL}\big(q_n\,\|\,\mathcal{N}(0,I)\big)\le k^2\delta$.
\end{corollary}

\begin{proof}
A shift by $\Delta_j$ maps $\mathcal{N}(S_{j-1},I)$ to $\mathcal{N}(S_j,I)$, and the KL
divergence between two Gaussians with unit covariance is half the squared distance of their
means. Every shift has the length $\|\Delta_j\|_2=\sqrt{2\delta}$, so the triangle inequality
gives $\|S_k\|_2\le k\sqrt{2\delta}$, with equality if and only if the shifts point in the same
direction. For the last claim, the solution of \cref{prop:rvg} satisfies the additional
constraint by the bound just shown, and it is optimal without this constraint, so it is
optimal with it.
\end{proof}

RVG edits a frame four times, so its noise stays within $16\,\delta=8\,\eta^2C$ of the
training noise, which is 3.4 at $\eta=0.075$ and 0.97 at $\eta=0.04$. The accumulated shift is
at most $4\,\eta$ per channel in RMS, 0.3 and 0.16 standard deviations of the noise. These are
worst cases. If the four shifts are orthogonal, the total is $4\,\delta$. The corollary takes
every edit to remain in the frame as a shift of its noise, as \cref{sec:gfql} does. This is
exact for the block of pure noise. At the lower levels, the model estimates the clean frame
anew at every update, and part of an earlier shift then changes the clean frame instead of the
noise, which is the intended effect of guidance.

\paragraph{Partly denoised frames.}
\Cref{sec:gfql} takes the noise of a frame to be Gaussian in all four noisy blocks. For the
block of pure noise this is exact, and for the three blocks that are already partly denoised
it holds given the clean frame. At the level $\tau>0$, a training frame is
$(1-\tau)x+\tau\varepsilon$ with its clean frame $x$ and a draw $\varepsilon$ of standard
Gaussian noise (\cref{eq:diffusion-forcing}), and the rolling sampler is designed to keep the
frames of the window on this distribution while it lowers their levels
(\cref{sec:interfaces}). Given $x$, the noise is therefore Gaussian with unit covariance at
every level. The clean frame is not known, however, so we show that the budget still bounds
how far an edit takes the frame itself. Let $p$ and $q$ be the distributions of the noise of a
frame before and after the edit. Given $x$, the frame is an invertible function of the noise,
so its distributions before and after the edit are $\mathrm{KL}(q\,\|\,p)$ apart. Without $x$,
we compare the distributions $P^p_\tau$ and $P^q_\tau$ of the frame over all clean frames.
Both are mixtures over the same clean frames, so the joint convexity of the KL divergence
gives
\begin{equation*}
\mathrm{KL}\big(P^q_\tau\,\|\,P^p_\tau\big)
\;\le\;\mathbb{E}_x\big[\mathrm{KL}(q\,\|\,p)\big]=\mathrm{KL}(q\,\|\,p)\;\le\;\delta.
\end{equation*}
For pure noise, $\tau=1$, the frame does not depend on $x$ and the first inequality is an
equality. The divergence $\mathrm{KL}(q_n\,\|\,p_n)$ is thus exactly the KL divergence between
the edited and the unedited frame for the block of pure noise, and an upper bound on it for
the other three blocks. If the frame has not been edited before, $p=\mathcal{N}(0,I)$ and
$P^p_\tau$ is the distribution of the training frames at the level $\tau$.

\section{Learners and RL hyperparameters}
\label{app:rl}

\Cref{alg:practical} states the learner generically. This appendix gives the reward, the training data
and the two learners we
use, TD3+BC and FQL, in full. They share the critic and differ in the request policy and in
its BC term. Both write the policy as a function $\request=\pi_\omega(s,g,\xi)$ of the state,
the goal and a noise draw $\xi\sim\mathcal{N}(0,I)$, so a sampled request is differentiable
with respect to the state. \Cref{tab:rl-hparams} lists their hyperparameters.

\paragraph{State feature.}
The window $X_t$ has $N\times C=3{,}800$ dimensions. Rather than feeding it to the critic
and the request policy directly, it is more efficient to use a learned low-dimensional feature
of the kinematic world model, so both networks read the window $X$ through
$h_\theta(X)$. The feature
$h_\theta(X)\in\mathbb{R}^{512}$ is the hidden state of the frozen world model's middle
transformer block, mean-pooled over the frames, from a single forward pass at the window's own
noise levels and without a request. Leaving out the request keeps the feature a function of
the state alone, since the request is part of the action. Because $h_\theta$ is
differentiable, the critic is differentiable with respect to the window, which RVG needs to
take its gradient (\cref{eq:value-guidance}). For offline rows, the feature is computed once from the clean window, re-noised to the
staircase levels.

\paragraph{Network inputs.}
The policy and the critic read the pair $(s_t,g)$ through the vector
\begin{equation}
\begin{split}
\big[\,&h_\theta(X_t),\;
\Delta p_{xy}^{R\rightarrow g},\;
\operatorname{Log}((R_t^R)^\top R^g),\;
z_t^{\mathrm{ref}}-z_t^R,\;
\operatorname{Log}((R_t^R)^\top R_t^{\mathrm{ref}}),\\
&q_t^R,\;\zeta_t^R,\;
z^g-z_t^R,\;\operatorname{wrap}(q^g-q_t^R)\big],
\end{split}
\label{eq:robot-state}
\end{equation}
where the superscripts $R$, $\mathrm{ref}$ and $g$ mark the measured robot, the reference
pose $y_{t-1,E}$ and the goal. The goal displacement $\Delta p_{xy}^{R\rightarrow g}$ is
expressed in the robot's heading frame and $\operatorname{Log}$ is the shortest
$\mathrm{SO}(3)$ logarithm, so the goal enters relative to the \emph{measured robot}, not to
the plan. The reference error in height and orientation tells the policy how far the robot
lags behind its plan. The 29 joint angles $q_t^R$ and the projected gravity $\zeta_t^R$
describe the robot's posture, and the last 30 entries give the height and joint differences
to the goal posture, 583 dimensions in total. In the walled room, the measured pelvis position and
heading in room coordinates are appended (587 dimensions). In the furnished rooms, the
measured pelvis position, heading and height in room coordinates are appended, together with one
descriptor per piece of furniture, computed from the known layout: its centre relative to the
pelvis in the robot's heading frame, its half extents, and the sine and cosine of its yaw
relative to the robot's heading. There are five descriptor slots, with empty slots set to zero,
so the state has 628 dimensions.
Episode time is not observed.

\paragraph{Success and reward.}
Let $(p,R)$ and $(p^g,R^g)$ be the pelvis position and orientation of the measured robot and
of the goal $g$. Success is
\begin{equation}
\|p_{xy}-p^g_{xy}\|_2<\epsilon_p
\quad\land\quad
d_{\mathrm{SO}(3)}(R,R^g)<\epsilon_R,
\label{eq:robot-success}
\end{equation}
checked after every planning step, with the thresholds $\epsilon_p$ and $\epsilon_R$ of
\cref{sec:exp-setup}. The reward $r(s,a,g)$ is sparse, with $+100$ on success, $-100$ on failure and zero
otherwise. With a sparse reward and $\gamma<1$, the optimal policy reaches the goal in
as few steps as possible, whereas dense reward shaping can change the optimal policy unless
it is potential-based~\citep{ngshaping} and, in its common distance-to-goal form, traps
learning in local optima~\citep{siblingrivalry}. Success and failure terminate
the episode. In the rooms, a failure is any contact with a wall or an obstacle. Falls do not
terminate the episode, so the policy can learn to recover. The time limit is a truncation and
keeps its bootstrap target, and the discount is $\gamma=0.995$ per planning step.

\paragraph{Training without the tracker.}
\label{app:ood}
For the open-loop references of \cref{tab:app-kin}, the learners are trained without the
tracker and the robot. The state is then $[X_t,\,y_{t-1,E}]$, success is judged on the
generated reference, and the policy and the critic read the feature $h_\theta(X_t)$ and the
goal relative to the last emitted frame $y_{t-1,E}$, given as planar displacement, height,
yaw, pitch, roll and joint angles.
\fomo is stable over long autoregressive rollouts, but RL is known to exploit
idiosyncrasies of its environment. In this setting, we therefore also end an episode as
a failure when the generated motion becomes hard for \fomo to denoise. We read the last
$N$ emitted frames as a clean window $X$ and noise it along the straight path of flow
matching, $X^\tau=(1-\tau)X+\tau\varepsilon$ with $\varepsilon\sim\mathcal{N}(0,I)$. \fomo
predicts the velocity $\hat v_\theta(X^\tau,\tau)$ without a request, and the
out-of-distribution score is its mean squared error against the true velocity
$v=\varepsilon-X$, averaged over the entries of the window and over five noise levels,
\begin{equation}
\mathcal{O}(X)=\frac{1}{5}\sum_{\tau\in\mathcal{T}}
\frac{\big\|\hat v_\theta(X^\tau,\tau)-(\varepsilon-X)\big\|^2}{NC},
\qquad
\mathcal{T}=\{10,30,60,100,140\}/149,
\label{eq:ood-score}
\end{equation}
with one noise sample per level. The score is low on motion that \fomo denoises well, and an
episode fails when $\mathcal{O}(X)>0.6$. In this setting, success gives $+100$ and failure
$-1$. SMP~\citep{smp} turns a frozen motion diffusion model into a reward of this kind,
while we use the score only to terminate. In robot goal reaching, failure is measured on the
robot instead.

\paragraph{Training data.}
BONES is motion capture, without goals, actions or rewards. We cut every clip into
$N$-frame windows at a stride of $E=10$ frames, so a window gives the state and the next
window the next state. The frozen tracker executes every recorded clip in the simulator
once, and each recorded window is paired with the robot state measured at that time, about
4.4M transitions. The request of a transition is read from the recorded frames, and its noise
edit is zero, since recorded motion is not edited. The in-distribution goal of a transition
is the pose up to 160 steps later in the same clip. The goals are drawn anew for every batch,
in-distribution with probability 0.2 and random with probability 0.8. The current policy
collects the online transitions on goals drawn as in the task. In the furnished rooms, the
offline data is still needed to find the sparse reward. We place recorded chunks at random in
the room, with a start and a goal pose that are free of contact, and relabel the last frame
of a chunk as its goal. A chunk that reaches it without contact is a success, and one that
touches the furniture or a wall is a failure, with the same sparse reward as in the task.
Interaction does the rest.

\paragraph{Critic.}
Each learner trains two critics $Q_{\psi_1},Q_{\psi_2}$, MLPs with three hidden layers of 512
units. The critic $Q_\psi$ of the main text is their pessimistic reduction
$\mathcal{P}(\mathbf{q})=\frac{1}{K}\sum_i q_i-\frac{\beta}{K(K-1)}\sum_{i\neq j}|q_i-q_j|$,
which with $K=2$ and $\beta=0.5$ equals $\min(q_1,q_2)$. For a transition
$(s,\request,r,s',g,d)$ from any of the three sources of \cref{sec:td-data}, the critics
regress
\begin{equation}
y=\min\!\Big(r+d\,\mathcal{P}\big(\mathbf{Q}_{\bar\psi}(s',\pi_\omega(s',g,\xi'),g)\big),\;r_{\mathrm{reach}}\Big),
\qquad
\mathcal{L}_{\mathrm{TD}}=\mathbb{E}_{\mathcal{B}}\Big[\tfrac12\textstyle\sum_i\big(Q_{\psi_i}(s,\request,g)-y\big)^2\Big],
\label{eq:td-target}
\end{equation}
where $d$ is the stored discount ($\gamma$, or 0 at termination), $\xi'$ is a fresh noise
draw, and the clip caps the target at the largest achievable return $r_{\mathrm{reach}}$. The
target critics $\bar\psi$ follow $\psi$ by Polyak averaging,
$\bar\psi\gets(1-\rho)\,\bar\psi+\rho\,\psi$ after every update. Neither learner keeps a
target policy, so the request in the target comes from the current policy. Both learners
scale the Q term of the policy loss by
$\lambda_Q=\alpha_Q/\mathbb{E}_{\mathcal{B}}\big|\mathcal{P}\big(\mathbf{Q}_\psi(s,\pi_\omega(s,g,\xi),g)\big)\big|$,
which is not differentiated. In the policy loss, the Q term is taken on all rows of the
batch and the BC term only on the demonstrations $\mathcal{M}$.

\paragraph{Guidance.}
RVG acts whenever the policy interacts with the world model, during online collection and at
deployment. The request is drawn from the unedited state, and the noise edit uses the gradient
of the learned critic at a request drawn from the policy. The critic takes
only the request as input. This suffices because guidance computes the noise edit from the
state, so the edit acts as part of the transition, and online transitions store the state
before the edit. The critic thus tracks the value of the guided policy that \cref{sec:gfql}
improves, with a lag, since the replay also holds transitions made under earlier guidance.

\paragraph{Guidance gradient.}
The gradient $D$ of \cref{eq:value-guidance} is taken of the learned critic at the policy's
request for the same window,
\begin{equation}
D=\nabla_{X_t}\,\mathcal{P}\Big(\mathbf{Q}_\psi\big(s(X_t),\pi_\omega(s(X_t),g,\xi),g\big)\Big),
\label{eq:practical-guidance}
\end{equation}
with a noise draw $\xi$ that is independent of the one behind $\request_t$. It flows through
the critic, the policy's input and the frozen feature $h_\theta$, so it also accounts for how
the request would change with the window. The world model is still conditioned on
$\request_t$.

\paragraph{Monte-Carlo anchor.}
In a demonstration, the recorded robot reaches its in-distribution goal after $k^*$ steps,
so its return is known without bootstrapping, $G_{\mathrm{MC}}=r_{\mathrm{reach}}\gamma^{k^*}$.
In robot goal reaching, this return anchors the critics on the demonstrations,
\begin{equation}
\mathcal{L}_{Q}
=\mathcal{L}_{\mathrm{TD}}
+w_{\mathrm{MC}}\,
\mathbb{E}_{\mathcal{M}}\Big[
 \tfrac{1}{2}\textstyle\sum_i\big(Q_{\psi_i}(s,\request,g)-G_{\mathrm{MC}}\big)^2\Big],
\label{eq:hybrid-critic}
\end{equation}
which replaces $\mathcal{L}_{\mathrm{TD}}$ in line~\ref{alg:critic} of \cref{alg:practical}.
We use $w_{\mathrm{MC}}=1$. Online rows enter only through $\mathcal{L}_{\mathrm{TD}}$.

\paragraph{TD3+BC.}
The policy adds Gaussian noise to a tanh-squashed network $\mu_\omega$,
$\pi_\omega(s,g,\xi)=\mu_\omega(s,g)+\sigma\xi$ with $\sigma=0.1$, clipped to the request range.
The BC term regresses $\mu_\omega$ onto the demonstrated requests,
\begin{equation}
\mathcal{L}_{\pi}
=-\lambda_Q\,\mathbb{E}_{(s,g)\sim\mathcal{B},\xi}\,\mathcal{P}\big(\mathbf{Q}_\psi(s,\pi_\omega(s,g,\xi),g)\big)
+\alpha_{\mathrm{BC}}\,\mathbb{E}_{(s,\request,g)\sim\mathcal{M}}\big\|\mu_\omega(s,g)-\request\big\|_2^2 .
\label{eq:td3bc-actor}
\end{equation}
For the target request of \cref{eq:td-target}, the noise is clipped to $\pm0.3$, and the
evaluation uses $\mu_\omega(s,g)$.

\paragraph{FQL.}
The behaviour model $v_\nu$ is a conditional rectified flow over requests. For flow time
$\kappa\sim U[0,1]$ and $\request_\kappa=(1-\kappa)\xi+\kappa\request$,
\begin{equation}
\mathcal{L}_{\mathrm{flow}}
=\mathbb{E}_{(s,\request,g)\sim\mathcal{M},\xi,\kappa}
\left[
\left\|v_\nu(s,g,\request_\kappa,\kappa)-(\request-\xi)\right\|_2^2
\right].
\label{eq:fql-flow}
\end{equation}
The flow never sees random-goal rows or online requests and is fitted alongside the policy,
in line~\ref{alg:actor} of \cref{alg:practical}. $F_\nu(s,g,\xi)$ integrates it from $\xi$
with ten Euler steps. The policy $\pi_\omega(s,g,\xi)$ is a one-step, tanh-squashed
network that takes the noise as an input. The BC term distils it towards the flow with
the same noise,
\begin{align}
\mathcal{L}_{\mathrm{distill}}
&=\mathbb{E}_{(s,g)\sim\mathcal{B},\xi}
\left[\left\|
\pi_\omega(s,g,\xi)-\operatorname{sg}[F_\nu(s,g,\xi)]
\right\|_2^2\right],
\label{eq:fql-distill}\\
\mathcal{L}_{\pi}
&=\lambda_Q\Big[
-\mathbf{1}_{u>u_{\mathrm{warm}}}\,
\mathbb{E}_{(s,g)\sim\mathcal{B},\xi}\,\mathcal{P}\big(\mathbf{Q}_\psi(s,\pi_\omega(s,g,\xi),g)\big)
+\alpha_{\mathrm{dist}}\mathcal{L}_{\mathrm{distill}}
\Big],
\label{eq:fql-actor-full}
\end{align}
where $\operatorname{sg}$ stops gradients and the policy only follows the flow during the
first $u_{\mathrm{warm}}$ updates. At deployment the flow is discarded. One noise draw and
one forward pass of $\pi_\omega$ produce the request, so the policy stays stochastic.

\begin{table}[h]
\centering
\small
\begin{tabular}{@{}ll@{}}
\toprule
Hyperparameter & Value \\
\midrule
Learner & FQL or TD3+BC; GFQL is FQL with RVG \\
Critic ensemble & 2 members \\
Batch size & 4096 (half offline cache, half online replay) \\
Optimiser / learning rate & Adam / $3\times10^{-4}$ \\
Hidden sizes & $512 \times 3$ (policy, flow and critics) \\
Discount $\gamma$ & 0.995 \\
Pessimism penalty $\beta$ & 0.5 \\
$\alpha_Q$ / $\alpha_{\mathrm{dist}}$ (FQL) / $\alpha_{\mathrm{BC}}$ (TD3+BC) & 1.0 / 10.0 / 1.0 \\
$w_{\mathrm{MC}}$ (\cref{eq:hybrid-critic}) & 1.0 \\
TD3+BC noise $\sigma$ / target noise clip & 0.1 / 0.3 \\
FQL flow integration & 10 Euler steps (training target only) \\
FQL Q warm-up $u_{\mathrm{warm}}$ & 25{,}000 updates \\
Target smoothing (Polyak) $\rho$ & 0.005 \\
Gradient clipping & 1.0 \\
Parallel online environments & 512 \\
Updates per environment step $U$ & 16 \\
Replay capacity & 1\,M \\
Total updates & 1\,M \\
Probability of an in-distribution goal (offline) & 0.2 \\
Online replay warm-up & 25{,}000 transitions \\
Policy state / request & 583 (587 in the room, 628 in the furnished rooms) / 20 dimensions \\
Control step & \code{n\_emit} $= 10$ frames $=$ 200\,ms (5\,Hz) \\
Episode horizon & 160 steps $=$ 32\,s \\
Success thresholds & 20, 10 or 5\,cm planar, with $20^\circ$, $10^\circ$ or $5^\circ$ full pelvis rotation \\
$r_{\mathrm{reach}}$ / $r_{\mathrm{term}}$ & $+100$ / $-100$ \\
Guidance strength $\eta$ (GFQL) & 0.075 (headline) or 0.04, one step per planning step \\
\bottomrule
\end{tabular}
\caption{Hyperparameters of both learners for robot goal reaching.}
\label{tab:rl-hparams}
\end{table}

\section{Extended related work}
\label{app:related}

This appendix complements \cref{sec:related}. It first relates RVG to other ways of steering
diffusion models, and then covers work that is related to ours less directly.

\paragraph{Steering diffusion models with rewards and values.}
A reward can be imposed on a diffusion model by fine-tuning its weights with RL, by guiding
its sampler or by acting on its noise. We keep the kinematic world model frozen, so that one
model serves every tracker and scene. DSRL~\citep{dsrl} trains an RL actor over the initial
noise of a frozen policy, which is reported to scale poorly to high-dimensional
noise~\citep{lorn}. DNO and D-Flow~\citep{dno,dflow} optimise the noise of motion diffusion
and flow models through the sampler, anew for every sample, and OneSteer~\citep{onesteer}
optimises the input noise of a frozen one-step diffusion controller for whole-body tracking
against differentiable task costs. RVG shares the view of noise as a control variable, but
needs neither a noise actor nor an inner optimisation, since it takes one critic-gradient
step per decision on a live rolling window. To our knowledge, guidance of rolling or
receding-horizon samplers in closed loop has so far relied on hand-written rewards and
costs~\citep{diffusionforcing,diffusecloc,beyondmimic}, where RVG uses a critic learned by TD.

\paragraph{Classifier and value guidance.}
\Cref{prop:rvg} tilts a Gaussian by the exponential of a linear critic, which shifts its mean.
The same tilt underlies classifier and value guidance~\citep{classifierguidance,diffuser},
which shift the mean of each denoising step along the gradient of a classifier or of a learned
return, and QGPO~\citep{qgpo}, which samples from the behaviour prior reweighted by the
exponentiated critic. \Cref{sec:gfql} compares the size of their shifts with ours. The methods
also differ in what their value has seen. Diffuser regresses its return model on the dataset,
and QGPO evaluates its improved policy offline. Neither value is learned from rollouts of the
guided sampler. Our critic is also trained on online rollouts that use guidance
(\cref{sec:fql}), so it tracks the value of the guided policy.

\paragraph{Normalised and trust-region guidance.}
Steps whose size does not depend on the scale of the gradient have been proposed before.
DSG~\citep{dsg} constrains the guided sample of a denoising step to the sphere on which its
Gaussian noise concentrates, which for a linearised loss gives a step along the normalised
gradient that takes the place of a part of the sampled noise. Trust
Sampling~\citep{trustsampling} takes several normalised steps of constant size at every noise
level. OMEGA~\citep{omega} bounds the KL divergence between the guided and the unguided
denoising step and solves the constrained problem numerically. For critics, FMQ~\citep{fmq}
maximises the linearised critic within a ball around the output of a reference policy.
QPILOTS~\citep{qpilots} starts from a relative-entropy problem like
\cref{eq:rvg-trust-region}, posed on the actions of a flow policy, in practice rescales the
gradient of the critic to the norm of the velocity of that policy, and trains its critic by
TD on actions of the steered policy. \Cref{prop:rvg} combines these elements for the noise of
a rolling window. It keeps the KL constraint as a hard budget for every frame, linearises the
critic and solves the problem in closed form. The shift is added to the noise that is already
in the window, so that no noise is replaced, and the total over the four edits of a frame is
bounded as well (\cref{cor:rvg-total}).

\paragraph{Kinematic motion generation.}
Spatial constraints are imposed at sampling time, by imputation, guidance or optimisation of
the noise~\citep{priormdm,gmd,omnicontrol,dno,maskcontrol}, or they are given to the network
as a masked partial observation of the motion~\citep{condmdi,kimodo,ardy}, as in our
observation requests. Other motion models with per-frame noise
levels generate from text or audio~\citep{cmdm,flooddiffusion,discoforcing,rollinggestures},
two of them with flow matching, or control physics-based characters~\citep{uniphys}, and none
of them takes kinematic constraints on future frames as an input. The constraint mask over
frames and channels, the scattered keyframes and the explicit request
loss of \cref{sec:df} all follow Ardy~\citep{ardy}.

\paragraph{Motion models as environments.}
After Motion VAEs~\citep{mvae}, policies that act through the latent variable of an
autoregressive motion model were also trained in furnished scenes~\citep{gamma,dimos}. Ardy
handles distant goals inside the generator and counts it among its features that it
needs no such policy~\citep{ardy}. Value functions over recorded motion have a precedent in
controllers computed by approximate dynamic programming on a motion
database~\citep{treuille2007,motionfields}. Stitching is also possible without TD, for
instance by composing short diffusion plans at inference~\citep{compdiffuser}.

\paragraph{From kinematic plans to physical execution.}
A kinematic generator in
front of a tracker supplies the reference from text, commands or
keyframes~\citep{drecon,closd,textop,motionbricks}. To remove the mismatch between the two,
the tracker is
fine-tuned on the plans of the frozen generator~\citep{closd,zhang2026wholebody}. The
generator is adapted to the tracker, by a simulated imitation step inside its denoising
loop~\citep{physdiff}, by retraining on motions that the tracker has corrected~\citep{parc},
or by fine-tuning with the outcome of the tracker as reward~\citep{rlpf,physmodpo,gentrack}.
Or candidate plans are selected at test time, by simulating them or
with a learned verifier~\citep{s3,texedo}. Other approaches dispense with the kinematic
generator and
place the motion prior inside the physics-based policy~\citep{amp,maskedmimic,smp}, or in a
diffusion model over states and actions that is guided by hand-written
costs~\citep{diffusecloc,beyondmimic,uniphys}. Behaviour foundation
models~\citep{fb,metamotivo,bfmzero} learn the whole-body policy itself by unsupervised
off-policy RL regularised towards motion capture and reach goal postures without further
training. In physics, motion capture carries no actions and can only regularise such a policy,
whereas in our decision problem every clip is a sequence of complete transitions.

\paragraph{Concurrent work.}
Of the concurrent works of \cref{sec:related}, Generate, Track, Improve~\citep{gti} is shown
on a real G1 that climbs stairs. The model of ADAPT~\citep{adapt} is a
prior over states and actions trained on tracked rollouts, so there is no kinematic plan to
align with a tracker. HIPC~\citep{hipc} relies on an external navigation module in scenes.

\section{Outlook: goal reaching from a head depth camera}
\label{app:depth}

\begin{figure}[!t]
\setlength{\rrlab}{0.024\textwidth}%
\setlength{\rrsep}{0.006\textwidth}%
\setlength{\rrw}{\dimexpr(\textwidth-\rrlab-3\rrsep)/4\relax}%
\newcommand{\dpframe}[1]{%
  \begin{tikzpicture}[inner sep=0pt]
    \path[use as bounding box] (0,0) rectangle (\rrw,0.6\rrw);
    \begin{scope}[x=\rrw, y=0.6\rrw]
      \begin{scope}
        \clip[rounded corners=2pt] (0,0) rectangle (1,1);
        \node[anchor=south west] at (0,0) {\includegraphics[width=\rrw]{#1}};
      \end{scope}
    \end{scope}
  \end{tikzpicture}}%
\makebox[\textwidth][l]{%
  \makebox[\rrlab][l]{\rotatebox{90}{\makebox[0.5625\rrw][c]{\footnotesize (a) Room}}}%
  \rrframe[{\node[rrtag, text=rrstart, anchor=north west] at (0.022,0.95) {start, facing away};}]%
    {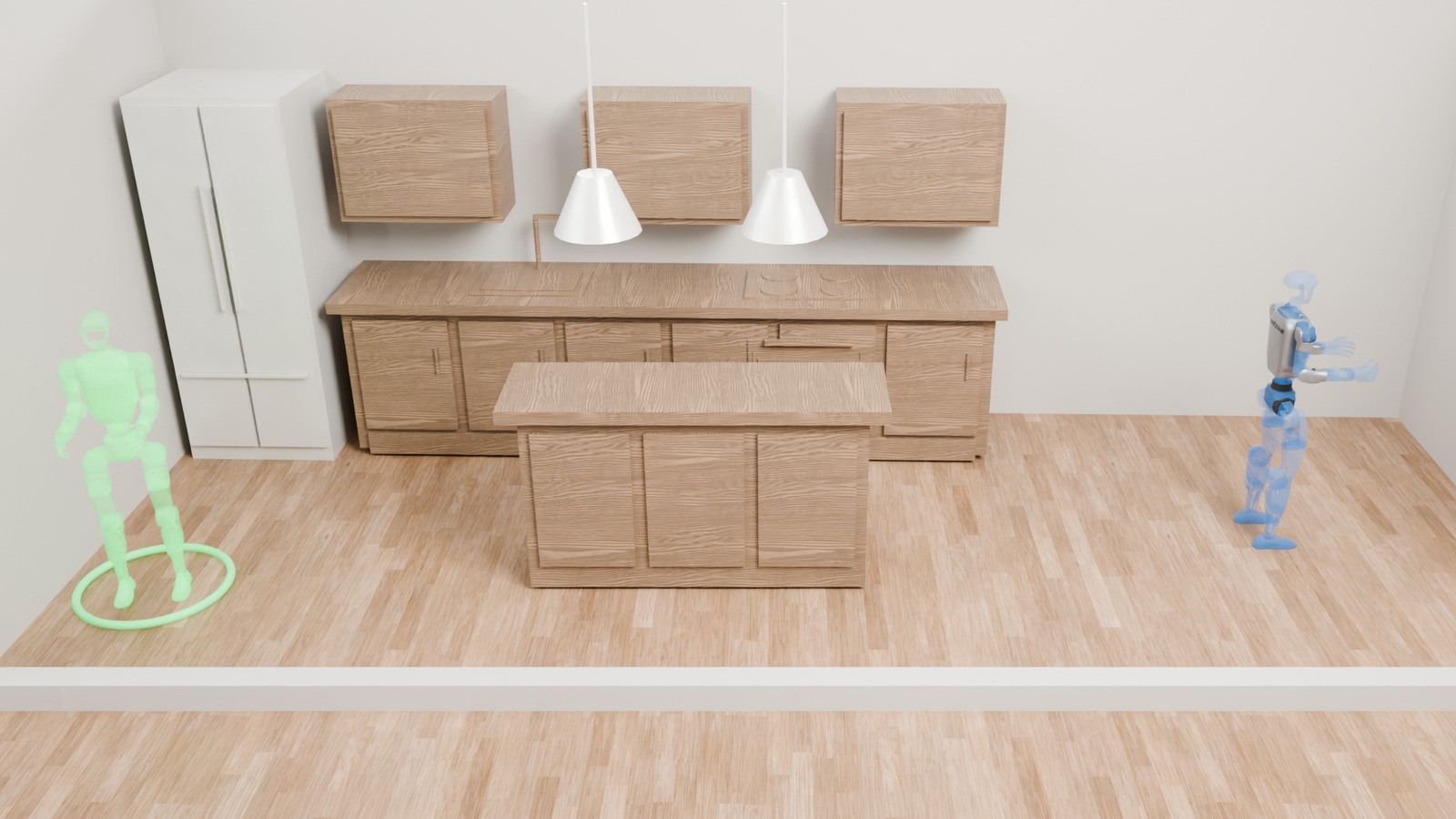}{0.5625}{0\,s}\rrgap
  \rrframe{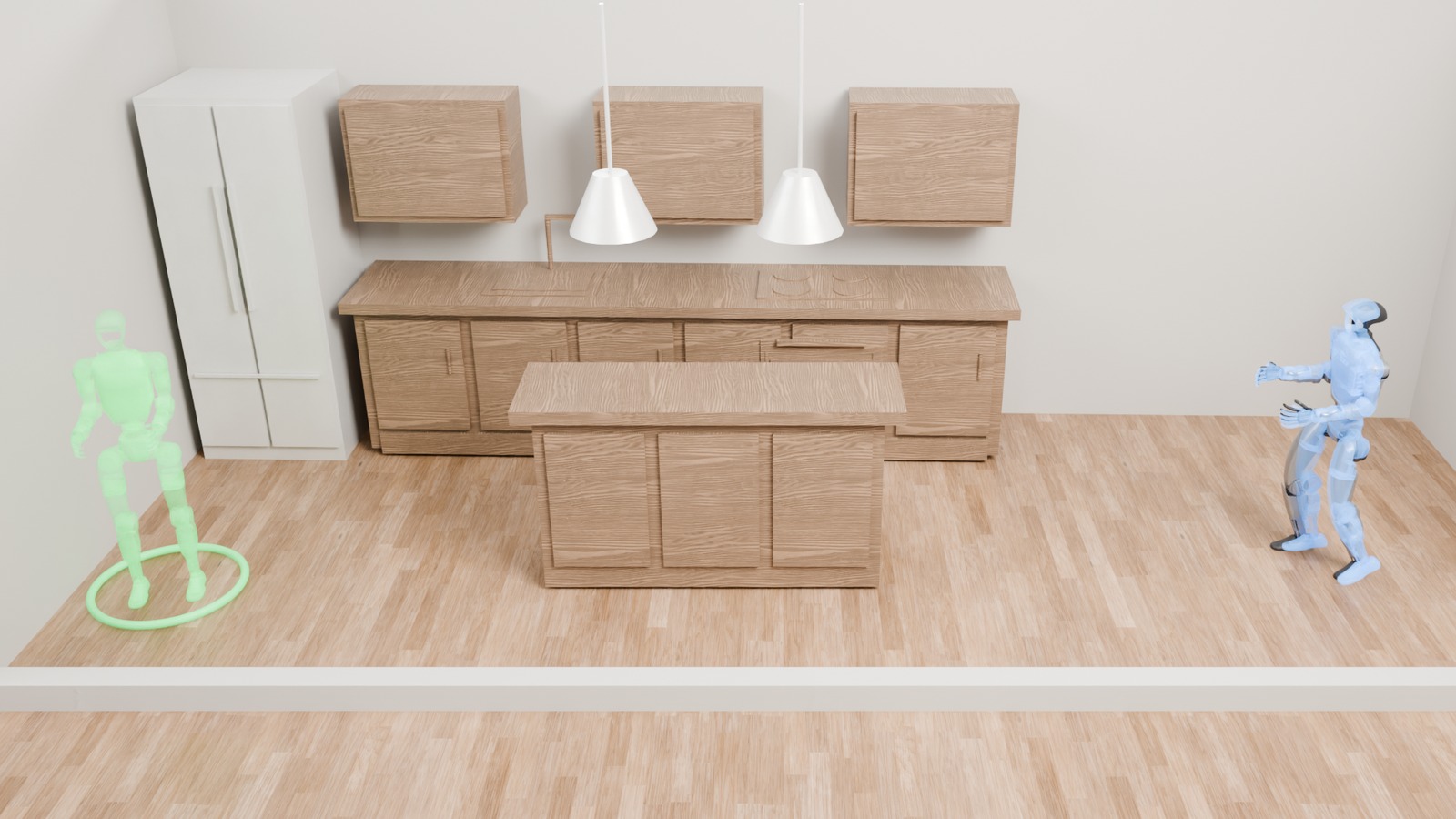}{0.5625}{2.4\,s}\rrgap
  \rrframe{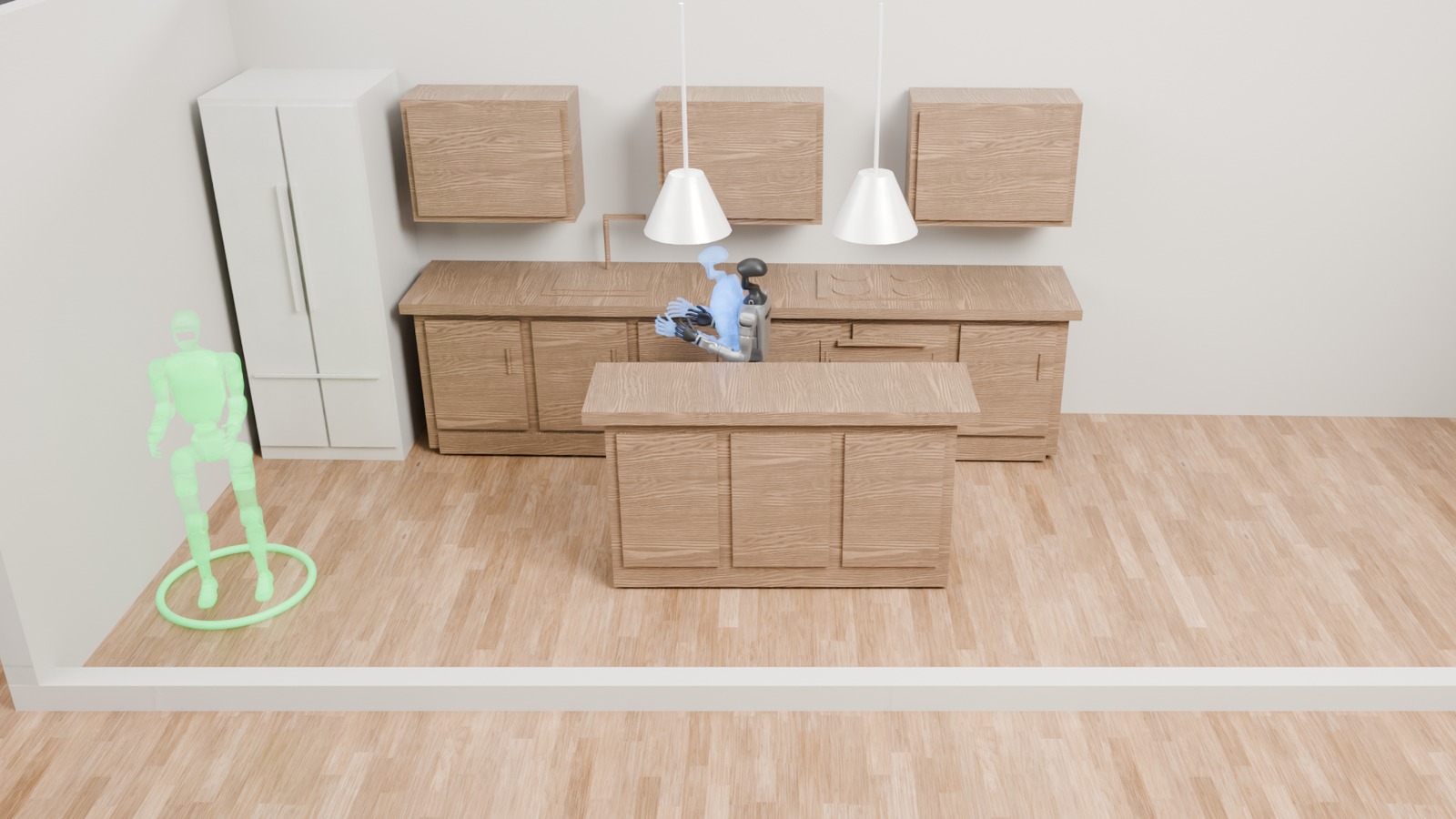}{0.5625}{7.2\,s}\rrgap
  \rrframe[{\node[rrtag, text=rrgoal, anchor=north west] at (0.022,0.95) {goal reached};}]%
    {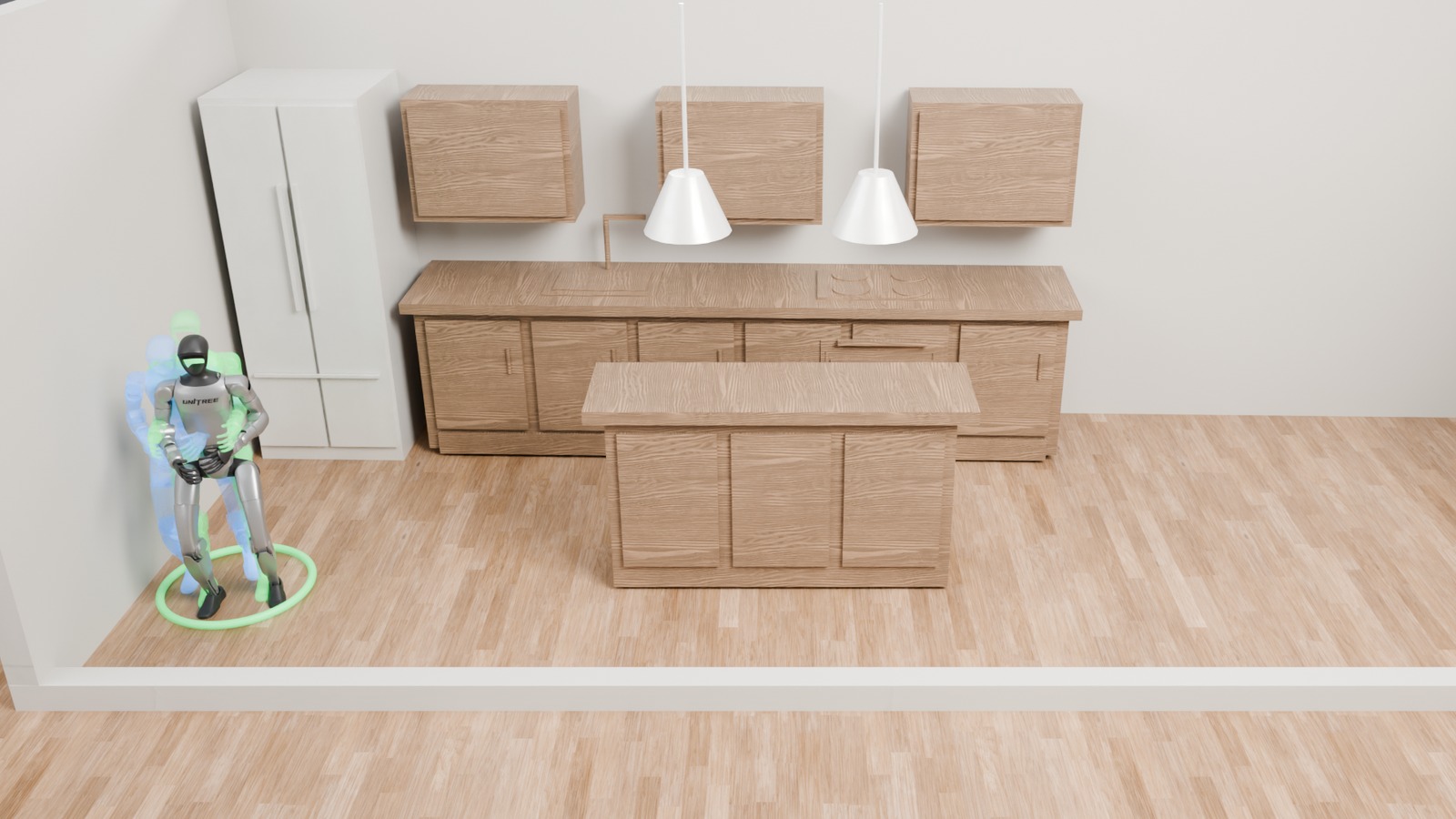}{0.5625}{12.8\,s}}\\[2\rrsep]
\makebox[\textwidth][l]{%
  \makebox[\rrlab][l]{\rotatebox{90}{\makebox[0.6\rrw][c]{\footnotesize (b) Policy input}}}%
  \dpframe{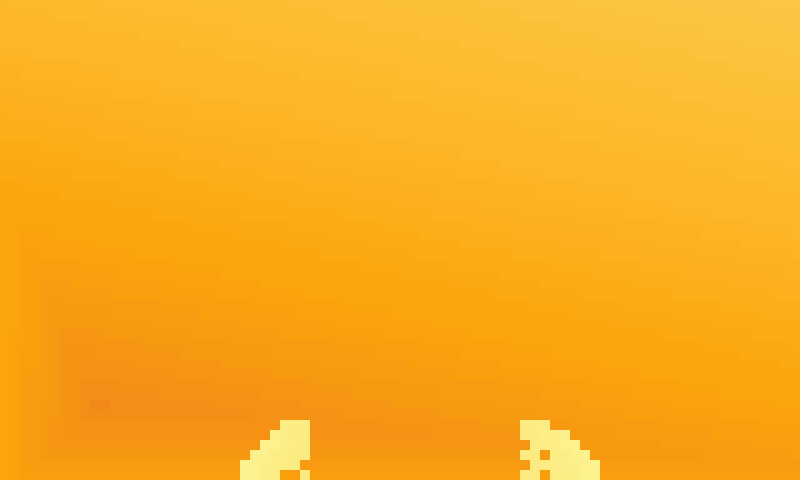}\rrgap
  \dpframe{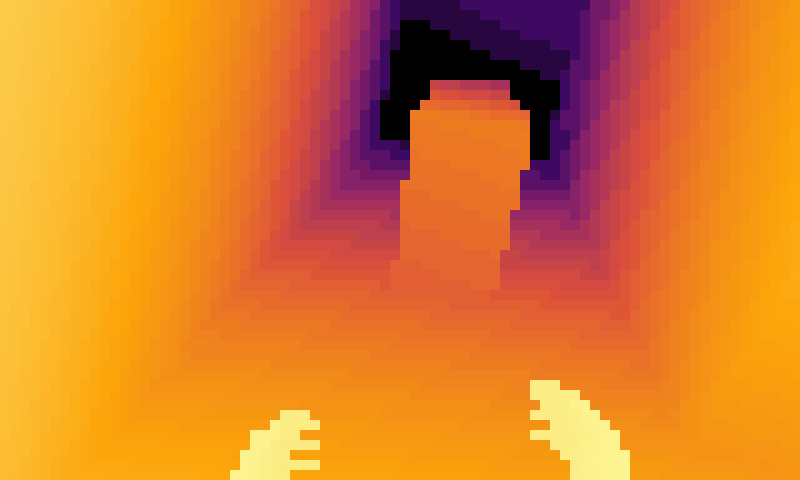}\rrgap
  \dpframe{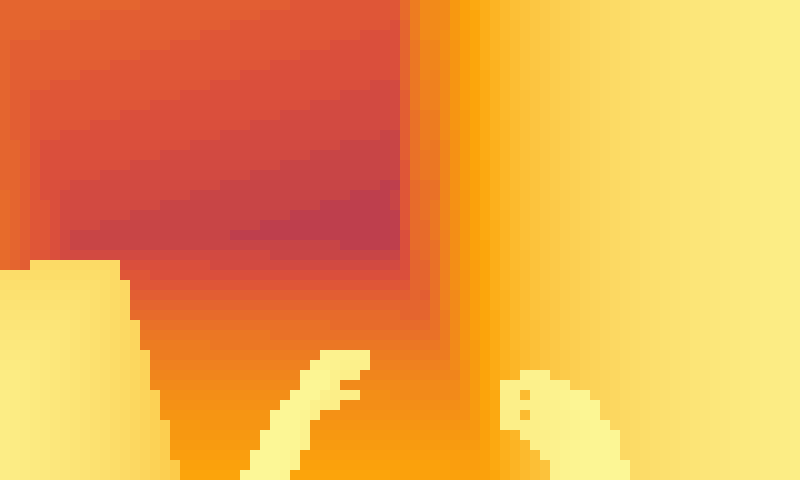}\rrgap
  \dpframe{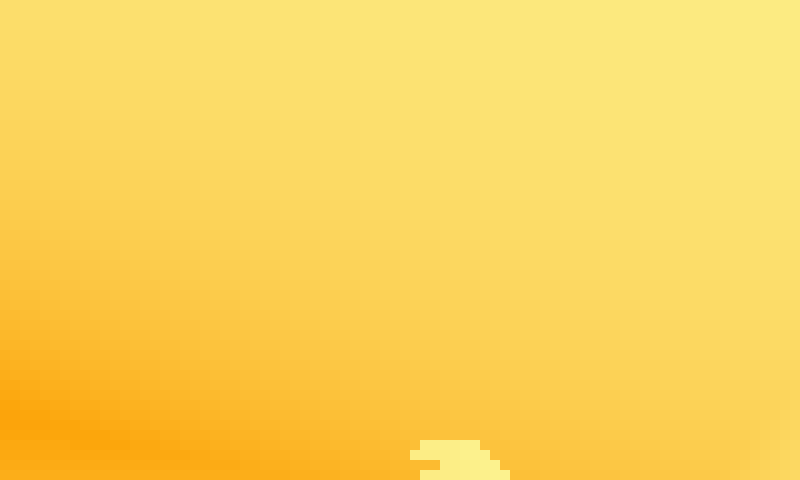}}\\[1.5\rrsep]
\makebox[\textwidth][l]{\hspace{\rrlab}{\scriptsize 0.2\,m\;%
  \raisebox{0.15ex}{\includegraphics[width=0.22\textwidth,height=1.4ex]{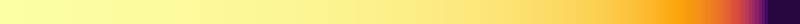}}%
  \;5\,m\qquad black: no return within 5\,m}}
\caption{Goal reaching from a head depth camera in the kitchen (\cref{app:depth}). (a) The
room camera over one episode of the depth student, with the goal in green and the reference
that the tracker follows in blue. The robot starts facing away from the goal, turns, walks
between the island and the counter and reaches the goal after 12.8\,s. (b) The newest of the
four depth images that the policy receives at the same times, $80\times48$ pixels, bright
when near. The policy sees the room only through these images, together with its own body
state and the goal relative to the robot. Its hands appear at the bottom of the images.}
\label{fig:depth}
\end{figure}

In the furnished rooms, the policy and the critic of GFQL do not perceive the furniture.
They read the robot's pose in room coordinates and the position and size of every piece of
furniture relative to the robot, computed from the known layout (\cref{app:rl}). A robot can
see the furniture instead. In this appendix, we distil the agents of the two furnished rooms
into students that see the room only through a depth camera on the head, and that keep both
the policy and the critic, so that RVG still steers the world model at deployment. The
experiment is in simulation, in the fixed layouts of the kitchen and the living room of
\cref{sec:exp-setup}. \Cref{fig:depth}
shows one episode.

\paragraph{Teacher.}
The teacher is GFQL ($\eta=0.075$) in each room, trained as in the main experiments
with one change to the reward. With the sparse reward of the main text, the robot walks
backwards over about 80\% of the distance to the goal on average, since the reward is indifferent to the
direction of walking and the start is often turned away from the goal. We add a dense penalty
of $-0.5\,(1-\cos\theta)/2$ per planning step while the goal is more than 1\,m away, where
$\theta$ is the angle between the heading of the pelvis and the direction to the goal. We
use the checkpoints at 700k updates in the kitchen and 800k in the living room, and evaluate
them, the agents without the penalty and the students with the same code on the same 1,000 fixed
pairs per room. The penalty keeps the success rate within the noise of the evaluation (94.6\%
against 95.2\% in the kitchen and 93.4\% against 94.9\% in the living room; paired differences of
$-0.6$ and $-1.5$ points, with 95\% confidence intervals of $[-2.3, 1.2]$ and $[-3.4, 0.4]$) and
lowers the share of the distance walked backwards from 79.6\% to 22.2\% and from 84.7\% to
20.1\%. The rates of the agents without the penalty are 1.0 and 0.6 points above those of the
same learner in \cref{tab:main-plane} (94.2\% and 94.3\%, the mean over three seeds). The two
were evaluated separately, and the differences are within the 95\% interval of one evaluation
on 1,000 pairs, about $\pm1.4$ points.

\paragraph{Camera and student.}
The camera sits at the depth-camera mount of the G1's torso, tilted 25$^\circ$ down, with a
field of view of about $85^\circ\times58^\circ$ and a range of 0.2 to 5\,m. It renders
$80\times48$ inverse-depth images by ray casting against the robot, the furniture, the floor
and the walls. The student observes the 583-dimensional state of the plane
(\cref{app:rl}), without the pose in room coordinates and the furniture descriptors, and
the last four images, 0.2\,s apart. A small convolutional encoder (three layers, a 128-dimensional
embedding) feeds the image into the policy and a second one into the critic, so that the
gradient of the critic does not depend on the training of the policy. Policy and critic keep
the architecture of the teacher and are initialised from it, with the weights of the image
embedding at zero.

\paragraph{Distillation.}
We distil with DAgger~\citep{dagger} in 512 parallel copies of the room for 3M transitions. The
teacher labels every visited state. It acts in all episodes for the first 0.25M transitions,
and its share then falls linearly to zero at 1.25M, so that the student learns on the states
it visits itself. RVG is always on. In episodes driven by the student, the critic of the
student replaces the critic of the teacher in RVG with a probability that rises linearly from
0 at 0.75M transitions to 1 at 1.5M. Four losses train the student on replayed states, with
the privileged state given to the teacher and the images to the student: the squared error
between the actions of student and teacher for the same noise draw; the squared error between
each critic head of the student and the matching head of the teacher, on the actions of both
policies, the action taken, a perturbed teacher action and a uniform action; one minus the
cosine between the guidance gradients of student and teacher with respect to the feature
$h_\theta$ (\cref{eq:practical-guidance}), since RVG uses the gradient of the critic rather than
its value; and, during training only, the prediction of the privileged pose and furniture
descriptors from the image embedding of the critic. Half of the training images carry a noise
model of the camera with depth-dependent noise, missing pixels, holes and errors at edges.
A student without the camera, distilled in the same way from the 583-dimensional state alone,
serves as control.

\paragraph{Results.}
\Cref{tab:app-depth} reports all variants on the 1,000 fixed pairs of each furnished room,
over three seeds of the students. Guided by its own critic, the student reaches
$96.3\pm0.4$\% of the goals in the kitchen and $95.8\pm0.4$\% in the living room, against
94.6\% and 93.4\% for its teachers, with paired differences of $+1.4$ to $+2.1$ and $+2.0$
to $+2.8$ points per seed. The student thus matches its teacher in both rooms. With the noise
model of the camera at test time, it reaches $95.2\pm0.8$\% and $95.0\pm0.4$\%. Without the
camera, the student reaches $18.4\pm0.2$\% and $26.9\pm0.7$\% and touches the furniture in
most episodes, so the fixed layout alone does not explain the result. RVG remains essential:
without guidance, the students reach 14\% and 22\%, and the teachers 15\% and 21\%. The
critic of the student guides it at least as well as the critic of the teacher, which suggests
that the distilled critic is adapted to the states that the student visits. In the kitchen,
the student keeps the walking direction of its teacher and walks backwards over 21.6\% of the
distance (seed 0).

\begin{table}[t]
\centering
\small
\begin{tabular}{llcccc}
\toprule
& & \multicolumn{2}{c}{Kitchen} & \multicolumn{2}{c}{Living room} \\
\cmidrule(lr){3-4}\cmidrule(lr){5-6}
Policy & Guidance & Reach & Contact & Reach & Contact \\
\midrule
Teacher & teacher & 94.6 & 5.4 & 93.4 & 6.5 \\
Teacher & none & 15.4 & 75.3 & 21.1 & 61.9 \\
Depth student & student & $\mathbf{96.3\pm0.4}$ & $\mathbf{3.6\pm0.6}$ & $\mathbf{95.8\pm0.4}$ & $\mathbf{4.2\pm0.4}$ \\
Depth student, camera noise & student & $95.2\pm0.8$ & $4.7\pm0.8$ & $95.0\pm0.4$ & $5.0\pm0.4$ \\
Depth student & teacher & $92.6\pm0.4$ & $7.3\pm0.4$ & $94.2\pm0.8$ & $5.7\pm0.8$ \\
Depth student & none & $13.8\pm0.4$ & $79.8\pm0.8$ & $21.5\pm0.2$ & $69.6\pm1.9$ \\
Student without camera & student & $18.4\pm0.2$ & $81.3\pm0.5$ & $26.9\pm0.7$ & $72.9\pm0.6$ \\
Student without camera & none & $5.4\pm0.5$ & $90.3\pm2.0$ & $9.6\pm0.8$ & $82.5\pm0.3$ \\
\bottomrule
\end{tabular}
\caption{Furnished rooms, 20\,cm / 20$^\circ$, any contact with furniture or a wall ends the
episode, SONIC, \fomo. Teacher: GFQL with the facing penalty, which sees the furniture
descriptors. Students see the 583-dimensional state of the plane and, for the depth student,
the last four images of the head camera. Guidance: the critic used by RVG. Reach and contact
in \%, 1,000 fixed start/goal pairs per room, final student checkpoints, mean $\pm$ s.d.\ over
three seeds of the students and one run of the teacher.}
\label{tab:app-depth}
\end{table}

\paragraph{Moved furniture.}
Both the teacher and the student were trained in one fixed layout. To test whether the
student reads the room from the images rather than memorising it, we move the furniture without
retraining. At three levels, each piece is translated by up to 0.1, 0.25 and 0.5\,m and turned
by up to $5^\circ$, $15^\circ$ and $30^\circ$, with three random layouts per level and room.
Passages stay at least as wide as in the original layout, so pieces with little room around
them move less: at the highest level, the kitchen island moves by 0.2 to 0.4\,m but turns by at
most $1^\circ$, and the sofa and the coffee table of the living room move mainly along the
long axis of the room. Each layout gets 1,000 new start/goal pairs from the same sampler. The
teacher receives the true descriptors of the moved furniture. \Cref{tab:app-depth-moved} shows
that the depth student degrades less than the teacher in both rooms: at the highest level, it
reaches 87.1\% and 88.0\% of the goals and the teacher 77.0\% and 80.3\%. The teacher has
seen only one set of descriptors during training and may not have learned to use new ones,
whereas the images of the student vary with its viewpoint already in the fixed layout. The
student without the camera stays below 28\% at every level.

\begin{table}[t]
\centering
\small
\begin{tabular}{lcccccc}
\toprule
& \multicolumn{3}{c}{Kitchen} & \multicolumn{3}{c}{Living room} \\
\cmidrule(lr){2-4}\cmidrule(lr){5-7}
Level (max.\ shift, turn) & Teacher & Depth & No camera & Teacher & Depth & No camera \\
\midrule
0 (original layout) & 94.6 & 96.3 & 18.5 & 93.4 & 95.8 & 27.5 \\
1 (0.1\,m, $5^\circ$) & 86.9 & 92.9 & 16.4 & 92.6 & 94.5 & 26.0 \\
2 (0.25\,m, $15^\circ$) & 81.6 & 92.7 & 17.0 & 88.0 & 90.1 & 25.9 \\
3 (0.5\,m, $30^\circ$) & 77.0 & 87.1 & 15.5 & 80.3 & 88.0 & 26.0 \\
\bottomrule
\end{tabular}
\caption{Furnished rooms with moved furniture, without retraining. Reach in \%, mean over
three layouts per level with 1,000 start/goal pairs each. Teacher: with the true descriptors of
the moved furniture. Depth student: mean over three seeds; student without camera: seed 0. All
agents are guided by their own critic.}
\label{tab:app-depth-moved}
\end{table}

\paragraph{Ablations.}
In the kitchen, with one seed each, we remove one part of the distillation at a time.
Without the gradient-matching loss, the student reaches 91.3\% of the goals, 4.7 points
($\pm1.8$) less than with it, so matching the guidance gradient matters for RVG. Without the
auxiliary prediction of the privileged descriptors, it reaches 96.7\% ($+0.7\pm1.2$), and with
a single image instead of four, 95.9\% ($-0.1\pm1.2$). Neither the privileged auxiliary loss
nor the stack of images is needed. With the camera tilted by $47.6^\circ$, the angle of the depth-camera mount of
the G1, instead of $25^\circ$, the student reaches 96.6\% ($+0.6\pm1.3$), and 95.6\% with the
noise model of the camera, so the result does not depend on the tilt.

\paragraph{Limits.}
This is a first test in simulation. The layouts of training are fixed, and the moved
layouts above stay close to the original; the depth images are rendered from the exact
geometry; the tilt of the camera matches the mount of the real robot only in the ablation above; and the goal is still given
relative to the measured robot, which on hardware needs localisation. Training on randomised
layouts, a check of the camera model against recorded depth, and training from images without
a teacher are the next steps.

\end{document}